\documentclass{article}
\usepackage{iclr2027_conference,times}

\usepackage{amsmath,amsfonts,bm}

\def\eqref#1{equation~\ref{#1}}

\def\1{\bm{1}}

\def\eps{{\epsilon}}

\DeclareMathAlphabet{\mathsfit}{\encodingdefault}{\sfdefault}{m}{sl}
\SetMathAlphabet{\mathsfit}{bold}{\encodingdefault}{\sfdefault}{bx}{n}

\def\sZ{{\mathbb{Z}}}

\newcommand{\Ls}{\mathcal{L}}
\newcommand{\R}{\mathbb{R}}

\newcommand{\oneover}[1]{\frac{1}{#1}}

\newcommand{\Probu}[2]{\mathbb{P}_{#1}\left( #2 \right)}
\newcommand{\EmpProb}[1]{\widehat{\mathbb{P}}_{#1}}
\newcommand{\EmpProbu}[2]{\EmpProb{#1}\!\left( #2 \right)}
\newcommand{\Set}[1]{\left\{ #1 \right\}}
\newcommand{\BBrack}[1]{\left[\!\left[ #1 \right]\!\right]}

\newcommand{\cref}[1]{equation~(\ref{#1})}

\newcommand{\T}{\top}
\newcommand{\cond}{\mid}
\newcommand{\Densu}[2]{p_{#1}\left( #2 \right)}

\newcommand{\Expect}[1]{\mathbb{E}(#1)}
\newcommand{\diff}{\;\mathrm{d}}
\newcommand{\st}{\text{s.t.}}

\newcommand{\SPNmio}[1]{\widehat{\text{SPN}}(#1)}

\newcommand{\risktrue}{r^{\star}}
\newcommand{\Ntrain}{N}
\newcommand{\Nsaa}{N_{\mathrm{SAA}}}
\newcommand{\Nscen}{N_{\mathrm{scen}}}
\newcommand{\zviol}{z_{1}}
\newcommand{\zsafe}{z_{0}}
\newcommand{\zmarg}{z_{\mathrm{marg}}}
\newcommand{\zhatviol}{\widehat{z}_{1}}
\newcommand{\zhatsafe}{\widehat{z}_{0}}
\newcommand{\zhatmarg}{\widehat{z}_{\mathrm{marg}}}
\newcommand{\Dviol}{\Delta_{1}}
\newcommand{\Dsafe}{\Delta_{0}}
\newcommand{\Dmarg}{\Delta_{\mathrm{marg}}}
\newcommand{\Qexp}{Q}
\newcommand{\queryidx}{\iota}
\newcommand{\Bstorage}{B}
\newcommand{\Bshift}{\overline{B}}
\newcommand{\pwlout}{\omega}
\newcommand{\copyaux}{\zeta}
\newcommand{\yact}{y^{\mathrm{act}}}
\newcommand{\yacti}{y_i^{\mathrm{act}}}

\usepackage{booktabs}
\usepackage{array}
\usepackage{multirow}
\usepackage{wrapfig}
\usepackage{graphicx}
\usepackage{amssymb}
\usepackage{xcolor}
\usepackage{hyperref}

\usepackage{url}
\hypersetup{hidelinks}

\title{Representing Uncertainty in Stochastic \\ Programming Using SPNs}
\newcommand{\parhead}[1]{\textbf{#1}\hspace{0.5em}}

\iclrfinalcopy  %
\author{Nicolas Mauricio Cuadrado$^{1}$, Ji\v{r}\'{i} N\v{e}me\v{c}ek$^{2}$, Martin Tak\'{a}\v{c}$^{1}$, Tom\'{a}\v{s} Pevn\'{y}$^{3}$, Jakub Mare\v{c}ek$^{3}$ \\
$^{1}$Mohamed bin Zayed University of Artificial Intelligence \\
$^{2}$Faculty of Electrical Engineering, Czech Technical University in Prague \\
$^{3}$Czech Technical University in Prague}

\renewenvironment{wraptable}[2]{\begin{table}[tb]\renewcommand{\vspace}[1]{}}{\end{table}}
\begin{document}
\maketitle
\lhead{Preprint}  %

\begin{abstract}
Optimization under uncertainty is often made tractable by sampling: expectations and chance constraints are replaced by sample-average counterparts via scenario expansion, where meeting stronger statistical requirements may require larger samples and more sophisticated optimization methods.
We take a different route and represent uncertainty using a tractable probabilistic model (TPM), specifically a sum-product network learned from data.
Its structural properties (smoothness, decomposability) enable exact marginal inference under the fitted model, allowing us to construct conditional probability queries for constraint violations that depend on the decision variables.
We represent these queries exactly, through the solver's native nonlinear constraints, or using refinable piecewise-linear approximations that admit explicit mixed-integer linear formulations.
A learned chance constraint thus becomes part of the optimization problem itself, without explicit scenario expansion: for a fixed circuit architecture and encoding policy, additional training observations do not introduce individual optimization attachments, and one fitted model serves every risk limit.
We evaluate the approach, with the network trained to predict the conditional risk of decisions absent from its training data and each returned decision validated on fresh simulations, on stochastic knapsack problems with up to 200 items and on a 50-product newsvendor with substitution, whose chance constraint is defined only by a simulator.
On the newsvendor, the validated decisions are on average within 1.0--1.6\% of the best-known profit, with certified solves in seconds, ahead of sample average approximation, scenario reduction and learned quantile surrogates; on the knapsack, whose chance constraint is algebraic, simpler baselines match the approach.
\end{abstract}

\section{Introduction} \label{sec:introduction}

Stochastic programming (SP) is a mathematical optimization technique that addresses uncertainty by modeling certain parameters as random variables with associated probability distributions, making it suitable for real-world scenarios.
For example, decisions related to inventory and storage capacity often need to be made without knowing future demand, which can lead to shortages or excess costs.
A single forecast can obscure important trade-offs; decisions that seem feasible based on that forecast may not hold under different outcomes.

By incorporating uncertain parameters, SP allows for a more comprehensive assessment of potential outcomes and their associated probabilities \citep{birgeIntroductionStochasticProgramming2011}.
However, simply considering uncertainty in the objective function does not guarantee reliable results.
Minimizing expected inventory costs, for instance, may lead to stock levels that perform well on average while still resulting in an unacceptably high probability of shortages.
Therefore, when establishing service targets based on the likelihood of meeting demand, it is crucial to explicitly include those targets in the optimization problem \citep{vanderlaanDatadrivenNewsvendorProblem2022}.

Chance-constrained programming is an optimization method that addresses uncertainty by ensuring specific constraints are met with a designated minimum probability \citep{charnesChanceConstrainedProgramming1959}.
Decision-makers set an acceptable probability of constraint violation, guiding the optimizer to find the best decision within that limit.
This strategy balances cost and reliability, making it particularly beneficial when complete feasibility is prohibitively expensive or impractical.

The challenge lies in evaluating and enforcing complex probability requirements.
For each decision, the violation probability must consider all uncertain scenarios where constraints may not be met.
While assessing individual outcomes is simpler, calculating this probability often involves multidimensional integrals, and the distribution may need to be estimated from data.
A common approach is sample-average approximation (SAA), which estimates the probability as the fraction of sampled scenarios where constraints are violated \citep{luedtkeSampleApproximationProbabilistic2008,pagnoncelliSampleAverageApproximation2009}.

In explicit scenario formulations, increasing the sample size can enhance statistical accuracy, while incorporating additional constraints and violation indicators into the optimization model.
Reformulation, strengthening, and decomposition methods aim to manage this computational growth \citep{kucukyavuzChanceconstrainedOptimizationLimited2022,porrasTightCompactSample2023}, and scenario reduction replaces the sample by fewer weighted representatives, at the risk of losing the tail events a chance constraint depends on.
Scenario formulations also need the violation as an algebraic function of the decision and the scenario, which a simulator does not provide.
Learned surrogates avoid both by fitting a quantile of a continuous violation margin and imposing it as a constraint \citep{chenDeepquantileregressionbasedSurrogateModel2022,alcantaraDatadrivenChanceConstraint2023}, but they fix the risk level at training: a new limit requires a new model or retraining.
We explore a complementary hypothesis:

\emph{Can a learned probabilistic model use additional uncertainty data to improve probability estimates and decision quality without proportional growth of the optimization formulation?}

\begin{figure}[tb]
    \centering
    \includegraphics[width=\textwidth]{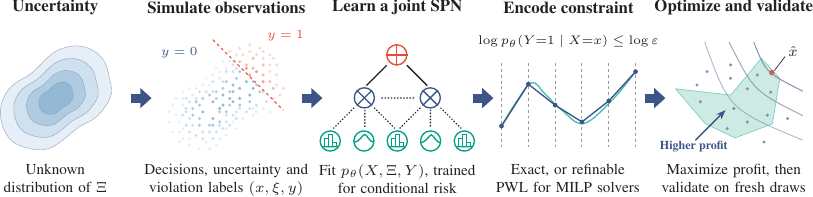}
    \caption{
        From observations to decisions.
        Decisions, simulated uncertainty and violation labels train a joint SPN; dotted connections denote omitted circuit layers.
        Its conditional violation probability is encoded exactly or by refinable piecewise-linear (PWL) approximations, without attaching individual observations.
        Curves are risk levels and points are candidate decisions; the solver maximizes profit over the feasible set, and the selected decision (red) is validated on fresh simulations.
    }
    \label{fig:graphical-abstract}
\end{figure}

To investigate this question, we use sum-product networks (SPNs, \cite{poonSumproductNetworksNew2011}) to learn a tractable probabilistic representation from data.
The challenge extends beyond evaluating violation probabilities at fixed decisions: their computations must be represented while the solver chooses the decision.
We exploit their computational structure to encode conditional violation queries exactly with the solver's native nonlinear constraints or, extending existing mixed-integer representations of SPNs \citep{nemecekGeneratingLikelyCounterfactuals2025}, with refinable piecewise-linear approximations for mixed-integer linear solvers.
The resulting learned chance constraints combine with the problem's objective and deterministic restrictions.
A second challenge is that the optimizer seeks out decisions whose risk the model underestimates.
We therefore train the SPN to predict the violation probability of decisions it has not seen, and we validate every returned decision on fresh simulations, using the validation step of conservative sample average approximation \citep{luedtkeSampleApproximationProbabilistic2008}.
\autoref{fig:graphical-abstract} summarizes this pipeline.

\parhead{Our contributions}
We present
(1) a framework for learning a joint probabilistic representation from uncertainty observations and embedding its conditional probability queries as chance constraints, without attaching each observation individually to the optimization problem; one fitted model serves every risk limit;
(2) an exact encoding of these queries as a single nonlinear constraint for mixture SPNs, and a refinable piecewise-linear MILP encoding for solvers without nonlinear constraints, with circuit-derived error bounds and convergence-speeding cuts; 
(3) a training recipe for decision-dependent risk, with independent validation of returned decisions; and
(4) experiments on stochastic knapsacks with up to 200 items and on a 50-product newsvendor with a simulator-defined chance constraint, comparing against scenario-based and learned baselines and identifying where the method helps and where simpler methods suffice.

\section{Background and Related Work} \label{sec:background}

\subsection[Chance-Constrained Programming]{Chance-Constrained Programming}

Uncertainty can manifest in the form of an expectation, variance, or quantile of function values containing uncertain parameters \citep[p~124]{birgeIntroductionStochasticProgramming2011}.
But it can also take the form of a probability that a given constraint holds.
Such probability constraints, commonly called \emph{chance constraints}, take the form of $\Probu{}{G(x, \Xi) > 0} \le \eps$,
where $\Xi$ represents the uncertain parameters, $x$ represents problem variables, $\eps \in [0,1]$ is the probability threshold, and $G(x,\Xi)>0$ denotes a violation.
This can be thought of as an ``acceptable risk''.
Formulations with such constraints fall into the category of chance-constrained programming (CCP) \citep{charnesChanceConstrainedProgramming1959}, sometimes also referred to as probability-constrained programming \citep{birgeIntroductionStochasticProgramming2011}.
We can define a general chance-constrained optimization problem as
\begin{equation} \label{eq:general_CCP}
    \begin{aligned}
        \textstyle
        \min_{x} \; & f(x) \\
        \st \; & \Probu{}{G(x, \Xi) > 0} \le \eps, \quad g(x) \le 0, \quad h(x) = 0.
    \end{aligned}
\end{equation}
Here, $f(x)$ is a deterministic function of the decision, which may represent an expected cost or a fixed numerical approximation of that expectation.
The functions $g$ and $h$ describe deterministic restrictions on the decision variables, which may be continuous, integer, or binary.
Together with the variable domains, these restrictions define the decision set $\mathcal X$.
Even when decision variables are continuous and the deterministic constraints define a convex feasible set, adding a chance constraint can make that set nonconvex \citep{prekopaStochasticProgramming1995}.

\subsection{Mathematical Optimization Approaches}

Converting a chance constraint into a deterministic optimization formulation depends on how uncertainty is described and on the structure of the function $G$.
The main approaches exploit known distributional properties, approximate probabilities using sampled scenarios, or account for uncertainty through sets of possible realizations or distributions.

\parhead{Analytical reformulations and approximations.}
For some distributions and constraint structures, the chance constraint admits an equivalent deterministic formulation \citep{prekopaStochasticProgramming1995,birgeIntroductionStochasticProgramming2011}.
When a tractable exact reformulation is unavailable, \citet{nemirovskiConvexApproximationsChance2007} construct convex conditions that ensure the chance constraint is met under their assumptions, but may exclude some feasible decisions.
Additionally, \citet{nemirovskiSafeTractableApproximations2012} reviews related sampling-based and simulation-free approximations for linear and conic convex problems, noting that their tractability does not automatically apply to integer decisions.

\parhead{Sample-average approximation (SAA).}
Given $\Nsaa$ independent uncertainty samples $\xi^{(1)},\ldots,\xi^{(\Nsaa)}$, SAA replaces the underlying distribution with an empirical distribution $\EmpProb{\Nsaa}$, assigning each realization uniform mass.
This approach can be viewed as a mixture of Dirac distributions.
The likelihood of violating a given constraint under this distribution precisely equals the proportion of sampled scenarios that do violate the constraint.
The chance constraint becomes
\begin{equation}
    \textstyle
    \EmpProbu{\Nsaa}{G(x,\Xi)>0}
    =\oneover{\Nsaa}\sum_{s=1}^{\Nsaa}\BBrack{G(x,\xi^{(s)})>0}\le\eps.
\end{equation}
\citet{pagnoncelliSampleAverageApproximation2009} analyzed the convergence properties of the SAA method, and derived statistical lower bounds on the optimal value, providing a theoretical basis for this sampled formulation.
Furthermore, for finite decision sets and independent samples from the uncertainty distribution, \citet{luedtkeSampleApproximationProbabilistic2008} derive sample-size bounds ensuring true feasibility with prescribed confidence when the sampled risk limit is stricter than $\eps$.

Scenario-dependent constraints and violation indicators can enlarge SAA models as sample size grows.
Mixing and quantile inequalities, coefficient strengthening, decomposition, screening, and probabilistic-cover cuts can strengthen or reduce the resulting MIPs \citep{kucukyavuzMixingSetsArising2012,songChanceConstrainedBinaryPacking2014,kucukyavuzChanceconstrainedOptimizationLimited2022,porrasTightCompactSample2023}.
In economic dispatch, \citet[Sec.~5.1, Table~1]{chengChanceconstrainedEconomicDispatch2018a} report computational difficulties with standard SAA and improvements from partial SAA.
Scenario reduction instead replaces the sample by fewer weighted representatives, for example cluster centres, and solves the weighted SAA \citep{dupacovaScenarioReductionStochastic2003,heitschScenarioReductionAlgorithms2003,romischScenarioReductionTechniques2009}. This shrinks the formulation, but the reduced sample may miss the rare scenarios that determine the violation probability.

\parhead{Scenario enforcement.}
The scenario approach requires the constraint to hold for every sampled uncertainty realization.
This gives a deterministic optimization problem with constraints $G(x,\xi^{(s)})\le0$ for all $s=1,\ldots,\Nscen$.
Unlike SAA with a positive violation allowance, this formulation permits no violations among the sampled constraints.
\citet{calafioreScenarioApproachRobust2006} establish probabilistic bounds on the resulting solution's violation probability under structural assumptions, particularly convexity.
These classical scenario guarantees do not apply generically to arbitrary integer chance-constrained programs.
\citet{dietrichNonconvexScenarioOptimization2024} use nonconvex scenario optimization to estimate reachable sets directly from data, with probabilistic coverage guarantees.

\parhead{Robust and distributionally robust optimization.}
Robust optimization requires constraints to hold for every realization in a prescribed uncertainty set; tractability depends on the set and constraint structure \citep{bertsimasTheoryApplicationsRobust2011}.
Distributionally robust chance constraints instead limit violation probability to $\eps$ under every distribution in an ambiguity set $\mathcal P$, rather than SAA's single empirical distribution \citep{kucukyavuzChanceconstrainedOptimizationLimited2022}.
\citet{chenTechnicalNoteData2024} use a Wasserstein ball around the empirical distribution as the ambiguity set.
They obtain exact mixed-integer conic reformulations for individual affine chance constraints and joint affine chance constraints with right-hand-side uncertainty, proposing conditions that reduce them to mixed-integer linear programs.

\subsection{Learned Probabilistic Models in Optimization}

Model learning enhances prediction-driven optimization decisions. \citet{dontiTaskbasedEndtoendModel2017} optimize costs by learning conditional distributions of uncertain quantities, differentiating through solutions for convex problems, with applications in inventory management and energy scheduling.
In contrast, \citet{mandiFeasibilityAwareDecisionFocusedLearning2026} emphasize predicting constraint parameters to prevent infeasibility in decisions, balancing the risk of excluding good options with the need for feasible outcomes.
Closest to our setting are learned surrogates of the chance constraint embedded in mixed-integer programs: \citet{alcantaraDatadrivenChanceConstraint2023} fit one conditional quantile model of a continuous outcome per risk level (linear, tree-based or ReLU networks) and impose the predicted quantile as a deterministic constraint; \citet{chenDeepquantileregressionbasedSurrogateModel2022} train one ReLU network whose outputs are the quantiles of the maximum constraint violation, encoded with big-$M$ constraints.
SPNs have been integrated with mathematical optimization. \citet{mauaTwoReformulationApproaches2020} reformulate MAP inference in SPNs as combinatorial optimization problems, including mixed-integer linear formulations. 
Similarly, \citet{nemecekGeneratingLikelyCounterfactuals2025} use mixed-integer optimization for generating counterfactual explanations based on learned distributions.
These works exploited SPN structure, which facilitates efficient marginal inference \citep{poonSumproductNetworksNew2011, choiProbabilisticCircuitsUnifying2020}.

\section{Our Method} \label{sec:method}

Our method learns a joint probabilistic model of decisions, uncertainty, and violation labels, then embeds its conditional violation probabilities into optimization, exactly or through an approximation.
Let $x$ denote a candidate decision and $\xi$ a realization of the uncertain parameters.
To generate training data, we draw decisions $X$ from a distribution $p_X$ chosen to have positive mass or density throughout the decision domain of interest, and independently draw uncertainty realizations $\Xi$ from the problem's unknown uncertainty distribution.
For each pair, we record $Y=\BBrack{G(X,\Xi)>0}$, where $Y=1$ indicates violation and $Y=0$ indicates satisfaction.
Because $X$ and $\Xi$ are independent, $\Probu{}{G(x,\Xi)>0}=\Probu{}{Y=1\cond X=x}$, which we obtain by integrating over the uncertainty:
\begin{equation}
    \Probu{}{Y=1\cond X=x}
    = \int \Densu{\Xi \cond X}{\xi \cond x}\BBrack{G(x, \xi) > 0}\diff\xi
    = \int \Densu{\Xi, Y \cond X}{\xi, 1 \cond x}\diff\xi.
    \label{eq:identification}
\end{equation}
Here, $\Densu{\Xi,Y\cond X}{\xi,1\cond x}$ denotes the conditional joint density of the uncertainty realization $\Xi=\xi$ and the violation label $Y=1$, given the decision $X=x$.
Expressing this conditional density in terms of joint and marginal densities gives
\begin{equation}
    \int \Densu{\Xi, Y \cond X}{\xi, 1 \cond x}\diff\xi
    = \int \frac{\Densu{\Xi, Y, X}{\xi, 1, x}}{\Densu{X}{x}}\diff\xi
    = \oneover{\Densu{X}{x}}\int \Densu{\Xi, Y, X}{\xi, 1, x}\diff\xi.
    \label{eq:marginalize}
\end{equation}
We approximate the joint density $\Densu{\Xi,Y,X}{\xi,1,x}$ appearing inside the integral with a tractable probabilistic model (TPM) learned from labeled observations.
We denote the learned joint distribution by $p_\theta$, where $\theta$ represents the model parameters, which remain fixed during decision optimization.
Marginalizing the uncertainty and conditioning on the decision gives the learned probability:
\begin{equation}
    \Probu{}{G(x,\Xi)>0}
    \approx \Probu{\theta}{Y=1\cond X=x}
    = \frac{\Densu{\theta}{x,1}}{\Densu{\theta}{x}},\qquad \Densu{\theta}{x}>0.
    \label{eq:conditional}
\end{equation}
Here, $\Densu{\theta}{x,1}$ is the learned joint density of the decision and violation label after marginalizing uncertainty.
The denominator $\Densu{\theta}{x}=\Densu{\theta}{x,0}+\Densu{\theta}{x,1}$ includes both label outcomes, so their ratio gives the violation probability conditional on the decision.
The known decision-sampling density $\Densu{X}{x}$ can replace this denominator when it agrees with the fitted marginal; otherwise, the ratio generally differs from the fitted model's conditional probability.
We use the fitted marginal throughout, giving the learned chance constraint:
\begin{equation}
    \textstyle
    \Densu{\theta}{x,1} \le \eps\cdot\Densu{\theta}{x}.
    \label{eq:tpm-constraint}
\end{equation}
The violation function $G$ needs only to be evaluable to generate training labels; its possibly nonlinear structure does not enter the optimization encoding of the learned probability.

\parhead{Pipeline at a glance.}
The method has four steps:
(1) learn a joint SPN $p_\theta$ from labeled observations, trained for the conditional risk $\Probu{\theta}{Y=1\cond X=x}$ (Section~\ref{sec:spn});
(2) encode \autoref{eq:tpm-constraint} as constraints on the decision, exactly with native nonlinear constraints (Sections~\ref{sec:compilation}--\ref{sec:exact-encoding}) or, for MILP-only solvers, with a piecewise-linear approximation (Section~\ref{sec:pwl});
(3) solve with the problem's own objective and deterministic constraints, which the encoding leaves unchanged;
(4) validate the returned decision on fresh simulations (Section~\ref{sec:validation}).

\subsection{Sum-Product Networks} \label{sec:spn}
Probabilistic models that support efficient marginalization while being expressive belong to a class of models called Tractable Probabilistic Models (TPMs) \citep{choiProbabilisticCircuitsUnifying2020}.
Of the many TPMs, we choose Sum-Product Networks (SPNs) \citep{poonSumproductNetworksNew2011} because of their expressiveness.
SPNs are directed acyclic graphs in which the leaves represent simple (in our case, univariate) distributions, and the internal nodes represent more complex distributions either through products (factorization) or weighted sums (mixtures).
The products combine child distributions defined on disjoint sets of variables (a property known as decomposability), whereas the sums combine children distributions over the same set of variables (referred to as smoothness).
These structural properties enable exact marginal inference in time linear in the graph size \citep{choiProbabilisticCircuitsUnifying2020}.
Inference is exact for the fitted distribution, but the estimated probabilities remain subject to estimation error.
Writing $o_v$ for node $v$'s output and $\operatorname{ch}(v)$ for its children, the internal computations are
\begin{equation}
    \textstyle
    o_v=
    \begin{cases}
        \textstyle
        \prod_{j\in\operatorname{ch}(v)}o_j,
            & v\text{ a product node},\\[3pt]
        \textstyle
        \sum_{j\in\operatorname{ch}(v)}\omega_{vj}o_j,
            & v\text{ a sum node},
    \end{cases}
    \label{eq:spn-nodes}
\end{equation}
where $\omega_{vj}$ are nonnegative sum weights that sum to one at each sum node.
With a sum node at the root, the SPN represents a weighted mixture of its children's distributions over all modeled variables.

\parhead{Constructing an SPN.}
The structure can be learned from data or predetermined in advance.
The LearnSPN algorithm \citep{gensLearningStructureSumProduct2013} recursively divides variables and groups observations, while Prometheus constructs variable decompositions with shared substructures \citep{jainiPrometheusDirectlyLearning2018}.
Alternatively, RAT-SPNs use randomly generated circuit structures followed by parameter learning \citep{peharzRandomSumProductNetworks2020}.
In addition to learning the graph, \citet{zhangRestructuringTractableProbabilistic2025} have developed algorithms to restructure existing circuits, facilitating inference and reducing circuit depth.
We use a fixed structure, a single sum node over products of univariate leaves, which suffices for our benchmarks; any of these methods can provide deeper circuits when a problem requires them.

\parhead{Training for decision-dependent risk.}
For an SPN, $\theta$ comprises the sum weights and leaf parameters, which can be fitted using expectation-maximization or gradient-based methods \citep{peharzEinsumNetworksFast2020,choiProbabilisticCircuitsUnifying2020}.
Recent advancements enhance training scalability through GPU execution for large probabilistic circuits \citep{liuScalingTractableProbabilistic2024} and distributed learning from partitioned datasets \citep{sengScalingProbabilisticCircuits2025}.
SPNs can be trained by joint or by conditional likelihood \citep{gensDiscriminativeLearningSPNs2012}, and our constraint calls for both.
The constraint depends only on $\Probu{\theta}{Y=1\cond X=x}$, and the optimizer seeks decisions where it is low, so errors at decisions absent from training matter most.
Joint likelihood alone spends most of the model's capacity on the uncertainty variables, which the constraint marginalizes out; conditional likelihood alone leaves the uncertainty leaves untrained.
We therefore combine both over the $\Ntrain$ labeled training observations:
\begin{equation}
    \Ls(\theta)=
    \underbrace{-\oneover{\Ntrain}\sum_{r=1}^{\Ntrain}\log\Densu{\theta}{y^{(r)}\cond x^{(r)}}}_{\Ls_{\mathrm{cond}}(\theta)}
    \;+\;\lambda\,
    \underbrace{\Bigl(-\frac{1}{D\Ntrain}\sum_{r=1}^{\Ntrain}\log\Densu{\theta}{x^{(r)},\xi^{(r)},y^{(r)}}\Bigr)}_{\Ls_{\mathrm{joint}}(\theta)},
    \label{eq:balanced-loss}
\end{equation}
where $D$ is the number of modeled variables.
A fixed $\lambda$ would let the joint term, whose scale differs from the conditional one and changes during training, dominate the shared parameters $\theta_s$ (mixture weights, decision and label leaves).
We instead set $\lambda=\alpha\,\|\nabla_{\theta_s}\Ls_{\mathrm{cond}}\|/\|\nabla_{\theta_s}\Ls_{\mathrm{joint}}\|$ on every minibatch and treat it as a constant (no gradient flows through $\lambda$), which holds the joint term's share of the gradient on $\theta_s$ at a fraction $\alpha$; the uncertainty leaves cancel out of $\Ls_{\mathrm{cond}}$ and are trained by the joint term alone.
Checkpoints are selected by the conditional NLL on separate rows drawn like the training rows, so the selection uses neither decisions outside $p_X$ nor the true risk.

\parhead{Problem-dependent choices.}
Each modeled variable gets a leaf distribution matching its type, since a leaf that reflects the variable's support and structure makes the variable easier for the SPN to fit.
For decisions, we use Bernoulli leaves for binary decisions and beta-binomial for bounded integers, which shares information across neighboring quantities \citep{johnsonUnivariateDiscreteDistributions2005}, each with a floor $\delta$ that keeps a component from concentrating on single decisions.
The number $K$ of mixture components is set per problem, and the training decisions are drawn from a fixed distribution $p_X$ built from the problem description alone.
\autoref{tab:settings} lists these choices.

\subsection[From SPN Evaluation to Constraints]{From SPN Evaluation to Constraints} \label{sec:compilation}

\citet[Section 4]{nemecekGeneratingLikelyCounterfactuals2025} formulate the node computations in \autoref{eq:spn-nodes} as a mixed-integer linear program (MILP) in log space, turning products into linear sums and approximating each sum node by its largest weighted child contribution.
Our conditional query requires numerator and denominator circuits depending only on $x$: uncertainty is marginalized in both, while $Y$ is fixed to $1$ for the numerator and marginalized for the denominator.

Because the optimization objective need not involve probability, the encoding must enforce both computations through constraints linking each node's output to those of its children.
The resulting root outputs, denoted by $\SPNmio{x,1}$ and $\SPNmio{x}$, approximate $\log\Densu{\theta}{x,1}$ and $\log\Densu{\theta}{x}$, respectively.
For positive marginals and $0<\eps<1$, the encoding of \autoref{eq:tpm-constraint} is
\begin{equation}
    \textstyle
    \SPNmio{x,1}-\SPNmio{x}\le\log\eps.
    \label{eq:compiled}
\end{equation}
Solver feasibility and optimality certificates apply to the encoded model, within the specified solver tolerances.
Learning and encoding errors can still render a decision that satisfies this constraint infeasible under the true uncertainty distribution.

\subsection{Exact Encoding with Native Nonlinear Constraints} \label{sec:exact-encoding}
As a function of the decision, the conditional probability is nonlinear and generally nonconvex, even though inference at a fixed decision is tractable; this is what an encoding must handle.
For a single-sum mixture (Section~\ref{sec:spn}), marginalizing the uncertainty leaves
\[
    \textstyle
    \Densu{\theta}{x,y}=\sum_{k}\omega_k\,\Densu{k}{x}\,\Densu{k}{y},
    \qquad
    \Densu{\theta}{x,1}=\sum_{k}\omega_k\,\Densu{k}{x}\,q_k,
    \qquad
    \Densu{\theta}{x}=\sum_{k}\omega_k\,\Densu{k}{x},
\]
where component $k$ has weight $\omega_k$, decision-leaf product $\Densu{k}{x}$ and a Bernoulli label leaf $\Densu{k}{y}$ with violation probability $q_k=\Densu{k}{y=1}$.
Using the last two as the sides of \autoref{eq:tpm-constraint}, the constraint becomes
\[
    \textstyle
    \sum_{k}\omega_k\,\Densu{k}{x}\,(q_k-\eps)\le0.
\]
Writing $\omega_k\,\Densu{k}{x}=e^{t_k(x)}$, with $t_k(x)=\log\omega_k+\log\Densu{k}{x}$ the weighted log contribution of component $k$, and dividing by the largest term $e^{t_{\max}(x)}$ gives a single constraint,
\begin{equation}
    \textstyle
    \sum_{k=1}^K e^{\,t_k(x)-t_{\max}(x)}\,(q_k-\eps)\le0,
    \label{eq:exact-mixture}
\end{equation}
where $t_{\max}=\max_k t_k$ is computed with the solver's general max constraint.
Each $t_k$ is affine in binary decisions and in one-hot selectors for integer ones, so \autoref{eq:exact-mixture} needs one exponential per component, which solvers such as Gurobi handle natively and to global optimality for the fitted model.
The shift keeps every exponent nonpositive, and clamping it from below at a fixed value $-L$, with $L>0$ ($L=15$ in our experiments), avoids underflow while rounding each contribution in the conservative direction (up when $q_k>\eps$, down when $q_k<\eps$), so any decision feasible for the encoding is feasible for the fitted SPN.
General circuits can be encoded exactly in the same way, node by node, with the exponential and logarithm of every sum node as native constraints.

\subsection[Piecewise-Linear Encoding for MILP Solvers]{Piecewise-Linear Encoding for MILP Solvers} \label{sec:pwl}
For solvers without nonlinear constraints, each sum node $v$ is written in log space as $z_v=t_{\max}+\log\sum_je^{t_j-t_{\max}}$, where $z_v=\log o_v$ is the node's log output and $t_j=\log\omega_{vj}+z_j$ as in \autoref{sec:exact-encoding}.
The exponential and the logarithm are then replaced by piecewise-linear interpolants between fixed knots, with binary variables selecting the active segment, extending the formulation of \citet[Section~4]{nemecekGeneratingLikelyCounterfactuals2025}; adding knots refines the approximation.
The interpolation error at each node can be propagated through the circuit to bound the error of the final conditional query, bounds on each node's output, propagated the same way, tighten the formulation, and cuts derived from the circuit, added during the search, speed up its convergence.
Appendix~\ref{app:pwl-main} gives the construction, the bounds and the cuts, and Appendix~\ref{app:submitted-campaign} its experiments.

\subsection{Validating Returned Decisions} \label{sec:validation}
Solver certificates concern the fitted model, so estimation error can still make a returned decision infeasible under the true distribution.
When a simulator of the violation event is available, we apply the validation step of conservative SAA \citep{luedtkeSampleApproximationProbabilistic2008}.
We solve at $\eps$ and at a few stricter limits (e.g., $\eps/4$, $\eps/2$ and $3\eps/4$), estimate the risk of each returned decision on fresh simulations, and keep the most profitable decision whose one-sided upper confidence bound on the risk is at most $\eps$.
If none passes, no decision is returned.
We mark validated variants with ``+'' (TPM+, SAA+, \ldots).
Because one fitted SPN serves every limit, the stricter solves need no refitting.
The confidence bound holds for each candidate separately and is not corrected for choosing among them, so validation gives no finite-sample guarantee for the returned decision.

\section{Experiments} \label{sec:experiments} \label{sec:classic-problems}

We ask two questions.
First, does the learned constraint generalize to decisions absent from the training data and scale beyond domains that can be enumerated?
Second, how does it compare with sample-based and learned baselines when the chance constraint is algebraic and when it is defined only by a simulator?
We study both on chance-constrained variants of two classical problems: a stochastic knapsack, whose constraint has a closed form, and a newsvendor with product substitution, whose constraint is defined only by a simulator.

\parhead{Knapsack problem.}
The goal is to choose the most profitable set of items while limiting the probability that their uncertain total weight exceeds capacity \citep[p.~41]{kingModelingStochasticProgramming2024}.
Item weights are independent Gaussians, so this probability has a closed form, and every returned decision, as well as the exact optimum, can be checked exactly.
We use 10 to 200 items; with 10 items, training includes only 10, 25 or 50\% of the 1,024 decisions, and the others measure the error on unseen decisions.

\begin{wraptable}{r}{0.5\textwidth}
\vspace{-12pt}
\footnotesize
\caption{Methods: what a new risk limit costs and what each needs.}
\label{tab:methods}
\begin{center}
\setlength{\tabcolsep}{4pt}
\begin{tabular}{@{}lll@{}}
\toprule
Method & New limit & Needs \\
\midrule
\textbf{TPM (ours)} & re-solve & violation labels \\
SAA, SR & re-solve & algebraic violation \\
DQR & re-solve & continuous margin \\
AR (linear, ReLU) & refit, re-solve & continuous margin \\
\bottomrule
\end{tabular}
\end{center}
\vspace{-10pt}
\end{wraptable}

\parhead{Newsvendor problem.}
A retailer chooses how many units of each of 50 products to order before demand is known, maximizing expected profit within a shared storage limit \citep{vanderlaanDatadrivenNewsvendorProblem2022}.
The chance constraint limits the probability of losing more than an allowance of 5\% of the expected total demand.
A customer who finds a product out of stock may buy another one from the same group, depending on the random order in which customers arrive, so lost demand has no closed form in the order and the demand: it can only be obtained by simulating the customers.
With about $10^{72}$ possible orders, returned orders are evaluated on $10^6$ fresh simulations and compared with the best orders found by a simulator-guided local search, which are not proven optimal.
Appendix~\ref{app:revised-pipeline} gives the full instance and the profit objective, which all methods share.

\parhead{Methods.}
We compare TPM with two scenario-based and two learned baselines (\autoref{tab:methods}).
SAA imposes the constraint on sampled scenarios, so it needs the violation as a formula of each scenario.
For the newsvendor, which has no such formula, we give SAA two approximations of lost demand.
Ignoring substitution over-estimates it, and SAA+ uses this version; pooling demand within each group under-estimates it.
Scenario reduction (SR) replaces the sample by fewer weighted k-means centres.
DQR \citep{chenDeepquantileregressionbasedSurrogateModel2022} and AR \citep{alcantaraDatadrivenChanceConstraint2023} learn quantiles of the lost demand beyond the allowance, DQR with one network for all risk levels and AR with one linear or ReLU model per level, and require the predicted quantile to be non-positive.
Every method is solved with the same settings, and we report both the decision it returns directly and, marked with ``+'', the decision kept after validation (\autoref{sec:validation}); \autoref{tab:method-config} in Appendix~\ref{app:revised-pipeline} lists all configurations.

\subsection{Unseen Decisions, Scale and Ablations on the Knapsack}\label{sec:knapsack-revised}
\begin{wrapfigure}{r}{0.5\textwidth}
    \vspace{-12pt}
    \centering
    \includegraphics[width=0.5\textwidth]{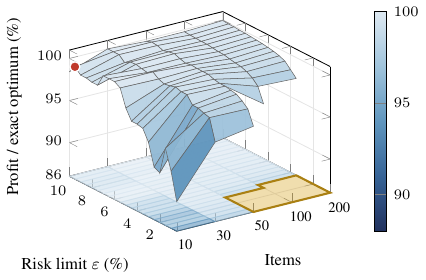}
    \caption{
        TPM profit on the knapsack as a percentage of the exact optimum, averaged over the fitted SPNs, by number of items and risk limit; every point re-solves the same fitted models at a new limit, without refitting.
        The red dot marks the only infeasible decisions, from two of nine 10-item fits at $\eps=9.5\%$, which exceed the limit by 0.03 points.
        The shaded floor marks the limits at which the fitted model admits no decision (100 items, $\eps\le2.5\%$; 200 items, $\eps\le3\%$), including the adjacent grid cells.
    }
    \label{fig:knapsack-surface}
    \vspace{-10pt}
\end{wrapfigure}

With 10, 25 and 50\% of the 10-item decisions in training, the mean absolute error of the fitted risk on held-out decisions is 1.3--2.1, 0.8--0.9 and 0.7--0.8 percentage points (three seeds); a fit dominated by the joint likelihood errs by 18.5, 10.0 and 4.9 points more (\autoref{tab:ablations}).
Of the 27 decisions returned for 10 items, 18 were held out and 7 are the exact optimum.
From 10 to 200 items, all 56 returned decisions satisfy the true chance constraint without validation, those for 200 items within 1\% of the exact optimum; the two 100-item solves at $\eps=1\%$ are certified infeasible for the fitted model.
Every solve is certified in under 2 seconds; the 10-item model has 139 variables, against 102,063 for the PWL-33 encoding of a different fitted SPN (Appendix~\ref{app:submitted-campaign}).

\begin{figure}[tb]
    \centering
    \includegraphics[width=\textwidth]{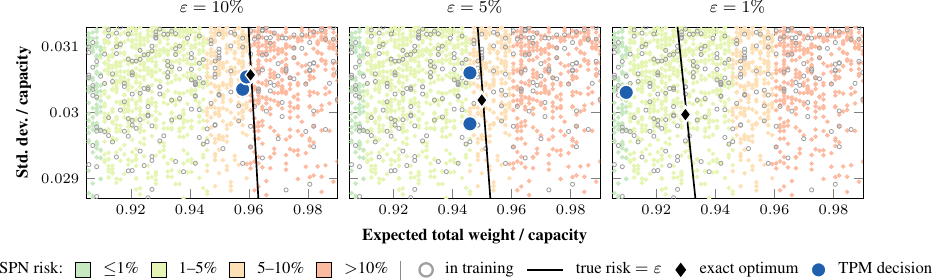}
    \caption{
        Iso-probability map of the 50-item knapsack.
        A decision's true risk depends only on its expected total weight and standard deviation, so decisions with true risk $\eps$ lie on the black line and those to its left are feasible.
        Points are sampled decisions colored by the SPN's predicted risk (grey circles: in training); TPM's decisions from two fits (coinciding at $\eps=1\%$) and the exact optimum are marked.
    }
    \label{fig:knapsack-map}
\end{figure}

Because one fitted SPN serves every risk limit, we re-solved all 20 fitted models at 20 limits from 0.5 to 10\% (\autoref{fig:knapsack-surface}), at most 2.7 seconds per solve.
Of the 376 returned decisions, 374 satisfy the true chance constraint, and from 30 items on, TPM obtains on average at least 95.4\% of the optimal profit.
\autoref{fig:knapsack-map} shows why on 50 items: where the SPN's predicted risk levels follow the true ones ($\eps=10\%$), TPM returns the optimum or a neighbor; where it over-estimates risk ($\eps=1\%$), its decision is safe but conservative.
Because the knapsack risk is exact, we report TPM there without validation; on 50 items, validation would change none of its decisions, as TPM+ keeps the solve at $\eps$ on both fits and every limit (\autoref{tab:knapsack50}).
The knapsack constraint is algebraic, however, and there simpler methods suffice: on 50 items, SAA+ and AR-Linear match or exceed TPM at every risk limit.

\parhead{Ablations.}
The components of the recipe are not specific to a problem, so we ablate them on the knapsack, where every decision's risk is exact and fits and solves are cheap (\autoref{tab:ablations}).
Their effect is largest when few decisions are in training: with 10\% of them, a larger joint weight or more components multiply the error on unseen decisions and make the optimum infeasible, while with 50\% every setting except a dominant joint term is within 0.5 points of the full method.
On ten fitted knapsack SPNs of Appendix~\ref{app:submitted-campaign}, the exact encoding certifies all ten solves against nine for the 33-knot PWL encoding, with less than half the solver work (median 451 against 1,031 work units).
The knots, training-set size and cuts of the PWL encoding are ablated on SPNs fitted by joint maximum likelihood (Appendices~\ref{app:representation-fidelity}, \ref{app:data-capacity} and~\ref{app:search-mechanisms}); the maximum shift in the log-sum-exp is an exact identity and the clamp only rounds in the conservative direction (\autoref{sec:exact-encoding}), so neither needs ablation.
The newsvendor's ordinal leaves and training design are ablated in \autoref{tab:ablations-newsvendor} (Appendix~\ref{app:revised-pipeline}).

\begin{table}[tb]
\footnotesize
\caption{Ablations on the 10-item knapsack, by the share of decisions in training. $\Delta$MAE is the change, in points, in the mean absolute error of the predicted risk on unseen decisions relative to the full method, whose error is 1.6, 0.8 and 0.8 points; Feasible counts the fits whose own optimum at $\eps=10\%$ is truly feasible, which holds for every fit of the full method. Joint weight: $\alpha$ in \autoref{eq:balanced-loss}, or a fixed weight; $^*$one seed.}
\label{tab:ablations}
\begin{center}
\begin{tabular}{@{}lcccccc@{}}
\toprule
& \multicolumn{2}{c}{10\%} & \multicolumn{2}{c}{25\%} & \multicolumn{2}{c}{50\%} \\
\cmidrule(lr){2-3}\cmidrule(lr){4-5}\cmidrule(l){6-7}
Change from the full method & $\Delta$MAE & Feasible & $\Delta$MAE & Feasible & $\Delta$MAE & Feasible \\
\midrule
Joint weight 0.1 & +2.7 & 1/2 & +0.1 & 2/2 & 0.0 & 2/2 \\
Joint weight 0.3 & +14.9 & 0/2 & +3.6 & 1/2 & +0.5 & 2/2 \\
No joint term, $K=16$ & $-$0.4 & 3/3 & +0.1 & 3/3 & +0.1 & 3/3 \\
No joint term, $K=32$ & +0.6 & 3/3 & 0.0 & 5/5 & 0.0 & 3/3 \\
No joint term, $K=64$ & +2.3 & 1/3 & 0.0 & 3/3 & $-$0.1 & 3/3 \\
No joint term, $K=256$$^*$ & +6.5 & 0/1 & +0.5 & 1/1 & 0.0 & 1/1 \\
Fixed joint weight 1, $K=64$$^*$ & +18.5 & 0/1 & +10.0 & 0/1 & +4.9 & 1/1 \\
\bottomrule
\end{tabular}
\end{center}
\end{table}

\subsection{Simulated Risk at Scale and Cost on the Newsvendor}\label{sec:newsvendor-revised}
\begin{figure}[tb]
    \centering
    \includegraphics[width=\textwidth]{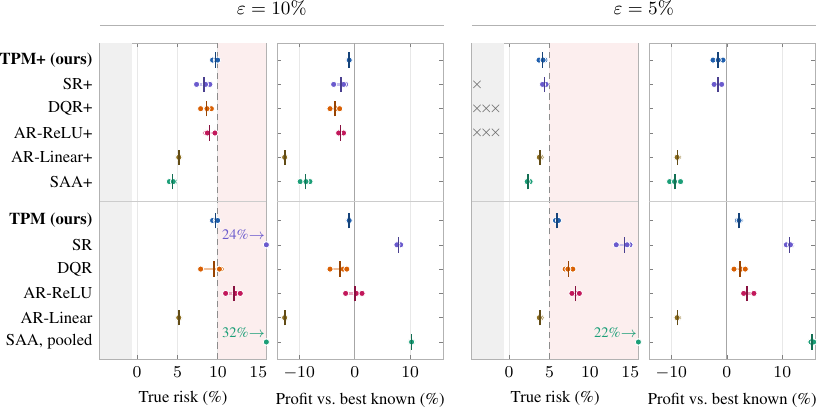}
    \caption{
        Large newsvendor, three seeds per method: dots are the seeds, the bar spans them and the tick marks their mean.
        For each risk limit, left: true risk on $10^6$ fresh simulations, with the limit dashed and the infeasible region shaded; right: expected profit relative to the best-known order (2,809 at $\eps=10\%$, 2,600 at $\eps=5\%$).
        The grey band marks no decision, with one cross per seed.
        Validated methods (``+'') are above the line, the same methods without validation below; arrows give means beyond the axis.
        AR-Linear returns the same orders with and without validation.
    }
    \label{fig:newsvendor-revised}
    \vspace{-0.5cm}
\end{figure}

\autoref{fig:newsvendor-revised} compares the methods; exact values are in \autoref{tab:newsvendor-results} (Appendix~\ref{app:revised-pipeline}).
TPM+ returns a feasible order on every seed at both limits, with expected profit 1.0\% (at $\eps=10\%$) and 1.6\% (at 5\%) below the best-known orders on average, and 8.6\% above SAA+.
Without validation, TPM is feasible at $\eps=10\%$ but exceeds the limit at 5\% (true risk 5.7--6.1\%), and validation replaces these orders by safe ones.
SR+ is the strongest baseline, competitive at $\eps=10\%$ but without a decision on one seed at 5\%.
Without validation, scenario reduction, DQR, AR-ReLU and pooled SAA exceed the limit, and DQR+ and AR-ReLU+ return nothing at 5\%; AR-Linear is safe but conservative.
None of the nine distinct optimized TPM orders occurs among the 10 million training rows, and they earn more than the best training order that passes validation (2,404, Appendix~\ref{app:large-newsvendor}).
The method needs abundant samples: fitted on 100,000 rows or fewer, TPM+ returns no decision, although validation rejects every unsafe order (\autoref{tab:newsvendor-budget}).
At $\eps=1\%$, no method returns a validated decision; a dedicated simulator-guided search found no order below 1.41\% risk, so feasibility at this limit remains open.

TPM pays once, to fit: one fit takes 41 minutes on a GPU, and the fitted SPN answers every risk limit with a certified solve of 11 to 84 seconds.
The scenario formulations and the nonlinear quantile surrogates instead pay at every solve, 10 to 46 minutes, and mostly stop at the work limit without certificates; only the linear surrogate is cheaper, with conservative orders (\autoref{tab:newsvendor-costs} in Appendix~\ref{app:revised-pipeline}).
Validation widens the gap: each stricter limit is one more solve for every method, which takes seconds for TPM but minutes for the scenario formulations and nonlinear surrogates, and for AR also one more fit.
Extra limits are thus nearly free for TPM: validating over ten candidate limits instead of four raises TPM+ at $\eps=5\%$ to 2,590, within 0.4\% of the best-known order (\autoref{tab:newsvendor-grid}).

\section[Limitations]{Limitations} \label{sec:limitations}

Two problem families cannot establish generality, and the method pays off where the constraint is defined by a simulator; with an algebraic constraint, simpler methods match it (\autoref{sec:knapsack-revised}).
Tight risk limits remain hard (\autoref{sec:newsvendor-revised}).
Fitting is the main cost, about 40 GPU minutes and 10 million simulated rows for the newsvendor, and our times exclude data generation; the model is reused across risk limits but not across instances.
The method needs abundant samples (\autoref{sec:newsvendor-revised}); validation, which needs simulator access and gives no finite-sample guarantee (\autoref{sec:validation}), then rejects unsafe decisions but does not address epistemic uncertainty when observations are scarce.
The newsvendor training design and $K$ were chosen after initial experiments, whereas the baselines were not tuned further and scenario reduction used only k-means.
Joint chance constraints, CVaR and amortization across instances are left for future work.

\section{Discussion and Conclusion} \label{sec:discussion}

This work introduces a framework that learns a joint SPN from uncertainty observations, representing conditional probability queries as optimization constraints.
For mixture SPNs, the query becomes one exact constraint solved with native nonlinear constraints; for MILP-only solvers, the piecewise-linear approximation can be refined, with circuit-derived bounds and convergence-speeding cuts.
Our experiments answer the two questions of \autoref{sec:experiments}: trained for conditional risk, the SPN predicts the risk of unseen decisions about an order of magnitude better than a fit dominated by the joint likelihood, and the optimizer returns decisions absent from training.
With a simulator-defined constraint on a newsvendor with $\sim10^{72}$ orders, the validated method is feasible on every seed and within 1.0--1.6\% of the best-known profit, ahead of the baselines, at the cost of one fit and certified solves of seconds per risk limit; with an algebraic constraint, simpler methods suffice.
The key contribution is decoupling the data used to learn the uncertainty distribution from the representation used for optimization, so that formulation complexity is governed by the learned circuit and its encoding rather than by the amount of training data.

\subsection*{Acknowledgments}

The authors gratefully acknowledge Gurobi Optimization, LLC for providing an academic license for the Gurobi Optimizer used in this work.

\subsection*{AI Use Statement}

A generative AI tool assisted with manuscript editing, literature checks, and the reporting-only figure and table generator.
It also assisted with implementing and running experiments; tables and figures are generated from the stored result files, and numbers in the text were checked against them.
The quantitative claims were checked against the stored experiment artifacts.
The authors remain responsible for the final text and claims.

\subsection*{Reproducibility Statement}

We provide a \href{https://github.com/nicosquare/tpm_for_sp/tree/submission}{\textbf{code repository}} that contains the implementation and experimental pipeline used in this study.
This repository supports various levels of reproducibility, depending on the available computational resources.
A lightweight smoke test runs the entire pipeline end-to-end.
The full experimental configurations allow for the reproduction of the reported experiments, contingent on the necessary computational resources and execution time.
Additionally, the experiment artifacts can be accessed directly to reproduce the analyses and figures presented in the paper, eliminating the need to rerun the computationally intensive experiments.
The repository includes detailed instructions, configurations, and scripts for these workflows.
The experiments of \autoref{sec:experiments} are in a dedicated folder, with their scripts, all result files and fitted knapsack models: the tables can be regenerated from these files, and the 10- to 50-item knapsack solves rerun with the free Gurobi licence.
Further experimental details, such as data generation, model configurations, and MILP formulation, as well as solver settings, are documented in the relevant sections and appendices of the paper.

\bibliographystyle{iclr2027_conference}
\bibliography{references}

\begin{thebibliography}{39}
\providecommand{\natexlab}[1]{#1}
\providecommand{\url}[1]{\texttt{#1}}
\expandafter\ifx\csname urlstyle\endcsname\relax
  \providecommand{\doi}[1]{doi: #1}\else
  \providecommand{\doi}{doi: \begingroup \urlstyle{rm}\Url}\fi

\bibitem[Alcántara \& Ruiz(2023)Alcántara and Ruiz]{alcantaraDatadrivenChanceConstraint2023}
Antonio Alcántara and Carlos Ruiz.
\newblock On data-driven chance constraint learning for mixed-integer optimization problems.
\newblock \emph{Applied Mathematical Modelling}, 121:\penalty0 445--462, September 2023.
\newblock ISSN 0307904X.
\newblock \doi{10.1016/j.apm.2023.04.032}.
\newblock URL \url{https://linkinghub.elsevier.com/retrieve/pii/S0307904X23001841}.

\bibitem[Bertsimas et~al.(2011)Bertsimas, Brown, and Caramanis]{bertsimasTheoryApplicationsRobust2011}
Dimitris Bertsimas, David~B. Brown, and Constantine Caramanis.
\newblock Theory and applications of robust optimization.
\newblock \emph{SIAM Review}, 53\penalty0 (3):\penalty0 464--501, 2011.
\newblock \doi{10.1137/080734510}.
\newblock URL \url{https://epubs.siam.org/doi/10.1137/080734510}.

\bibitem[Birge \& Louveaux(2011)Birge and Louveaux]{birgeIntroductionStochasticProgramming2011}
John~R. Birge and François Louveaux.
\newblock \emph{Introduction to {Stochastic} {Programming}}.
\newblock Springer {Series} in {Operations} {Research} and {Financial} {Engineering}. Springer, New York, NY, 2011.
\newblock ISBN 978-1-4614-0236-7 978-1-4614-0237-4.
\newblock \doi{10.1007/978-1-4614-0237-4}.
\newblock URL \url{https://link.springer.com/10.1007/978-1-4614-0237-4}.

\bibitem[Calafiore \& Campi(2006)Calafiore and Campi]{calafioreScenarioApproachRobust2006}
G.C. Calafiore and M.C. Campi.
\newblock The scenario approach to robust control design.
\newblock \emph{IEEE Transactions on Automatic Control}, 51\penalty0 (5):\penalty0 742--753, May 2006.
\newblock ISSN 1558-2523.
\newblock \doi{10.1109/TAC.2006.875041}.
\newblock URL \url{https://ieeexplore.ieee.org/abstract/document/1632303}.

\bibitem[Charnes \& Cooper(1959)Charnes and Cooper]{charnesChanceConstrainedProgramming1959}
A.~Charnes and W.~W. Cooper.
\newblock Chance-{Constrained} {Programming}.
\newblock \emph{Management Science}, 6\penalty0 (1):\penalty0 73--79, October 1959.
\newblock ISSN 0025-1909.
\newblock \doi{10.1287/mnsc.6.1.73}.
\newblock URL \url{https://pubsonline.informs.org/doi/10.1287/mnsc.6.1.73}.

\bibitem[Chen et~al.(2022)Chen, Zhang, Hui, and Song]{chenDeepquantileregressionbasedSurrogateModel2022}
Ge~Chen, Hongcai Zhang, Hongxun Hui, and Yonghua Song.
\newblock Deep-quantile-regression-based surrogate model for joint chance-constrained optimal power flow with renewable generation, April 2022.
\newblock URL \url{http://arxiv.org/abs/2204.04919}.
\newblock arXiv:2204.04919 [math.OC].

\bibitem[Chen et~al.(2024)Chen, Kuhn, and Wiesemann]{chenTechnicalNoteData2024}
Zhi Chen, Daniel Kuhn, and Wolfram Wiesemann.
\newblock Technical {Note}—{Data}-{Driven} {Chance} {Constrained} {Programs} over {Wasserstein} {Balls}.
\newblock \emph{Operations Research}, 72\penalty0 (1):\penalty0 410--424, January 2024.
\newblock ISSN 0030-364X.
\newblock \doi{10.1287/opre.2022.2330}.
\newblock URL \url{https://pubsonline.informs.org/doi/10.1287/opre.2022.2330}.

\bibitem[Cheng et~al.(2018)Cheng, Chen, Najm, Pinar, Safta, and Watson]{chengChanceconstrainedEconomicDispatch2018a}
Jianqiang Cheng, Richard Li-Yang Chen, Habib~N. Najm, Ali Pinar, Cosmin Safta, and Jean-Paul Watson.
\newblock Chance-constrained economic dispatch with renewable energy and storage.
\newblock \emph{Computational Optimization and Applications}, 70\penalty0 (2):\penalty0 479--502, June 2018.
\newblock ISSN 1573-2894.
\newblock \doi{10.1007/s10589-018-0006-2}.
\newblock URL \url{https://doi.org/10.1007/s10589-018-0006-2}.

\bibitem[Choi et~al.(2020)Choi, Vergari, and Van~den Broeck]{choiProbabilisticCircuitsUnifying2020}
YooJung Choi, Antonio Vergari, and Guy Van~den Broeck.
\newblock Probabilistic circuits: a unifying framework for tractable probabilistic models.
\newblock tex.note: {\textasciitilde}, 2020.
\newblock URL \url{https://yoojungchoi.github.io/files/ProbCirc20.pdf}.

\bibitem[Dietrich et~al.(2024)Dietrich, Devonport, and Arcak]{dietrichNonconvexScenarioOptimization2024}
Elizabeth Dietrich, Alex Devonport, and Murat Arcak.
\newblock Nonconvex scenario optimization for data-driven reachability.
\newblock In \emph{Proceedings of the 6th {Annual} {Learning} for {Dynamics} \& {Control} {Conference}}, pp.\  514--527. PMLR, June 2024.
\newblock URL \url{https://proceedings.mlr.press/v242/dietrich24a.html}.

\bibitem[Donti et~al.(2017)Donti, Amos, and Kolter]{dontiTaskbasedEndtoendModel2017}
Priya Donti, Brandon Amos, and J.~Zico Kolter.
\newblock Task-based {End}-to-end {Model} {Learning} in {Stochastic} {Optimization}.
\newblock In \emph{Advances in {Neural} {Information} {Processing} {Systems}}, volume~30. Curran Associates, Inc., 2017.
\newblock URL \url{https://proceedings.neurips.cc/paper/2017/hash/3fc2c60b5782f641f76bcefc39fb2392-Abstract.html}.

\bibitem[Dupačová et~al.(2003)Dupačová, Gröwe-Kuska, and Römisch]{dupacovaScenarioReductionStochastic2003}
J.~Dupačová, N.~Gröwe-Kuska, and W.~Römisch.
\newblock Scenario reduction in stochastic programming.
\newblock \emph{Mathematical Programming}, 95\penalty0 (3):\penalty0 493--511, March 2003.
\newblock ISSN 1436-4646.
\newblock \doi{10.1007/s10107-002-0331-0}.
\newblock URL \url{https://doi.org/10.1007/s10107-002-0331-0}.

\bibitem[Gens \& Domingos(2012)Gens and Domingos]{gensDiscriminativeLearningSPNs2012}
Robert Gens and Pedro Domingos.
\newblock Discriminative learning of {Sum}-{Product} {Networks}.
\newblock In \emph{Advances in neural information processing systems}, volume~25, pp.\  2159--2167. Curran Associates, Inc., 2012.
\newblock URL \url{https://proceedings.neurips.cc/paper_files/paper/2012/hash/573f7f25b7b1eb79a4ec6ba896debefd-Abstract.html}.

\bibitem[Gens \& Pedro(2013)Gens and Pedro]{gensLearningStructureSumProduct2013}
Robert Gens and Domingos Pedro.
\newblock Learning the {Structure} of {Sum}-{Product} {Networks}.
\newblock In \emph{Proceedings of the 30th {International} {Conference} on {Machine} {Learning}}, pp.\  873--880. PMLR, May 2013.
\newblock URL \url{https://proceedings.mlr.press/v28/gens13.html}.

\bibitem[Heitsch \& Römisch(2003)Heitsch and Römisch]{heitschScenarioReductionAlgorithms2003}
Holger Heitsch and Werner Römisch.
\newblock Scenario {Reduction} {Algorithms} in {Stochastic} {Programming}.
\newblock \emph{Computational Optimization and Applications}, 24\penalty0 (2-3):\penalty0 187--206, February 2003.
\newblock ISSN 0926-6003.
\newblock \doi{10.1023/A:1021805924152}.
\newblock URL \url{https://doi.org/10.1023/A:1021805924152}.

\bibitem[Jaini et~al.(2018)Jaini, Ghose, and Poupart]{jainiPrometheusDirectlyLearning2018}
Priyank Jaini, Amur Ghose, and Pascal Poupart.
\newblock Prometheus : {Directly} {Learning} {Acyclic} {Directed} {Graph} {Structures} for {Sum}-{Product} {Networks}.
\newblock In \emph{Proceedings of the {Ninth} {International} {Conference} on {Probabilistic} {Graphical} {Models}}, pp.\  181--192. PMLR, August 2018.
\newblock URL \url{https://proceedings.mlr.press/v72/jaini18a.html}.

\bibitem[Johnson et~al.(2005)Johnson, Kemp, and Kotz]{johnsonUnivariateDiscreteDistributions2005}
Norman~L. Johnson, Adrienne~W. Kemp, and Samuel Kotz.
\newblock \emph{Univariate {Discrete} {Distributions}}.
\newblock Wiley {Series} in {Probability} and {Statistics}. Wiley, 1 edition, August 2005.
\newblock ISBN 978-0-471-27246-5 978-0-471-71581-8.
\newblock \doi{10.1002/0471715816}.
\newblock URL \url{https://onlinelibrary.wiley.com/doi/book/10.1002/0471715816}.

\bibitem[King \& Wallace(2024)King and Wallace]{kingModelingStochasticProgramming2024}
Alan~J. King and Stein~W. Wallace.
\newblock \emph{Modeling with {Stochastic} {Programming}}.
\newblock Springer {Series} in {Operations} {Research} and {Financial} {Engineering}. Springer International Publishing, Cham, 2024.
\newblock ISBN 978-3-031-54549-8 978-3-031-54550-4.
\newblock \doi{10.1007/978-3-031-54550-4}.
\newblock URL \url{https://link.springer.com/10.1007/978-3-031-54550-4}.

\bibitem[Küçükyavuz(2012)]{kucukyavuzMixingSetsArising2012}
Simge Küçükyavuz.
\newblock On mixing sets arising in chance-constrained programming.
\newblock \emph{Mathematical Programming}, 132\penalty0 (1):\penalty0 31--56, April 2012.
\newblock ISSN 1436-4646.
\newblock \doi{10.1007/s10107-010-0385-3}.
\newblock URL \url{https://doi.org/10.1007/s10107-010-0385-3}.

\bibitem[Küçükyavuz \& Jiang(2022)Küçükyavuz and Jiang]{kucukyavuzChanceconstrainedOptimizationLimited2022}
Simge Küçükyavuz and Ruiwei Jiang.
\newblock Chance-constrained optimization under limited distributional information: {A} review of reformulations based on sampling and distributional robustness.
\newblock \emph{EURO Journal on Computational Optimization}, 10:\penalty0 100030, January 2022.
\newblock ISSN 2192-4406.
\newblock \doi{10.1016/j.ejco.2022.100030}.
\newblock URL \url{https://www.sciencedirect.com/science/article/pii/S2192440622000065}.

\bibitem[Liu et~al.(2024)Liu, Ahmed, and Broeck]{liuScalingTractableProbabilistic2024}
Anji Liu, Kareem Ahmed, and Guy Van~Den Broeck.
\newblock Scaling {Tractable} {Probabilistic} {Circuits}: {A} {Systems} {Perspective}.
\newblock In \emph{Proceedings of the 41st {International} {Conference} on {Machine} {Learning}}, pp.\  30630--30646. PMLR, July 2024.
\newblock URL \url{https://proceedings.mlr.press/v235/liu24a.html}.

\bibitem[Luedtke \& Ahmed(2008)Luedtke and Ahmed]{luedtkeSampleApproximationProbabilistic2008}
James Luedtke and Shabbir Ahmed.
\newblock A sample approximation approach for optimization with probabilistic constraints.
\newblock \emph{SIAM Journal on Optimization}, 19\penalty0 (2):\penalty0 674--699, 2008.
\newblock \doi{10.1137/070702928}.
\newblock URL \url{https://epubs.siam.org/doi/10.1137/070702928}.

\bibitem[Mandi et~al.(2026)Mandi, Defresne, Berden, and Guns]{mandiFeasibilityAwareDecisionFocusedLearning2026}
Jayanta Mandi, Marianne Defresne, Senne Berden, and Tias Guns.
\newblock Feasibility-{Aware} {Decision}-{Focused} {Learning} for {Predicting} {Parameters} in the {Constraints}.
\newblock \emph{Advances in Neural Information Processing Systems}, 38:\penalty0 163285--163309, April 2026.
\newblock \doi{10.52202/085713-5451}.
\newblock URL \url{https://proceedings.neurips.cc/paper_files/paper/2025/hash/ef158a0d4f5364741a571b8d1d44fb1b-Abstract-Conference.html}.

\bibitem[Mauá et~al.(2020)Mauá, Reis, Katague, and Antonucci]{mauaTwoReformulationApproaches2020}
Denis~Deratani Mauá, Heitor~Ribeiro Reis, Gustavo~Perez Katague, and Alessandro Antonucci.
\newblock Two {Reformulation} {Approaches} to {Maximum}-{A}-{Posteriori} {Inference} in {Sum}-{Product} {Networks}.
\newblock In \emph{Proceedings of the 10th {International} {Conference} on {Probabilistic} {Graphical} {Models}}, pp.\  293--304. PMLR, February 2020.
\newblock URL \url{https://proceedings.mlr.press/v138/maua20a.html}.

\bibitem[Nemirovski(2012)]{nemirovskiSafeTractableApproximations2012}
Arkadi Nemirovski.
\newblock On safe tractable approximations of chance constraints.
\newblock \emph{European Journal of Operational Research}, 219\penalty0 (3):\penalty0 707--718, June 2012.
\newblock ISSN 0377-2217.
\newblock \doi{10.1016/j.ejor.2011.11.006}.
\newblock URL \url{https://www.sciencedirect.com/science/article/pii/S0377221711009933}.

\bibitem[Nemirovski \& Shapiro(2007)Nemirovski and Shapiro]{nemirovskiConvexApproximationsChance2007}
Arkadi Nemirovski and Alexander Shapiro.
\newblock Convex {Approximations} of {Chance} {Constrained} {Programs}.
\newblock \emph{SIAM Journal on Optimization}, 17\penalty0 (4):\penalty0 969--996, January 2007.
\newblock ISSN 1052-6234.
\newblock \doi{10.1137/050622328}.
\newblock URL \url{https://epubs.siam.org/doi/abs/10.1137/050622328}.

\bibitem[Němeček et~al.(2025)Němeček, Pevný, and Mareček]{nemecekGeneratingLikelyCounterfactuals2025}
Jiří Němeček, Tomáš Pevný, and Jakub Mareček.
\newblock Generating likely counterfactuals using sum-product networks.
\newblock In \emph{The thirteenth international conference on learning representations}, 2025.
\newblock URL \url{https://openreview.net/forum?id=rGyi8NNqB0}.

\bibitem[Pagnoncelli et~al.(2009)Pagnoncelli, Ahmed, and Shapiro]{pagnoncelliSampleAverageApproximation2009}
B.~K. Pagnoncelli, S.~Ahmed, and A.~Shapiro.
\newblock Sample {Average} {Approximation} {Method} for {Chance} {Constrained} {Programming}: {Theory} and {Applications}.
\newblock \emph{Journal of Optimization Theory and Applications}, 142\penalty0 (2):\penalty0 399--416, August 2009.
\newblock ISSN 0022-3239, 1573-2878.
\newblock \doi{10.1007/s10957-009-9523-6}.
\newblock URL \url{http://link.springer.com/10.1007/s10957-009-9523-6}.

\bibitem[Peharz et~al.(2020{\natexlab{a}})Peharz, Lang, Vergari, Stelzner, Molina, Trapp, Broeck, Kersting, and Ghahramani]{peharzEinsumNetworksFast2020}
Robert Peharz, Steven Lang, Antonio Vergari, Karl Stelzner, Alejandro Molina, Martin Trapp, Guy Van~Den Broeck, Kristian Kersting, and Zoubin Ghahramani.
\newblock Einsum {Networks}: {Fast} and {Scalable} {Learning} of {Tractable} {Probabilistic} {Circuits}.
\newblock In \emph{Proceedings of the 37th {International} {Conference} on {Machine} {Learning}}, pp.\  7563--7574. PMLR, November 2020{\natexlab{a}}.
\newblock URL \url{https://proceedings.mlr.press/v119/peharz20a.html}.

\bibitem[Peharz et~al.(2020{\natexlab{b}})Peharz, Vergari, Stelzner, Molina, Shao, Trapp, Kersting, and Ghahramani]{peharzRandomSumProductNetworks2020}
Robert Peharz, Antonio Vergari, Karl Stelzner, Alejandro Molina, Xiaoting Shao, Martin Trapp, Kristian Kersting, and Zoubin Ghahramani.
\newblock Random {Sum}-{Product} {Networks}: {A} {Simple} and {Effective} {Approach} to {Probabilistic} {Deep} {Learning}.
\newblock In \emph{Proceedings of {The} 35th {Uncertainty} in {Artificial} {Intelligence} {Conference}}, pp.\  334--344. PMLR, August 2020{\natexlab{b}}.
\newblock URL \url{https://proceedings.mlr.press/v115/peharz20a.html}.

\bibitem[Poon \& Domingos(2011)Poon and Domingos]{poonSumproductNetworksNew2011}
Hoifung Poon and Pedro Domingos.
\newblock Sum-product networks: {A} new deep architecture.
\newblock In \emph{2011 {IEEE} {International} {Conference} on {Computer} {Vision} {Workshops} ({ICCV} {Workshops})}, pp.\  689--690, November 2011.
\newblock \doi{10.1109/ICCVW.2011.6130310}.
\newblock URL \url{https://ieeexplore.ieee.org/abstract/document/6130310}.

\bibitem[Porras et~al.(2023)Porras, Domínguez, Morales, and Pineda]{porrasTightCompactSample2023}
Álvaro Porras, Concepción Domínguez, Juan~Miguel Morales, and Salvador Pineda.
\newblock Tight and {Compact} {Sample} {Average} {Approximation} for {Joint} {Chance}-{Constrained} {Problems} with {Applications} to {Optimal} {Power} {Flow}.
\newblock \emph{INFORMS Journal on Computing}, 35\penalty0 (6):\penalty0 1454--1469, November 2023.
\newblock ISSN 1091-9856.
\newblock \doi{10.1287/ijoc.2022.0302}.
\newblock URL \url{https://pubsonline.informs.org/doi/abs/10.1287/ijoc.2022.0302}.

\bibitem[Prékopa(1995)]{prekopaStochasticProgramming1995}
András Prékopa.
\newblock \emph{Stochastic programming}, volume 324 of \emph{Mathematics and its applications}.
\newblock Springer, Dordrecht, 1 edition, 1995.
\newblock ISBN 978-0-7923-3482-8.
\newblock \doi{10.1007/978-94-017-3087-7}.
\newblock URL \url{https://link.springer.com/book/10.1007/978-94-017-3087-7}.

\bibitem[Römisch(2009)]{romischScenarioReductionTechniques2009}
Werner Römisch.
\newblock Scenario {Reduction} {Techniques} in {Stochastic} {Programming}.
\newblock In Osamu Watanabe and Thomas Zeugmann (eds.), \emph{Stochastic {Algorithms}: {Foundations} and {Applications}}, pp.\  1--14, Berlin, Heidelberg, 2009. Springer.
\newblock ISBN 978-3-642-04944-6.
\newblock \doi{10.1007/978-3-642-04944-6_1}.

\bibitem[Seng et~al.(2025)Seng, Busch, Prasad, Dhami, Mundt, and Kersting]{sengScalingProbabilisticCircuits2025}
Jonas Seng, Florian~Peter Busch, Pooja Prasad, Devendra~Singh Dhami, Martin Mundt, and Kristian Kersting.
\newblock Scaling {Probabilistic} {Circuits} via {Data} {Partitioning}.
\newblock In \emph{Proceedings of the {Forty}-first {Conference} on {Uncertainty} in {Artificial} {Intelligence}}, pp.\  3701--3717. PMLR, July 2025.
\newblock URL \url{https://proceedings.mlr.press/v286/seng25a.html}.

\bibitem[Song et~al.(2014)Song, Luedtke, and Küçükyavuz]{songChanceConstrainedBinaryPacking2014}
Yongjia Song, James~R. Luedtke, and Simge Küçükyavuz.
\newblock Chance-{Constrained} {Binary} {Packing} {Problems}.
\newblock \emph{INFORMS Journal on Computing}, 26\penalty0 (4):\penalty0 735--747, November 2014.
\newblock ISSN 1091-9856.
\newblock \doi{10.1287/ijoc.2014.0595}.
\newblock URL \url{https://pubsonline.informs.org/doi/abs/10.1287/ijoc.2014.0595}.

\bibitem[Van Der~Laan et~al.(2022)Van Der~Laan, Teunter, Romeijnders, and Kilic]{vanderlaanDatadrivenNewsvendorProblem2022}
Niels Van Der~Laan, Ruud~H. Teunter, Ward Romeijnders, and Onur~A. Kilic.
\newblock The data-driven newsvendor problem: {Achieving} on-target service-levels using distributionally robust chance-constrained optimization.
\newblock \emph{International Journal of Production Economics}, 249:\penalty0 108509, July 2022.
\newblock ISSN 09255273.
\newblock \doi{10.1016/j.ijpe.2022.108509}.
\newblock URL \url{https://linkinghub.elsevier.com/retrieve/pii/S0925527322001025}.

\bibitem[Vielma(2015)]{vielmaMixedIntegerLinear2015}
Juan~Pablo Vielma.
\newblock Mixed {Integer} {Linear} {Programming} {Formulation} {Techniques}.
\newblock \emph{SIAM Review}, 57\penalty0 (1):\penalty0 3--57, January 2015.
\newblock ISSN 0036-1445.
\newblock \doi{10.1137/130915303}.
\newblock URL \url{https://epubs.siam.org/doi/10.1137/130915303}.

\bibitem[Zhang et~al.(2025)Zhang, Wang, Arenas, and Broeck]{zhangRestructuringTractableProbabilistic2025}
Honghua Zhang, Benjie Wang, Marcelo Arenas, and Guy Van~den Broeck.
\newblock Restructuring {Tractable} {Probabilistic} {Circuits}.
\newblock In \emph{Proceedings of {The} 28th {International} {Conference} on {Artificial} {Intelligence} and {Statistics}}, pp.\  2566--2574. PMLR, April 2025.
\newblock URL \url{https://proceedings.mlr.press/v258/zhang25f.html}.

\end{thebibliography}

\clearpage
\suppressfloats[t]
\appendix
\raggedbottom

The appendix has two parts.
The first supports the method and \autoref{sec:experiments}: Appendix~\ref{app:notation} sets out notation, Appendix~\ref{app:encoding} develops the piecewise-linear MILP encoding for solvers without native nonlinear constraints, and Appendix~\ref{app:revised-pipeline} gives the experimental settings.
The second part, from Appendix~\ref{app:submitted-campaign} on, studies the piecewise-linear encoding on SPNs fitted by joint maximum likelihood; it defines the instances that \autoref{sec:experiments} reuses and ablates the encoding's knots, training-set size and cuts.

\section[Notation and Conventions]{Notation and Conventions}
\label{app:notation}

Lowercase letters are used to represent scalar or vector values.
Vectors are not distinguished by boldface, and subscripts indicate their coordinates.
All logarithms are natural logarithms.
Uppercase letters such as $X$, $\Xi$, and $Y$ represent random variables or vectors, with their realizations denoted as $x$, $\xi$, and $y$, respectively.
Calligraphic letters are used to denote sets or the loss function $\Ls$, while $\R$ represents the set of real numbers.
Superscripts in parentheses are used to index observations. Hats indicate encoded approximations unless specified otherwise; $\widetilde{r}_\theta$ represents encoded risk, and $\risktrue$ denotes population risk.
Tables \ref{tab:notation-core} and \ref{tab:notation-encoding} organize the shared notation by use, while experiment-specific symbols are defined locally.

\begin{table}[!ht]
    \caption{Core mathematical notation. Symbols with several uses are qualified by context.}
    \label{tab:notation-core}
    \small
    \begin{center}
    \renewcommand{\arraystretch}{0.96}
    \begin{tabular}{@{}p{0.27\linewidth}p{\dimexpr0.73\linewidth-2\tabcolsep\relax}@{}}

        \toprule
        \multicolumn{2}{@{}c}{\textbf{General notation and operators}} \\
        \midrule

        $\Probu{}{\cdot}$ & Population probability under the stated uncertainty law. \\
        $\Expect{\cdot}$ & Expectation under the stated uncertainty distribution. \\
        $\EmpProb{\Nsaa}$ & Empirical distribution assigning uniform mass to the $\Nsaa$ uncertainty draws. \\
        $\BBrack{\cdot}$ & Indicator of an event. \\
        $\Phi,\ \Phi^{-1}$ & Standard normal cumulative distribution function and its inverse. \\
        $\Ntrain$ & Number of labeled training rows. \\
        $\Nsaa$ & Number of uncertainty draws in SAA. \\
        $\Nscen$ & Number of draws in scenario enforcement. \\

        \midrule
        \multicolumn{2}{@{}c}{\textbf{Chance-constrained optimization}} \\
        \midrule
        
        $x$ & Candidate decision. \\
        $\mathcal X$ & Decision domain satisfying deterministic restrictions, including integrality. \\
        $\Xi,\ \xi$ & Random uncertainty and a realization of it. \\
        $f(x)$ & Deterministic optimization objective. \\
        $g(x)$ & Deterministic inequality restrictions. \\
        $h(x)$ & Deterministic equality restrictions. \\
        $G(x,\xi)$ & Violation function: $G>0$ violates the requirement; $G\le0$ satisfies it. \\
        $\eps$ & Allowed violation probability; finite log encodings require $0<\eps<1$. \\
        $\risktrue(x)$ & Population violation probability at decision $x$. \\
        $r_\theta(x),\ \widetilde r_\theta(x)$ & Native fitted-model risk and its encoded approximation. \\
        
        \midrule
        \multicolumn{2}{@{}c}{\textbf{Probabilistic models and SPNs}} \\
        \midrule
        
        $X$ & Sampled decision variable. \\
        $p_X,\ \Densu{X}{x}$ & Decision-design distribution and its density or mass at $x$. \\
        $Y,\ y$ & Violation label and its value: $Y=\BBrack{G(X,\Xi)>0}$. \\
        $p_\theta$ & Learned joint density or mass function. \\
        $\theta$ & Fitted model parameters, fixed during optimization. \\
        $\Densu{\theta}{x,y}$ & Decision--label joint density or mass after integrating out uncertainty. \\
        $\Densu{\theta}{x}$ & Decision marginal of the fitted model. \\
        $\Probu{\theta}{Y=1\cond X=x}$ & Learned conditional violation probability. \\
        $\Ls(\theta)$ & Training loss $\Ls_{\mathrm{cond}}+\lambda\Ls_{\mathrm{joint}}$ (\autoref{eq:balanced-loss}). \\
        $\Ls_{\mathrm{cond}},\ \Ls_{\mathrm{joint}}$ & Conditional NLL of the label; joint NLL divided by the number $D$ of modeled variables. \\
        $\lambda,\ \alpha$ & Weight of the joint term, set so that it contributes a fraction $\alpha$ of the conditional gradient on $\theta_s$. \\
        $\theta_s$ & Parameters both loss terms act on: mixture weights, decision and label leaves. \\
        $\delta$ & Floor on decision leaves. \\
        $K$ & Number of components of a single-sum mixture. \\
        $\omega_k,\ p_k(\cdot),\ q_k$ & Weight, distribution and violation probability $p_k(y{=}1)$ of mixture component $k$. \\
        $v$ & Circuit-node index. \\
        $j$ & Child index at a sum or product node. \\
        $\operatorname{ch}(v)$ & Children of circuit node $v$. \\
        $o_v$ & Output of node $v$. \\
        $\ell_v$ & Density or probability-mass function at leaf $v$. \\
        $\omega_{vj}$ & Nonnegative weight from sum node $v$ to child $j$; weights sum to one. \\
        
        \bottomrule
    \end{tabular}
    \end{center}
\end{table}

\begin{table}[!ht]
    \caption{Mixed-integer linear optimization encoding notation. Root subscripts identify the fixed label ($0$ or $1$) or a marginalized label.}
    \label{tab:notation-encoding}
    \begin{center}
    \small
    \begin{tabular}{@{}p{0.30\linewidth}p{\dimexpr0.70\linewidth-2\tabcolsep\relax}@{}}
 
        \toprule
        \multicolumn{2}{@{}c}{\textbf{Log-space quantities}} \\
        \midrule
 
        $z_v,\ \widehat z_v$ & Native log output $\log o_v$ and the encoded approximation at node $v$. \\
        $\SPNmio{x,1},\ \SPNmio{x}$ & Encoded roots approximating $\log\Densu{\theta}{x,1}$ and $\log\Densu{\theta}{x}$. \\
        $\zviol,\ \zsafe$ & Root log outputs with $Y$ fixed to $1$ and $0$, respectively. \\
        $\zmarg$ & Root log output with $Y$ marginalized. \\
        
        \midrule
        \multicolumn{2}{@{}c}{\textbf{Sum-node transformation}} \\
        \midrule
        
        $m,\ m_v$ & Number of retained children of a sum node (of node $v$). \\
        $t_j$ & Weighted child log contribution $\log\omega_{vj}+z_j$. \\
        $t_{\max}$ & Maximum child score $\max_j t_j$.\\
        $u_j$ & Shifted score $t_j-t_{\max}\le0$. \\
        $L$ & Lower clamp $-L$ on the shifted scores in the exact encoding (\autoref{sec:exact-encoding}). \\
        $e_j$ & Encoded exponential value $\widehat E(u_j)$ for child $j$. \\
        $\Qexp$ & Sum of encoded exponentials, $\sum_j e_j\in[1,m]$. \\
        $F_v(t),\ \widehat F_v(t)$ & Native and encoded sum-node outputs at fixed child scores $t$. \\
        
        \midrule
        \multicolumn{2}{@{}c}{\textbf{PWL approximation}} \\
        \midrule
        
        $\widehat E$ & PWL approximation to $\exp$ on shifted scores. \\
        $\widehat H$ & PWL approximation to $\log$ on summed contributions. \\
        $f,\ \widehat f$ & Function and its interpolant in the generic PWL construction. \\
        $u,\ \pwlout$ & PWL input and output, with $\pwlout=\widehat f(u)$. \\
        $a_0,\ldots,a_R$ & Ordered interpolation knots. \\
        $R,\ r$ & Number of PWL segments and segment index. \\
        $\delta_{E,v}$ & Uniform error of the full exponential table at node $v$, including its guard. \\
        $\delta_{H,v}$ & Uniform logarithm-approximation error at node $v$. \\
        $\eta_v$ & Local log-output error bound $m_v\delta_{E,v}+\delta_{H,v}$. \\
        $\Delta_v$ & Propagated uniform log-error bound at node $v$. \\
        $\Dviol,\ \Dsafe$ & Log-error bounds for roots with $Y=1$ and $Y=0$. \\
        $\Dmarg$ & Log-error bound for the marginalized root. \\
        
        \midrule
        \multicolumn{2}{@{}c}{\textbf{Auxiliary variables, bounds, and indices}} \\
        \midrule
        
        $d_j$ & Binary selector of a maximizing child; exactly one is active. \\
        $b_r$ & Binary selector for PWL segment $r$. \\
        $\alpha_r,\ \beta_r$ & Nonnegative endpoint weights on segment $r$; $\alpha_r+\beta_r=b_r$. \\
        $\mathcal K_i$ & Categories of decision coordinate $i$. \\
        $d_{ik}$ & Exactly-one indicator for category $k\in\mathcal K_i$. \\
        $\underline t_j,\ \overline t_j$ & Lower and upper bounds on child score $t_j$. \\
        $\underline t,\ \overline t$ & Smallest lower bound and largest upper bound on child scores. \\
        $\Bshift,\ \Bshift_v$ & Width of a shifted-score interval $[-\Bshift,0]$, optionally indexed by node. \\
        $\queryidx\in\{1,0,\mathrm{marg}\}$ & Query-root index: violation label, success label, or marginalized label. \\
        
        \bottomrule
    \end{tabular}
    \end{center}
\end{table}

\section[MILP Encoding of SPNs]{MILP Encoding of SPNs}
\label{app:encoding}
\label{app:optimization-implementation}

\subsection[Overview]{Overview}
\label{app:encoding-overview}

This appendix concludes the construction of probability queries discussed in \autoref{sec:compilation}.
As previously explained, both the numerator and denominator utilize the same decision variables along with fixed fitted parameters.
Uncertainty is marginalized in both queries; however, the violation label is only fixed in the numerator.
The root outputs denoted in the main text by $\SPNmio{x,1}$ and $\SPNmio{x}$ are written here as $\zhatviol(x)$ and $\zhatmarg(x)$, respectively.

The encoding operates in log space, converting product-node computations into sums of child outputs.
The following subsections explain how we propose to encode leaf nodes under this regime, and the special case of the sum-node operations, comparing max approximation against the piecewise-linear counterpart.
We then provide numerical safeguards and error bounds that could be considered when implementing the encoding.
The node-level construction applies to smooth, decomposable circuits with supported leaf encodings and finite valid bounds. The experiments evaluate only shallow fixed mixtures and therefore do not establish computational scalability for deeper circuits.

\subsection{Piecewise-Linear Approximation of Sum Nodes}
\label{app:pwl-main}

Max approximation underestimates each marginal, but their ratio can err in either direction.
We retain all child contributions using refinable piecewise-linear (PWL) approximations in log space.
For a node output $o_v>0$, define its log output as $z_v=\log o_v$.
In the case of a sum node with $m$ children, we express the contribution to the parent node as $t_j=\log\omega_{vj}+z_j$, where the weights $\omega_{vj}$ are fixed and positive after removing zero-weight edges.
We set $t_{\max}=\max_j t_j$ and define the shifted inputs as $u_j=t_j-t_{\max}$.
Thus, for a sum node, this log output takes the form
\begin{equation}
    \textstyle
    z_v = \log\sum_{j=1}^m e^{t_j} = t_{\max}+\log\left(\sum_{j=1}^m e^{u_j}\right).
    \label{eq:logsum}
\end{equation}
Replacing the exponential and logarithm by PWL interpolants $\widehat E$ and $\widehat H$ on bounded domains gives
\begin{equation}
    \textstyle
    \widehat z_v=t_{\max}+\widehat H\!\left(\sum_{j=1}^m\widehat E(u_j)\right).
    \label{eq:pwl-sum}
\end{equation}
Each interpolant has a MILP representation using segment-selection variables, and additional knots allow its accuracy to be refined.
Binary selection and big-$M$ constraints enforce the maximum independently of the objective, extending the formulation of \citet[Section~4]{nemecekGeneratingLikelyCounterfactuals2025}.
Sum nodes with a single child require no approximation.
Formulation size depends on the retained circuit, leaf encodings, and PWL knot counts, without individual attachments for training observations.
The following subsections give the details: leaf and maxima encoding (Appendix~\ref{app:spn-encoding}), the complete PWL formulation and its bounds (Appendix~\ref{app:pwl-construction}), and the numerical settings (Appendix~\ref{app:encoding-settings}).

\parhead{Approximation error.}
Local PWL approximation errors propagate through the circuit and can change whether the encoded constraint accepts a decision.
Finer approximations reduce interpolation error but enlarge the formulation.
The circuit structure allows local error bounds to be propagated to the final conditional probability query.
Propagated error bounds can conservatively tighten the constraint for the fitted SPN (Appendices~\ref{app:approximation-error}--\ref{app:complete-constraint}); the experiments use the nominal encoding, so its certificates do not guarantee population feasibility.

\parhead{Strengthening the compiled formulation.}
Relaxing discrete decisions weakens their links to auxiliary circuit variables.
We therefore tighten variable and PWL domains with propagated affine and conditional bounds and derive callback cuts from the compiled query.
These cuts exclude either one infeasible decision or a certified infeasible binary face or categorical group, without using population risk.
In matched ablations, cut insertion tightens all six bounds, improves two knapsack incumbents, and yields four optimality certificates versus none without cuts (Appendix \ref{app:search-mechanisms}).

\subsection[Leaf Nodes and Marginalization]{Leaf Nodes and Marginalization}
\label{app:spn-encoding}

The encoding uses logarithmic functions, which require that all retained leaf values and query outputs are positive.
We remove zero-weight edges and floor discrete leaf masses at $10^{-12}$ before taking logarithms.
If this flooring alters a fitted mass, it is necessary to account for its impact on the query within any error bounds related to native inference.
A zero denominator renders the conditional probability undefined, while a zero numerator gives zero risk and a log-risk of $-\infty$, which the finite encoding cannot represent.
Detailed information about the experimental policies can be found in Appendix \ref{app:encoding-settings}, and the error accounting is described in Appendix \ref{app:approximation-error}.

\autoref{tab:leaf-encodings} summarizes the representations for a retained leaf $v$ with density or mass $\ell_v$.
After the stated floor, finite-domain leaves use exact log lookups; categorical indicators satisfy $\sum_{k\in\mathcal K_i}d_{ik}=1$.
A normalized marginalized leaf contributes $\log 1=0$, while continuous decision leaves in the scalar diagnostic use a bounded PWL approximation.
For the campaign mixtures, each component log score sums the decision lookups and constants; the mixture root still requires log-sum-exp, encoded in the following subsections.
\begin{table}[tb]
    \caption{Log-space representations for retained leaves. The first four are exact under the stated positive-support condition; continuous log densities use a declared PWL approximation.}
    \label{tab:leaf-encodings}
    \center
    \begin{tabular}{@{}ll@{}}
        \toprule
        Leaf treatment & Representation of $z_v$ \\
        \midrule
        Binary decision
            & $(1-x_i)\log\ell_v(0)+x_i\log\ell_v(1)$ \\
        Categorical decision
            & $\sum_{k\in\mathcal K_i}d_{ik}\log\ell_v(k)$ \\
        Fixed label $Y=\bar y$
            & $\log\ell_v(\bar y)$ \\
        Marginalized variable
            & $\log 1=0$ \\
        Continuous variable
            & PWL approximation of $\log\ell_v(x_i)$ \\
        \bottomrule
    \end{tabular}
\end{table}

\subsection[Maximum Encoding]{Maximum Encoding}
\label{app:maximum-encoding}

After the considerations in the previous section, each retained weighted child has a finite log score $t_j$.
Flooring, leaf interpolation, or approximation at earlier circuit nodes can change that score, so the bounds $t_j\in[\underline t_j,\overline t_j]$ must cover the encoded values.
Let $\overline t=\max_j\overline t_j$ and introduce binary selectors $d_j$.
The constraints
\begin{equation}
    \textstyle
    \sum_{j=1}^m d_j=1,\qquad
    t_{\max}\ge t_j,\qquad
    t_{\max}\le t_j+(\overline t-\underline t_j)(1-d_j),\qquad
    d_j\in\{0,1\}
    \label{eq:appendix-maximum}
\end{equation}
Exactly one child is selected ($d_j=1$).
For that child, the third inequality becomes $t_{\max}\le t_j$; together with $t_{\max}\ge t_j$ for every child, this makes $t_j$ the maximum.
For an unselected child, the big-$M$ coefficient $(\overline t-\underline t_j)$ makes the third inequality nonrestrictive: the maximum cannot exceed $\overline t$, and that child's score cannot fall below $\underline t_j$.
Thus the constraints enforce $t_{\max}=\max_j t_j$ regardless of the optimization objective.
The lower inequalities extend the branch-selection formulation of \citet[Section~4]{nemecekGeneratingLikelyCounterfactuals2025}, which invokes likelihood maximization for tightness.
Replacing log-sum-exp by this maximum satisfies
\begin{equation}
    \textstyle
    0 \le \log\!\left(\sum_{j=1}^m e^{t_j}\right)-t_{\max}\le\log m,
    \label{eq:appendix-max-gap}
\end{equation}
so max approximation underestimates the sum-node output, with the upper bound attained by equal contributions.
For retained finite scores, the gap vanishes only when $m=1$; with multiple children, every $e^{t_j}$ is positive and the gap is strictly positive.
If zero-valued contributions are allowed before finite-log pruning, equality instead requires only one positive contribution.
Marginalization can make several branches contribute even in deterministic circuits \citep[Section~8.2]{choiProbabilisticCircuitsUnifying2020}.
Our construction instead uses $t_{\max}$ to shift the inputs and retains the remaining contributions through the PWL correction developed next.

\subsection[Piecewise-Linear Exponential]{Piecewise-Linear Exponential}
\label{app:pwl-construction}

With $t_{\max}$ encoded as in Appendix~\ref{app:maximum-encoding}, the shifted inputs $u_j=t_j-t_{\max}$ are nonpositive, and at least one equals zero.
To approximate their exponential values, we use piecewise-linear (PWL) interpolation: for a function $f:\R \to \R$, we evaluate it at ordered points $a_0<\cdots<a_R$ (called knots) and connect neighboring points on its graph with straight lines.
This defines the function $\widehat f$.
For an input $u$, the encoding selects a segment containing $u$ and interpolates between its endpoints to obtain $\pwlout=\widehat f(u)$.
We represent the selection with binary variables $b_r$:
\begin{subequations}
    \label{eq:pwl-graph}
    \begin{equation}
        \textstyle
        \sum_{r=1}^R b_r=1,\qquad b_r\in\{0,1\},\quad r=1,\ldots,R.
        \label{eq:pwl-selection}
    \end{equation}
    We then use weights $\alpha_r$ and $\beta_r$ to describe the position between the left and right endpoints.
    Linking these weights to $b_r$ makes them sum to one on the selected segment and zero on every other segment:
    \begin{equation}
        \textstyle
        \alpha_r+\beta_r=b_r,\qquad \alpha_r,\beta_r\ge0,\quad r=1,\ldots,R.
        \label{eq:pwl-weights}
    \end{equation}
    The weights must reproduce the input $u$ from the endpoint locations $a_{r-1}$ and $a_r$:
    \begin{equation}
        \textstyle
        u=\sum_{r=1}^R(a_{r-1}\alpha_r+a_r\beta_r).
        \label{eq:pwl-input}
    \end{equation}
    Applying those same weights to the endpoint values $f(a_{r-1})$ and $f(a_r)$ places the output on the line joining them:
    \begin{equation}
        \textstyle
        \pwlout=\sum_{r=1}^R\bigl(f(a_{r-1})\alpha_r+f(a_r)\beta_r\bigr).
        \label{eq:pwl-output}
    \end{equation}
\end{subequations}
Together, these constraints enforce $\pwlout=\widehat f(u)$ using only linear expressions, since the knot locations and function values are fixed coefficients.
To bound the exponential inputs, let $\underline t=\min_j\underline t_j$ be the smallest child-score lower bound.
The maximum score cannot exceed $\overline t$ from Appendix~\ref{app:maximum-encoding}, so every shifted input $u_j=t_j-t_{\max}$ lies in $[-\Bshift,0]$, where $\Bshift=\overline t-\underline t$.
We construct $\widehat E$ on this interval, with a knot at zero so that $\widehat E(0)=1$.

The constraints in \autoref{eq:pwl-graph} give the explicit disaggregated convex-combination (DCC) MILP formulation used in our derivation \citep{vielmaMixedIntegerLinear2015}: each possible segment has a binary selector, and weights interpolate along the selected segment. Repeating this construction across the circuit introduces a binary for every segment of every PWL term. For computational convenience, the campaign implementation instead supplied each interpolation graph through Gurobi's special ordered set of type 2 (SOS2) interface, which permits positive weights at no more than two neighboring knots. With identical knots, endpoint values, and input domains, the DCC formulation and SOS2 interface represent the same PWL graph at feasible solutions; their extended formulations and continuous relaxations need not coincide. The solver may retain or reformulate the SOS2 sets according to its settings, and we make no claim that this implementation choice yields a stronger relaxation.

\subsection[Piecewise-Linear Logarithm]{Piecewise-Linear Logarithm}
\label{app:pwl-logarithm}

Let $\Qexp$ represent the sum of the approximate exponential values.
At least one of the shifted inputs $u_j$ is equal to zero, and the chosen exponential curve meets the conditions $\widehat{E}(0) = 1$ and $0 \leq \widehat{E}(u) \leq 1$ within its encoded domain.
As a result, one term of $\Qexp$ equals one, while the others lie within the interval $[0, 1]$.
This implies that $\Qexp$ falls within the range $[1, m]$.
Next, we construct a second PWL function $\widehat{H}$ over this interval to approximate $\log \Qexp$.
We then add $t_{\max}$ to obtain the approximate logarithmic output $\widehat{z}_v$ for the sum node.
By utilizing the constraints presented in \autoref{eq:pwl-graph} to encode both PWL functions, we achieve the desired representation
\begin{equation}
    \textstyle
    e_j=\widehat E(u_j),\qquad
    \Qexp=\sum_{j=1}^m e_j,\qquad \widehat z_v=t_{\max}+\widehat H(\Qexp).
    \label{eq:appendix-pwl-operations}
\end{equation}
The guarded curve used in the campaigns and its approximation-error accounting are described in Appendix~\ref{app:approximation-error}.

\subsection[Numerical Safeguards and Bounds]{Numerical Safeguards and Bounds}
\label{app:approximation-error}
\label{app:encoding-settings}

We use a guarded PWL exponential function for values of $ u_j \leq 0 $, where $e^{u_j}$ reflects each child's contribution relative to the largest contribution.
The guard function replaces this quantity with zero when $e^{u_j} \leq 10^{-3}$, which means we do not need detailed interpolation for the long negative tail.
A linear segment of width $10^{-3}$ in $u_j$ reconnects to the base curve.
The complete saved curve extends over $u_j \in [-500, 0]$, and only the parts necessary at each node may be retained during compilation.
Base exponential knots are spaced logarithmically based on input magnitude, while logarithmic knots encompass the sum of shifted contributions.

For a fixed fitted SPN, let $z_v(x)$ denote its native log output at node $v$ and $\widehat z_v(x)$ the output from exactly evaluating the encoded node.
We first bound the approximation error at a sum node, then show how local errors propagate through the circuit over the decision domain $\mathcal X$.
The sum-node bounds include the guarded curve, while any modified leaves contribute their own error bounds; all encoded inputs must lie within their approximation domains.
The reported campaigns used the nominal PWL constraint without these margins.
However, the derivation shows how local approximation errors propagate to the query roots and how validated bounds could support a conservative constraint for the fitted SPN.

\subsubsection{Local error at a sum node}

For fixed weighted child scores $t=(t_j)_{j=1}^{m_v}$ at sum node $v$, the construction in Appendices~\ref{app:maximum-encoding}--\ref{app:pwl-logarithm} gives the native and encoded outputs
\begin{equation}
      \textstyle
      F_v(t)=t_{\max}+\log\!\left(\sum_{j=1}^{m_v}e^{u_j}\right),
      \qquad \widehat F_v(t)=t_{\max}+\widehat H_v(\Qexp).
      \label{eq:appendix-local-functions}
\end{equation}
For each shifted input $u_j$, assume $0\le\widehat E_v(u_j)\le1$ and $\widehat E_v(0)=1$.
Consider that the shifted-input range $[-\Bshift_v,0]$ covers the encoded node.
We then define the errors over the full exponential and logarithm curves, including any guard:
\begin{equation}
      \textstyle
      \delta_{E,v}=\sup_{u\in[-\Bshift_v,0]}|\widehat E_v(u)-e^u|,
      \qquad
      \delta_{H,v}=\sup_{\Qexp\in[1,m_v]}|\widehat H_v(\Qexp)-\log \Qexp|.
      \label{eq:appendix-table-error}
\end{equation}
One shifted input is zero, contributing one to both $\sum_j e^{u_j}$ and $\Qexp$; all other terms lie in $[0,1]$.
Both sums therefore lie in $[1,m_v]$, where the logarithm is $1$-Lipschitz.
The $m_v$ exponential errors and the logarithm-table error in \autoref{eq:appendix-table-error} thus give
\begin{equation}
      \textstyle
      |\widehat F_v(t)-F_v(t)|\le\eta_v,
      \qquad \eta_v=m_v\delta_{E,v}+\delta_{H,v}.
      \label{eq:pwl-local-error}
\end{equation}
To verify \autoref{eq:pwl-local-error}, cancel the common $t_{\max}$ and add and subtract $\log\Qexp$.
This separates the logarithm-table error from the error in the summed exponential terms:
\begin{equation}
      \begin{aligned}
            \textstyle
            |\widehat F_v(t)-F_v(t)|
            &\textstyle
            =\left|\widehat H_v(\Qexp)-\log\sum_j e^{u_j}\right|\\
            &\textstyle
            \le|\widehat H_v(\Qexp)-\log\Qexp|
            +\left|\log\Qexp-\log\sum_j e^{u_j}\right|\\
            &\textstyle
            \le\delta_{H,v}+\left|\Qexp-\sum_j e^{u_j}\right|\\
            &\textstyle
            =\delta_{H,v}
            +\left|\sum_j\bigl(\widehat E_v(u_j)-e^{u_j}\bigr)\right|\\
            &\textstyle
            \le\delta_{H,v}+\sum_j|\widehat E_v(u_j)-e^{u_j}|\\
            &\textstyle
            \le\delta_{H,v}+m_v\delta_{E,v}.
      \end{aligned}
      \label{eq:appendix-local-proof}
\end{equation}
The proof holds the child scores fixed, isolating the approximation at this sum node.
For ordinary linear interpolation, the error is bounded by one eighth of the squared segment width times the largest absolute second derivative.
Since $|(e^u)''|\le1$ for $u\le0$ and $|(\log q)''|\le1$ for $q\ge1$, the ordinary exponential segments and the logarithm table satisfy
\begin{equation*}
 \textstyle
 |\widehat E_v(u)-e^u|\le h_{E,v}^2/8,\qquad
 \delta_{H,v}\le h_{H,v}^2/8.
\end{equation*}
Here $h_{E,v}$ and $h_{H,v}$ are the largest segment widths of the respective ordinary tables.
The first inequality alone does not bound $\delta_{E,v}$: that quantity also includes error from the exponential guard's plateau and transition.

\subsubsection{Propagation through the circuit}

Start with a uniform log-error bound $|\widehat z_\ell(x)-z_\ell(x)|\le\Delta_\ell$ for each retained leaf $\ell$.
An exactly represented leaf has $\Delta_\ell=0$; this includes normalized leaves replaced by one under marginalization.
These leaf bounds initialize a bottom-up recursion: when processing an internal node $v$, $\Delta_j$ is the bound already established for child $j$, whether a leaf or another internal node.
\begin{equation}
      \textstyle
      \Delta_v=
      \begin{cases}
            \textstyle \sum_{j\in\operatorname{ch}(v)}\Delta_j,
            & v\text{ is a product node},\\[2pt]
            \textstyle \max_{j\in\operatorname{ch}(v)}\Delta_j+\eta_v,
            & v\text{ is a sum node}.
      \end{cases}
      \label{eq:pwl-error-propagation}
\end{equation}
We now justify the two cases in \autoref{eq:pwl-error-propagation}.
At a product node, the exact and encoded log outputs are sums of their respective child outputs, so
\begin{equation}
      \textstyle
      |\widehat z_v-z_v|
      \le\sum_{j\in\operatorname{ch}(v)}|\widehat z_j-z_j|
      \le\sum_{j\in\operatorname{ch}(v)}\Delta_j.
      \label{eq:appendix-product-error}
\end{equation}
At a sum node, the exact log-sum-exp output changes by no more than the largest change in a child score: $|F_v(a)-F_v(b)|\le\max_j|a_j-b_j|$ for any child-score vectors $a$ and $b$.
Because the weights are unchanged, $t_j=\log\omega_{vj}+z_j$ and $\widehat t_j=\log\omega_{vj}+\widehat z_j$, so each contribution changes by at most $\Delta_j$.
Combining this with the local encoding error $\eta_v$ gives
\begin{equation}
      \begin{aligned}
            \textstyle
            |\widehat z_v-z_v|
            &\textstyle
            = |\widehat F_v\bigl(\,\widehat{t}\,\bigr)-F_v(t)|\\
            &\textstyle
            \le|\widehat F_v\bigl(\,\widehat{t}\,\bigr)-F_v\bigl(\,\widehat{t}\,\bigr)|
               +|F_v\bigl(\,\widehat{t}\,\bigr)-F_v(t)|\\
            &\textstyle
            \le\eta_v+\max_{j\in\operatorname{ch}(v)}\Delta_j.
      \end{aligned}
      \label{eq:appendix-sum-error}
\end{equation}
Starting from the leaf bounds, these cases establish by induction that $|\widehat z_v(x)-z_v(x)|\le\Delta_v$ throughout $\mathcal X$, including at the violation numerator and marginalized denominator roots.
Shared subgraphs do not invalidate the bounds; no independence of approximation errors is assumed.
For a sum node with one child and an exact encoding, $\eta_v=0$.

\subsection[Complete Chance-Constraint Formulation]{Complete Chance-Constraint Formulation}
\label{app:complete-constraint}

The chance constraint in \autoref{eq:compiled} is formulated using two different encodings of the fitted SPN from each experiment.
Both encodings use the same decision variable $x$ but employ separate auxiliary variables to marginalize $\Xi$.
However, only the numerator is constrained to ensure that $Y = 1$.
Each encoding enforces equalities for leaves, products, maxima, and PWL functions, as described in Appendices \ref{app:spn-encoding} to \ref{app:pwl-logarithm}.
The outputs of their queries, denoted as $\zhatviol$ and $\zhatmarg$, satisfy the condition $\zhatviol - \zhatmarg \leq \log \eps$, along with the deterministic decision restrictions defined by the problem.

Let $\zviol$ and $\zmarg$ be the native fitted-SPN log outputs.
Suppose $\Dviol$ and $\Dmarg$ bound the errors of their encoded outputs for every $x\in\mathcal X$, as derived in Appendix \ref{app:approximation-error}.
The native log violation probability then satisfies the following upper bound:
\begin{equation}
      \textstyle
      \zviol-\zmarg\le\zhatviol-\zhatmarg+\Dviol+\Dmarg.
      \label{eq:appendix-log-risk-bound}
\end{equation}
Consequently, the following stronger encoded constraint is sufficient for feasibility under the fitted SPN:
\begin{equation}
      \textstyle
      \zhatviol-\zhatmarg+\Dviol+\Dmarg\le\log\eps.
      \label{eq:conservative-violation}
\end{equation}
The same reasoning applies to a success query that fixes $Y=0$.
Let $\zsafe$ be its native log output and $\Dsafe$ its encoding-error bound.
The following constraint ensures a fitted-SPN success probability of at least $1-\eps$.
\begin{equation}
      \textstyle
      \zhatsafe-\zhatmarg-\Dsafe-\Dmarg\ge\log(1-\eps).
      \label{eq:conservative-success}
\end{equation}
Both queries are encoded separately, so their approximate probabilities need not sum to one.

Applying these constraints would require error bounds valid for every decision in $\mathcal X$, including any changes to the leaves, and allowances for numerical solver error.
The reported campaigns did not validate or impose such margins; they used the nominal PWL constraint.
Even a validated margin would certify feasibility only under the fitted SPN, not the unknown true distribution.

\section[Experimental Details]{Experimental Details}
\label{app:revised-pipeline}

\begin{table}[tb]
\footnotesize
\caption{Settings of the two benchmarks: problem-specific choices above, shared ones below.}
\label{tab:settings}
\begin{center}
\begin{tabular}{@{}lll@{}}
\toprule
Setting & Knapsack & Newsvendor \\
\midrule
Decisions & binary, 10--200 items & integer orders, 50 products \\
Violation & load above capacity (algebraic) & over 32 lost units (simulator) \\
Decision leaves & Bernoulli & beta-binomial \\
Components $K$ & 32 & 128 \\
Training decisions & uniform & structure-informed (Appendix~\ref{app:large-newsvendor}) \\
Training rows & 1.0--3.7 million & 10 million \\
Training length & 10 epochs, minibatch 16,384 & 3,000 steps, minibatch 65,536 \\
\midrule
Loss & \multicolumn{2}{l}{conditional plus balanced joint term, $\alpha=0.03$ (\autoref{eq:balanced-loss})} \\
Leaf floor & \multicolumn{2}{l}{$\delta=0.02$} \\
Optimizer & \multicolumn{2}{l}{Adam, learning rate $10^{-2}$, cosine schedule} \\
Checkpoint & \multicolumn{2}{l}{lowest conditional NLL on separate rows drawn like the training rows} \\
Encoding & \multicolumn{2}{l}{exact (\autoref{eq:exact-mixture}), exponents clamped at $-15$} \\
Solver & \multicolumn{2}{l}{Gurobi 13.0.2, zero optimality gap} \\
Validation & \multicolumn{2}{l}{limits $\eps/4,\eps/2,3\eps/4,\eps$; $10^5$ fresh simulations, 95\% Wilson bound} \\
\bottomrule
\end{tabular}
\end{center}
\end{table}

\autoref{tab:settings} lists the settings of both benchmarks. In \autoref{eq:exact-mixture}, with shifted score $u_k=t_k-t_{\max}$, components with $q_k>\eps$ use $e^{\max(u_k,-L)}$, which over-estimates their contribution, and components with $q_k<\eps$ use $e^{\max(u_k,-L)}-e^{-L}$, which under-estimates it; we use $L=15$. The leaf floor $\delta$ keeps Bernoulli parameters in $[\delta,1-\delta]$ and mixes each beta-binomial leaf with the uniform distribution over its range, with weight $\delta$.

\subsection{Large Newsvendor with Substitution} \label{app:large-newsvendor}
\parhead{Instance.}
Fifty products form ten substitution groups of five.
Product $i$ has mean demand $\mu_i\sim\mathcal U(5,20)$, price $p_i\sim\mathcal U(5,15)$, unit cost $c_i=p_i\,u_i$ with $u_i\sim\mathcal U(0.2,0.4)$, fixed ordering cost $f_i\sim\mathcal U(3,10)$, size $a_i\in\{1,2,3\}$ and order cap $U_i=\min(40,\max(10,\lceil2.2\mu_i\rceil))$, which gives caps from 12 to 40 and $\prod_i(U_i+1)\approx10^{72.2}$ orders.
Orders satisfy the storage budget $\sum_i a_iq_i\le2{,}600$.
Demand is Poisson with rate $\mu_i M G_{g(i)} P_i$, where the market, group and product factors are independent gamma variables with mean one and shapes 50, 30 and 10, which makes demand correlated within groups and overdispersed.

\parhead{Simulator and violation.}
Customers of each group are served in a uniformly random order.
A customer whose product is in stock buys it; otherwise, with probability 0.45, the customer buys one uniformly chosen in-stock product of the same group, and is lost if none remains or with the complementary probability.
The violation event is that more than 32 units of demand (5\% of total mean demand) are lost.

\parhead{Objective.}
All methods maximize $\sum_i\bigl(p_i\,\mathbb E\min(D_i,q_i)-c_iq_i\bigr)-\sum_i f_i\,\BBrack{q_i>0}$, the expected profit without substitution, which is separable and tabulated per product and order level from $10^6$ demand draws; this is the profit reported in \autoref{sec:newsvendor-revised}.

\parhead{Training design.}
Training orders are fixed in advance from the caps and the budget only, without risk estimates or solutions.
Half the rows draw a fill level $f\sim\mathcal U(0.5,1.15)$ and set $q_i=\mathrm{round}(fU_i(1+0.35z_i))$ with standard normal $z_i$, clipped to $\{0,\ldots,U_i\}$, then set each product to zero with probability 0.05 or to its cap with probability 0.1.
The other half draws $f\sim\mathcal U(0.95,1.25)$ and $q_i=\mathrm{round}(fU_i(1+0.2z_i))$, with zero or cap probabilities 0.03 and 0.15, which concentrates orders near full use of the budget, where the chance constraint binds.
Orders over budget are scaled into it.
Each row pairs an order with one independent demand realization and the simulated violation label.
We generate 10 million training rows and 1 million separate rows for checkpoint selection.
On 2,000 training orders simulated 20,000 times each, 17.8\% have true risk at most 5\%, against 0.75\% for the first half of the design alone.

\parhead{Ablations.}
\autoref{tab:ablations-newsvendor} ablates the choices specific to this problem: the ordinal decision leaves and the training design.

\parhead{Training and optimization.}
TPM uses $K=128$, $\alpha=0.03$ and $\delta=0.02$, and trains for 3,000 Adam steps (learning rate $10^{-2}$, cosine schedule) on minibatches of 65,536 rows, keeping the checkpoint with the lowest conditional NLL on 200,000 of these separate rows (evaluated every 200 steps).
The MILP has one-hot order selectors, the budget, the tabulated objective and \autoref{eq:exact-mixture}, with a MIP start taken from training-design orders the fitted model accepts.
Gurobi 13.0.2 runs with 10 threads, zero optimality gap, feasibility and integrality tolerances $10^{-8}$, and a limit of 1,800 work units; the same settings apply to every method.

\begin{table}[tb]
\footnotesize
\caption{Large newsvendor: expected profit and true risk, mean $\pm$ standard deviation over the seeds that return a decision, and seeds within the limit (Safe); ``--'': no decision on any seed; $^\dagger$a seed's 95\% interval contains $\eps$. AR: Alcántara--Ruiz; AR-Linear returns the same orders with and without validation.}
\label{tab:newsvendor-results}
\begin{center}
\setlength{\tabcolsep}{4pt}
\begin{tabular}{@{}lrrcrrc@{}}
\toprule
& \multicolumn{3}{c}{$\eps=10\%$} & \multicolumn{3}{c}{$\eps=5\%$} \\
\cmidrule(lr){2-4}\cmidrule(l){5-7}
Method & Profit & Risk (\%) & Safe & Profit & Risk (\%) & Safe \\
\midrule
\textbf{TPM+ (ours)} & 2,780 $\pm$ 2 & 9.7 $\pm$ 0.3$^\dagger$ & 3/3 & 2,560 $\pm$ 23 & 4.1 $\pm$ 0.4 & 3/3 \\
TPM (ours) & 2,780 $\pm$ 2 & 9.7 $\pm$ 0.3$^\dagger$ & 3/3 & 2,657 $\pm$ 7 & 5.9 $\pm$ 0.2 & 0/3 \\
DQR+ & 2,710 $\pm$ 25 & 8.6 $\pm$ 0.7 & 3/3 & -- & -- & 0/3 \\
DQR & 2,735 $\pm$ 45 & 9.5 $\pm$ 1.4 & 1/3 & 2,663 $\pm$ 27 & 7.4 $\pm$ 0.5 & 0/3 \\
AR-ReLU+ & 2,738 $\pm$ 13 & 9.0 $\pm$ 0.6 & 3/3 & -- & -- & 0/3 \\
AR-ReLU & 2,809 $\pm$ 42 & 12.0 $\pm$ 0.9 & 0/3 & 2,697 $\pm$ 27 & 8.2 $\pm$ 0.5 & 0/3 \\
AR-Linear+ & 2,455 $\pm$ 0 & 5.2 $\pm$ 0.1 & 3/3 & 2,370 $\pm$ 3 & 3.8 $\pm$ 0.1 & 3/3 \\
SAA+, $N=1{,}000$ & 2,559 $\pm$ 25 & 4.4 $\pm$ 0.3 & 3/3 & 2,358 $\pm$ 26 & 2.4 $\pm$ 0.2 & 3/3 \\
SAA, $N=1{,}000$, pooled & 3,097 $\pm$ 3 & 31.9 $\pm$ 0.7 & 0/3 & 2,999 $\pm$ 8 & 22.1 $\pm$ 0.4 & 0/3 \\
SR+, $M=1{,}000$ & 2,739 $\pm$ 32 & 8.3 $\pm$ 0.8 & 3/3 & 2,559 $\pm$ 25 & 4.4 $\pm$ 0.3 & 2/3 \\
SR, $M=1{,}000$ & 3,031 $\pm$ 10 & 24.5 $\pm$ 0.5 & 0/3 & 2,894 $\pm$ 13 & 14.3 $\pm$ 0.9 & 0/3 \\
Best known (reference) & 2,809 & 10.0$^\dagger$ & 1/1 & 2,600 & 4.9 & 1/1 \\
\bottomrule
\end{tabular}
\end{center}
\end{table}

\begin{table}[tb]
\footnotesize
\caption{Large newsvendor costs over three seeds: fitting time on GPU, mean $\pm$ standard deviation of the solve time without validation, total time to answer both risk limits (one fit plus one solve per limit), and solves certified optimal for the method's own formulation. TPM and DQR fit one model for every limit; AR fits one per quantile level (the validated variants need ten, taking 4.3 and 1.4 minutes). $^*$Excludes the untimed k-means reduction. Times exclude data generation.}
\label{tab:newsvendor-costs}
\begin{center}
\begin{tabular}{@{}llllll@{}}
\toprule
Method & Fit & Solve, $\eps=10\%$ & Solve, $\eps=5\%$ & Total & Certified \\
\midrule
\textbf{TPM (ours)} & 41 min & 16 $\pm$ 3 s & 36 $\pm$ 42 s & 42 min & 6/6 \\
DQR & 0.6 min & 38 $\pm$ 5 min & 33 $\pm$ 10 min & 71 min & 0/6 \\
AR-ReLU & 1.7 min & 27 $\pm$ 18 min & 35 $\pm$ 14 min & 63 min & 1/6 \\
AR-Linear & 0.5 min & $<$1 s & $<$1 s & $<$1 min & 6/6 \\
SAA, no substitution & none & 19 $\pm$ 5 min & 29 $\pm$ 10 min & 48 min & 0/6 \\
SAA, pooled & none & 25 $\pm$ 2 min & 24 $\pm$ 3 min & 49 min & 0/6 \\
SR, $M=1{,}000$ & -- & 20 $\pm$ 5 min & 17 $\pm$ 1 min & 38 min$^*$ & 0/6 \\
\bottomrule
\end{tabular}
\end{center}
\end{table}

\parhead{Training-set size, candidate grid and training pool.}
\autoref{tab:newsvendor-budget} refits TPM on the first 1,000 to 1 million training rows.
With 100,000 rows or fewer, TPM+ returns no decision at either limit, and with 1 million rows it returns one on some seeds only; the orders TPM proposes without validation reach 67\% true risk, and validation rejects every unsafe one.
\autoref{tab:newsvendor-grid} solves the 10-million-row models at ten candidate limits instead of four; at $\eps=5\%$, TPM+ then keeps the decisions from $0.75\eps$ to $0.85\eps$ and earns 2,590 on average, within 0.4\% of the best-known order, with true risk 4.4--4.7\%.
To compare with the training pool, we ranked the 10 million training orders, 9,997,726 of them distinct, by the profit objective, estimated the risk of 500 consecutive orders at 12 ranks with 2,000 simulations each, and validated the most profitable orders with risk at most $\eps$ by the TPM+ rule; the best order that passes earns 2,404, with true risk 3.5\%.
This probe does not evaluate every order between the probed ranks. The closest training order to each optimized TPM order differs from it by 89 to 168 units in total.

\begin{table}[tb]
\footnotesize
\caption{Large newsvendor by training-set size: seeds returning a decision, and the mean $\pm$ standard deviation of their expected profit and true risk; ``--'': no decision. Best-known orders: 2,809 at $\eps=10\%$ and 2,600 at $\eps=5\%$. Checkpoint selection uses separate rows numbering a fifth of the training rows (200,000 at 1 and 10 million).}
\label{tab:newsvendor-budget}
\begin{center}
\setlength{\tabcolsep}{4pt}
\begin{tabular}{@{}llcccccc@{}}
\toprule
& & \multicolumn{3}{c}{$\eps=10\%$} & \multicolumn{3}{c}{$\eps=5\%$} \\
\cmidrule(lr){3-5}\cmidrule(l){6-8}
Training rows & Method & Seeds & Profit & Risk (\%) & Seeds & Profit & Risk (\%) \\
\midrule
1,000 & TPM & 3/3 & 3,069 $\pm$ 51 & 58.4 $\pm$ 7.2 & 1/3 & 2,985 & 48.1 \\
 & TPM+ & 0/3 & -- & -- & 0/3 & -- & -- \\
\addlinespace[2pt]
10,000 & TPM & 2/3 & 3,062 $\pm$ 36 & 40.4 $\pm$ 3.8 & 0/3 & -- & -- \\
 & TPM+ & 0/3 & -- & -- & 0/3 & -- & -- \\
\addlinespace[2pt]
100,000 & TPM & 0/3 & -- & -- & 0/3 & -- & -- \\
 & TPM+ & 0/3 & -- & -- & 0/3 & -- & -- \\
\addlinespace[2pt]
1,000,000 & TPM & 3/3 & 2,843 $\pm$ 4 & 13.2 $\pm$ 0.1 & 2/3 & 2,476 $\pm$ 173 & 3.8 $\pm$ 2.3 \\
 & TPM+ & 2/3 & 2,476 $\pm$ 173 & 3.8 $\pm$ 2.3 & 1/3 & 2,353 & 2.2 \\
\addlinespace[2pt]
10,000,000 & TPM & 3/3 & 2,780 $\pm$ 2 & 9.7 $\pm$ 0.3 & 3/3 & 2,657 $\pm$ 7 & 5.9 $\pm$ 0.2 \\
 & TPM+ & 3/3 & 2,780 $\pm$ 2 & 9.7 $\pm$ 0.3 & 3/3 & 2,560 $\pm$ 23 & 4.1 $\pm$ 0.4 \\
\bottomrule
\end{tabular}
\end{center}
\end{table}

\begin{table}[tb]
\footnotesize
\caption{TPM+ candidates on a finer grid of limits (large newsvendor, three seeds): mean expected profit and validation risk of the decision returned at each candidate limit, given as a fraction of $\eps$, and seeds whose one-sided 95\% bound is at most $\eps$ (passes); ``--'': no decision.}
\label{tab:newsvendor-grid}
\begin{center}
\setlength{\tabcolsep}{3.5pt}
\begin{tabular}{@{}lcccccccccc@{}}
\toprule
Candidate limit & 0.25 & 0.5 & 0.6 & 0.7 & 0.75 & 0.8 & 0.85 & 0.9 & 0.95 & 1 \\
\midrule
$\eps=10\%$, profit & -- & 2,657 & 2,697 & 2,725 & 2,737 & 2,747 & 2,756 & 2,765 & 2,772 & 2,780 \\
\quad risk (\%) & -- & 5.9 & 6.9 & 7.7 & 8.0 & 8.4 & 8.8 & 9.2 & 9.3 & 9.6 \\
\quad passes & -- & 3/3 & 3/3 & 3/3 & 3/3 & 3/3 & 3/3 & 3/3 & 3/3 & 3/3 \\
\addlinespace
$\eps=5\%$, profit & -- & -- & 2,348 & 2,521 & 2,560 & 2,588 & 2,611 & 2,629 & 2,644 & 2,657 \\
\quad risk (\%) & -- & -- & 2.1 & 3.6 & 4.1 & 4.6 & 5.0 & 5.5 & 5.6 & 5.8 \\
\quad passes & -- & -- & 3/3 & 3/3 & 3/3 & 2/3 & 1/3 & 0/3 & 0/3 & 0/3 \\
\bottomrule
\end{tabular}
\end{center}
\end{table}

\subsection{Baselines}
\autoref{tab:method-config} summarizes the configuration of every method.

\begin{table}[tb]
\footnotesize
\caption{Configuration of the methods in \autoref{sec:experiments}. All learned methods use the same training rows, and every method uses the same solver settings and validation rule.}
\label{tab:method-config}
\begin{center}
\begin{tabular}{@{}lp{0.3\linewidth}p{0.42\linewidth}@{}}
\toprule
Method & Model and formulation & Configuration \\
\midrule
\textbf{TPM (ours)} & single-sum SPN, exact encoding (\autoref{eq:exact-mixture}) & $K=32$ (knapsack) or 128 (newsvendor), $\alpha=0.03$, $\delta=0.02$, clamp $L=15$; \autoref{tab:settings} \\
SAA & one violation indicator per scenario & $N=1{,}000$ scenarios; newsvendor: lost sales without substitution (SAA+) or pooled within groups \\
SR & weighted SAA on k-means centres & 10,000 scenarios reduced to $M=1{,}000$ centres \\
DQR & ReLU network ($3\times25$), one output per risk level & pinball loss; no data augmentation or calibration \\
AR-Linear & one linear quantile model per risk level & pinball loss \\
AR-ReLU & one ReLU network ($3\times25$) per risk level & pinball loss \\
\midrule
All & \multicolumn{2}{l}{Gurobi 13.0.2, 10 threads, zero gap, at most 1,800 work units} \\
Validation (``+'') & \multicolumn{2}{l}{limits $\eps/4$, $\eps/2$, $3\eps/4$, $\eps$; $10^5$ fresh simulations; one-sided 95\% Wilson bound} \\
Repetitions & \multicolumn{2}{l}{newsvendor: three seeds; knapsack: two to five TPM fits per size} \\
\bottomrule
\end{tabular}
\end{center}
\end{table}

\parhead{SAA and scenario reduction.}
SAA draws $N$ demand scenarios, adds one binary violation indicator per scenario with a big-$M$ row, and limits the number of violated scenarios to $\lfloor\eps N\rfloor$.
Since lost sales with substitution have no algebraic form, the per-scenario row uses either lost sales without substitution, $\sum_i\max(d_i-q_i,0)$, which over-estimates them, or full pooling within groups, $\sum_g\max(D_g-Q_g,0)$, which under-estimates them.
Scenario reduction clusters $N=10{,}000$ scenarios with k-means into $M$ centres with probability weights $w_s$ and limits $\sum_sw_s\BBrack{\text{scenario }s\text{ violated}}\le\eps$.

\parhead{Quantile surrogates.}
All three surrogates learn quantiles of the continuous margin $g(q,\xi)=\text{lost units}-32$ (violation if $g>0$) from the same training rows as TPM, with the pinball loss, and impose the predicted quantile $\le0$ in the MILP; ReLU networks are encoded with big-$M$ constraints whose bounds come from interval propagation over the order box.
DQR \citep{chenDeepquantileregressionbasedSurrogateModel2022} is one network with three hidden layers of 25 units and one output per risk level; since the simulator is available, its data augmentation and calibration steps are not used.
AR-Linear and AR-ReLU \citep{alcantaraDatadrivenChanceConstraint2023} fit one linear or ReLU ($3\times25$) quantile model per risk level.
Validated variants need the levels $\eps/4,\ldots,\eps$ for each $\eps$, ten levels in total.
A DQR network with layers of 50 units lowered the loss on the separate rows by 1\% and still returned an infeasible order at $\eps=5\%$; we did not tune the baselines further, while TPM received more instance-specific tuning.

\subsection{Knapsack}
The knapsack fits use $K=32$, $\alpha=0.03$, $\delta=0.02$, 10 epochs of Adam (learning rate $10^{-2}$, cosine schedule) with minibatches of 16,384 rows, and checkpoints chosen by the conditional NLL on separate rows drawn like the training rows.
The 30- to 200-item instances come from the same instance generator as the 10-item one: mean weights between 10 and 50, standard deviations of 10--20\% of the mean, profits between 9 and 57, and capacity equal to half the total mean weight.
Training decisions are uniform for 30 to 200 items; with 10 items they cycle through a seeded subset of 10, 25 or 50\% of the decisions.
The exact optimum is a mixed-integer second-order cone program in the load's mean and standard deviation, re-checked with the exact risk.
\autoref{tab:knapsack50} compares the methods on 50 items, where the constraint is a sum of Gaussian weights.

\begin{table}[h]
\footnotesize
\caption{Knapsack with 50 items: profit and true risk, mean $\pm$ standard deviation over the seeds that return a decision (three for the baselines, two TPM fits), and seeds within the limit (Safe). Exact optima: 789, 780 and 766. AR: Alcántara--Ruiz.}
\label{tab:knapsack50}
\begin{center}
\setlength{\tabcolsep}{2.5pt}
\begin{tabular}{@{}lrrcrrcrrc@{}}
\toprule
& \multicolumn{3}{c}{$\eps=10\%$} & \multicolumn{3}{c}{$\eps=5\%$} & \multicolumn{3}{c}{$\eps=1\%$} \\
\cmidrule(lr){2-4}\cmidrule(lr){5-7}\cmidrule(l){8-10}
Method & Profit & Risk (\%) & Safe & Profit & Risk (\%) & Safe & Profit & Risk (\%) & Safe \\
\midrule
\textbf{TPM+ (ours)}, 2 seeds & 787 $\pm$ 0 & 8.7 $\pm$ 0.6 & 2/2 & 777 $\pm$ 0 & 3.7 $\pm$ 0.3 & 2/2 & 750 $\pm$ 0 & 0.15 $\pm$ 0.00 & 2/2 \\
TPM (ours), 2 seeds & 787 $\pm$ 0 & 8.7 $\pm$ 0.6 & 2/2 & 777 $\pm$ 0 & 3.7 $\pm$ 0.3 & 2/2 & 750 $\pm$ 0 & 0.15 $\pm$ 0.00 & 2/2 \\
SAA, $N=1{,}000$ & 788 $\pm$ 2 & 9.0 $\pm$ 1.0 & 2/3 & 780 $\pm$ 0 & 5.0 $\pm$ 0.1 & 1/3 & 768 $\pm$ 1 & 1.49 $\pm$ 0.13 & 0/3 \\
SAA+, $N=1{,}000$ & 787 $\pm$ 1 & 8.4 $\pm$ 0.1 & 3/3 & 778 $\pm$ 1 & 3.9 $\pm$ 0.4 & 3/3 & 764 $\pm$ 2 & 0.87 $\pm$ 0.15 & 3/3 \\
AR-Linear & 789 $\pm$ 0 & 9.9 $\pm$ 0.0 & 3/3 & 780 $\pm$ 0 & 4.9 $\pm$ 0.0 & 3/3 & 766 $\pm$ 0 & 0.96 $\pm$ 0.00 & 3/3 \\
AR-Linear+ & 784 $\pm$ 0 & 7.0 $\pm$ 0.0 & 3/3 & 777 $\pm$ 0 & 3.8 $\pm$ 0.0 & 3/3 & 763 $\pm$ 1 & 0.71 $\pm$ 0.11 & 3/3 \\
AR-ReLU+ & 787 $\pm$ 2 & 8.9 $\pm$ 0.8 & 3/3 & 777 $\pm$ 2 & 4.1 $\pm$ 0.2 & 3/3 & 765 $\pm$ 1 & 0.97 $\pm$ 0.00 & 2/3 \\
DQR+ & 785 $\pm$ 2 & 7.4 $\pm$ 1.0 & 3/3 & 775 $\pm$ 3 & 3.0 $\pm$ 0.8 & 3/3 & 760 $\pm$ 6 & 0.57 $\pm$ 0.31 & 3/3 \\
\bottomrule
\end{tabular}
\end{center}
\end{table}

\begin{table}[tb]
\footnotesize
\caption{Newsvendor-specific choices, seed 0: true risk (\%) of the TPM+ order on $10^6$ fresh simulations; ``none'': no order passes validation, with the risk of the order returned without validation in parentheses. Untargeted orders are the first half of the training design alone. $^\ddagger$Run with an earlier price calibration, under which the full method gives 8.5 and 4.7.}
\label{tab:ablations-newsvendor}
\begin{center}
\begin{tabular}{@{}lcc@{}}
\toprule
Change from the full method & $\eps=10\%$ & $\eps=5\%$ \\
\midrule
Full method (TPM+) & 9.3 & 4.4 \\
Untargeted training orders & 8.2 & none \\
Categorical leaves$^\ddagger$ & none (23.2) & none (26.7) \\
Joint weight 0.1$^\ddagger$ & none (37.3) & none (36.7) \\
\bottomrule
\end{tabular}
\end{center}
\end{table}

\subsection{Small Newsvendor with Held-Out Optimum}
On the five-product newsvendor of Appendix~\ref{app:newsvendor}, we removed from training every order within $L_1$ distance 3 or 6 of the true optimum, for three replications, and trained with the recipe of \autoref{sec:spn} ($K=32$, categorical order leaves instead of ordinal ones).
Without a margin, all six models return orders just above the limit (true risk 6.1--6.3\% at $\eps=5\%$).
With a validation margin, set to the model's mean absolute error on the separate checkpoint-selection orders that the training data cover (0.5--0.6 points), the optimum is recovered in 5 of 6 runs; the sixth returns an order with 5.4\% risk.

\section[Experiments with the Piecewise-Linear Encoding]{Experiments with the Piecewise-Linear Encoding}
\label{app:submitted-campaign}

This and the following appendices (\ref{app:experimental-protocol}--\ref{app:newsvendor}) study the piecewise-linear encoding, the option for MILP-only solvers, on SPNs with 1,024 components fitted by joint maximum likelihood on training data covering every decision; they use neither the training recipe of \autoref{sec:spn} nor the exact encoding.
They define the instances that \autoref{sec:experiments} reuses, ablate the encoding's knots (Appendix~\ref{app:representation-fidelity}), training-set size (Appendix~\ref{app:data-capacity}) and cuts, and compare the encoding with SAA.
Per-run records are not reproduced here; they are shared with the code repository, and the summary tables below are derived from them.
The explicit segment-selection encoding is a mixed-integer linear program (MILP); in these experiments, the same PWL graphs were supplied to Gurobi through its SOS2 interface as an implementation choice, and the solver may reformulate those sets internally.

We use controlled stochastic programming settings to assess probability accuracy, decision quality, and computational cost.
After describing model fitting, selection, and evaluation, we examine sensitivity to training-data size and PWL resolution, then compare optimization outcomes with standard explicit SAA as a sample-based reference.
The two settings are chance-constrained variants of the classical knapsack and newsvendor problems.
We outline them below; their full formulations, parameters, and reference solutions appear in Appendix \ref{app:knapsack-reference} and Appendix \ref{app:newsvendor-reference}, respectively.

\parhead{Knapsack problem.}
The goal is to choose the most profitable set of items while limiting the probability that their uncertain total weight exceeds capacity \citep[p.~41]{kingModelingStochasticProgramming2024}.
Profits are known, so uncertainty affects only feasibility; our small instance allows every selection to be assessed, revealing how probability errors change the chosen solution.

\parhead{Newsvendor problem.}
A retailer chooses how many units of each product to order before demand is known, seeking to maximize expected profit within a shared storage limit \citep{vanderlaanDatadrivenNewsvendorProblem2022}.
Demand uncertainty affects both profit and feasibility, with a chance constraint limiting the probability that total unmet demand exceeds a specified allowance.

\subsection[Experimental Protocol]{Experimental Protocol} \label{sec:fitting-evaluation}

Each problem instance utilizes ten independently generated datasets.
Each one yields one fitted SPN along with four SAA models, each featuring nested samples of 1,000, 10,000, 60,000, and 200,000 uncertainty observations.
The training encompasses all legal decisions in both main experiments.
The knapsack method allocates observations uniformly across selections.
In contrast, the newsvendor method combines comprehensive coverage with additional observations focused near the risk boundary and high-profit orders (details in Appendix \ref{app:allocation-selection}).
All newsvendor methods use an expected-profit objective estimated from the complete demand bank; SAA sample sizes apply only to the chance constraint.
The summary of the protocol is provided in \autoref{tab:campaign_protocol} in the appendix.

\parhead{Fitting and model selection.}
Both problems utilize 1,024-component SPN mixtures with univariate leaves: Bernoulli for binary decisions and labels, categorical for integer orders, and Gaussian for modeling uncertainty.
Parameters are optimized with Adam to minimize the joint NLL, the joint term of \autoref{eq:balanced-loss}, with checkpoints determined via validation data.
The architectural choices, fitting recipes, and checkpoint selection rules are detailed in Appendix \ref{app:fitting}.

\parhead{Evaluation method.}
We assess the learning error by comparing the population risk $\risktrue(x)$ with the native SPN risk $r_\theta(x)=\Probu{\theta}{Y=1\cond X=x}$.
Additionally, we evaluate the encoding error by measuring the difference between $r_\theta(x)$ and its encoded approximation $\widetilde r_\theta(x)$.
Our report includes the mean absolute error (MAE) in percentage points (pp) and the false-safe rate, which indicates the fraction of decisions we assessed to be feasible but that are actually infeasible for the population.
Using equal time budgets for solvers, we assess returned profit, population feasibility, solver gap, and optimality certification for each method’s specific formulation.

To evaluate decision quality, we compute optimal solutions based on the data-generating distributions, which are available only for evaluation.
For the knapsack problem, we employ an exact reformulation that utilizes Gaussian weights.
For the newsvendor problem, we explore the discrete decision space using analytically computed risk and profit (see Appendices~\ref{app:baselines} and \ref{app:newsvendor-reference}).
These references are used solely for assessment purposes and are not provided to the solvers.
Additional details about the solver and assessment processes are in Appendix \ref{app:solver-settings} and Appendix \ref{app:experimental-protocol}.

\subsection[SPN Accuracy and Encoding Fidelity]{SPN Accuracy and Encoding Fidelity}
\label{sec:data-scaling}
\label{sec:probability-representation}

We begin by examining whether increasing the amount of training data enhances the accuracy of probability estimates.
In this analysis, we maintain a consistent architecture, encoding policy, and training updates across three datasets for each problem.
The training sizes vary from 10,240 to 3,686,400 labeled rows for the knapsack problem and from 301,971 to 30,197,100 for the newsvendor problem.
Across the three datasets, dataset-averaged native MAE decreases from 21.255 to 0.798 percentage points for knapsack and from 1.860 to 1.334 percentage points for newsvendor as training size increases, while model size remains approximately constant under the fixed architecture and encoding policy.
However, the newsvendor problem demonstrates diminishing returns, indicating that improved estimates do not always lead to increased profits (refer to Appendix \ref{app:data-capacity}).

We assess encoding fidelity and find that PWL reproduces SPN probabilities more accurately than max approximation (see Appendix~\ref{sec:scalar}).
Refining PWL-9/17/33 on unchanged fitted models reduces mean encoding MAE substantially: from 0.54 to 0.08 pp for knapsack and from 0.44 to 0.06 pp for newsvendor, though this results in larger formulations.
Returned knapsack decisions change across resolutions, whereas the newsvendor study returns the same orders at PWL-9/17/33.
Solver certification does not improve consistently.
These studies highlight that additional data enhances probability estimates, while PWL refinement improves their representation in optimization models.
However, neither improvement ensures a better decision individually.
For full comparisons and model details, see Appendix~\ref{app:representation-fidelity}.

\subsection[Solution Quality and Computational Performance]{Solution Quality and Computational Performance} \label{sec:paired-campaigns}

Explicit SAA serves as a sample-based reference \citep{pagnoncelliSampleAverageApproximation2009,luedtkeSampleApproximationProbabilistic2008}, not a comprehensive benchmark: stronger variants exist \citep{kucukyavuzChanceconstrainedOptimizationLimited2022,porrasTightCompactSample2023}, and differences in information allocation and solver settings preclude general dominance claims.

\begin{figure}[tbp]
    \centering
    \includegraphics{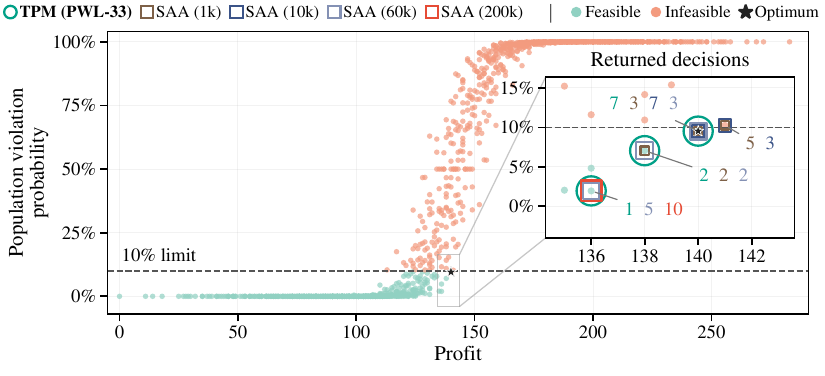}
    \caption{
        Population risk and profit landscape of 1,024 knapsack decisions with fifty optimization returns.
        Background colors show feasibility; the dashed line represents the risk limit, while the star marks the population optimum.
        Inset markers indicate methods, and colored counts follow the legend, with nested markers for coincident returns.
    }
    \label{fig:campaign-knapsack-landscape}
\end{figure}

\parhead{Stochastic knapsack.} \label{sec:knapsack}
The ten-item problem allows for a complete assessment of all $2^{10} = 1,024$ possible selections. \autoref{fig:campaign-knapsack-landscape} illustrates all fifty returns within the population risk-profit landscape.
The TPM PWL-33 method yields population-feasible decisions across all ten datasets, achieves the population optimum in seven cases, and confirms its encoded optimum in nine. 
For all fitted models, the mean native MAE across all 1,024 decisions is 0.756 percentage points, ranging from 0.648 to 0.809 pp.
The average population false-safe rate is 1.06\%, with values ranging from 0.50\% to 1.71\%.

Increasing the scenario count improves feasibility but complicates the SAA optimization.
SAA-1k solves models quickly but yields only five population-feasible returns.
In comparison, SAA-10k achieves seven returns that are both feasible and optimal, with a lower median time of 554.8 seconds versus TPM's 1,065.9 seconds.
At 60,000 and 200,000 scenarios, all returns are population-feasible; the time-limited searches remain uncertified and return population-suboptimal decisions.
In this campaign, TPM matches SAA-10k's optimal recovery, and all ten returned TPM decisions are population-feasible.
Supporting records are in Appendix~\ref{app:knapsack-additional}.

\begin{figure}[tbp]
    \centering
    \includegraphics{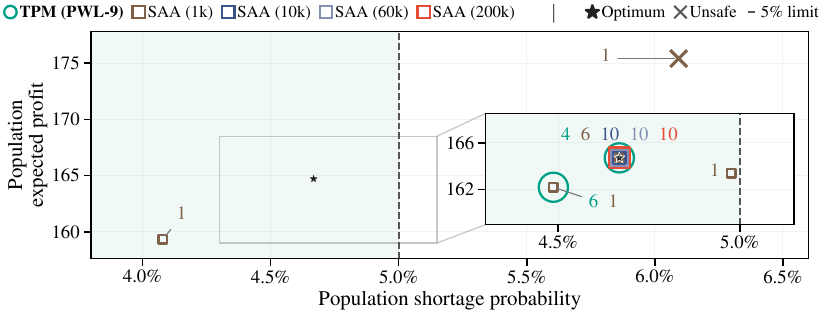}
    \caption{
        Population risk and profit across fifty newsvendor optimization returns.
        Shading indicates feasible regions; the dashed line marks the risk limit, the star represents the population optimum, and the cross indicates an unsafe return.
        The inset distinguishes nearby decisions, with colored counts following the legend order and nested markers highlighting coincident returns.
    }
    \label{fig:campaign-newsvendor-decisions}
\end{figure}

\parhead{Multi-product newsvendor.}
The five-product problem results in 6,039,420 valid order vectors (see \autoref{fig:campaign-newsvendor-decisions}).
The TPM PWL-9 method produces population-feasible decisions across all ten datasets, achieves the population optimum in four datasets, and confirms its encoded sample-profit optimum in nine.

Across the ten fitted models, validation-panel native MAE averages 0.892 pp, with a range of 0.829--0.970 pp.
The corresponding empirical false-safe rate averages 12.6\%, ranging from 10.9\% to 16.0\% among validation orders predicted to be feasible.
Further refinement of the PWL did not enhance the decisions in the sensitivity study, indicating that more accurate probability estimation could be more beneficial than finer encoding in this context.
Additionally, incomplete search processes and discrepancies between the sampled and population objectives may contribute to decision errors.

SAA-10k and the larger tested SAA formulations identify the population optimum in every dataset.
While SAA-1k is faster, it produces some suboptimal feasible decisions and one population-infeasible decision.
The median initialization and search times are 37.3 s for SAA-10k and 313.8 s for TPM.
Complete results and error analyses can be found in Appendix \ref{app:newsvendor-additional}.

\parhead{Formulation size and preparation cost.} \label{sec:cost-accounting}
TPM represents training observations without attaching each observation to the optimization problem individually.
However, its compiled formulation can still be large: knapsack PWL-33 has more variables and linear constraints than SAA-60k, despite their different search behaviors.
Fitting and compilation also add substantial preparation costs to the reported search times (\autoref{tab:campaign_costs_compact}).
\begin{table}[tbp]
        \caption{
                Model sizes and computation times (medians over ten datasets).
                Sizes precede presolve or rebuilding; variable totals include binaries.
                TPM also uses 2,050 SOS2 sets.
                Fitting is separate (+time); search includes initialization and rebuilding.
                Further detail in Appendix~\ref{app:cost-accounting}.
        }
        \label{tab:campaign_costs_compact}
        \begin{center}
        \small
        \setlength{\tabcolsep}{3pt}
        \resizebox{\textwidth}{!}{%
        \begin{tabular}{@{}lcccccccc@{}}
        \toprule
        & \multicolumn{4}{c}{Knapsack} & \multicolumn{4}{c}{Newsvendor} \\
        \cmidrule(lr){2-5}\cmidrule(lr){6-9}
        Method & Variables (binary) & Linear rows & Build/check (s) & Search (s) & Variables (binary) & Linear rows & Build/check (s) & Search (s) \\
        \midrule
                SAA 1k & 1,010 (1,010) & 1,001 & 0.3 & 2.6 & 5,608 (1,206) & 5,294 & 0.2 & 2.4 \\
SAA 10k & 10,010 (10,010) & 10,001 & 0.5 & 554.8 & 30,202 (5,304) & 29,888 & 0.7 & 37.3 \\
SAA 60k & 60,010 (60,010) & 60,001 & 2.0 & 1,800.4 & 76,921 (13,091) & 76,607 & 1.9 & 351.9 \\
SAA 200k & 200,010 (200,010) & 200,001 & 6.1 & 1,800.2 & 126,340 (21,328) & 126,026 & 2.8 & 1,101.6 \\
\textbf{TPM} & 102,063 (2,058) & 161,987 & 236.3 (+697.0) & 1,065.9 & 28,143 (2,374) & 77,933 & 30.1 (+2,310.6) & 313.8 \\
        \bottomrule
        \end{tabular}
        }
        \end{center}
\end{table}

\begin{table}[tbp]
    \caption{
        Risk-tolerance sensitivity.
        Each cell reports population-feasible returns, with population optimal returns in parentheses, both out of the three reused datasets.
        Original risk limits ($\eps$): 10\% for knapsack and 5\% for newsvendor.
    }
    \label{tab:risk_sensitivity}
    \setlength{\tabcolsep}{3pt}
    \begin{center}
    \resizebox{0.7\textwidth}{!}{%
    \begin{tabular}{@{}lcccccc@{}}
        \toprule
        Problem & $\eps$ (\%) & \textbf{TPM} & SAA 1k & SAA 10k & SAA 60k & SAA 200k \\
        \midrule
        \multirow[c]{2}{*}{Knapsack} & 5 & 3 (3) & 3 (3) & 3 (3) & 3 (3) & 3 (3) \\
 & 20 & 1 (0) & 0 (0) & 0 (0) & 3 (0) & 3 (0) \\
\midrule
\multirow[c]{2}{*}{Newsvendor} & 2.5 & 1 (1) & 2 (2) & 3 (3) & 3 (3) & 3 (3) \\
 & 10 & 2 (0) & 1 (1) & 3 (3) & 3 (3) & 3 (3) \\
        \bottomrule
    \end{tabular}
    }
    \end{center}
\end{table}

\parhead{Sensitivity to risk limit.} \label{sec:risk-sensitivity}
We assess sensitivity to risk by halving and doubling its original value while maintaining consistent fitted SPNs, encoding policies, SAA samples, and objectives.
The violation events and uncertainty distributions remain unchanged.
The results in \autoref{tab:risk_sensitivity} indicate that feasibility at the original risk limit does not guarantee it at altered thresholds.
For the newsvendor problem, training allocations focus on decisions near the original risk boundary and on orders with high estimated profits (see Appendix \ref{app:allocation-selection}).
These findings highlight the need to adapt this allocation method to address feasibility boundaries for varying risk limits.

\section[Experimental Protocol and Assessment]{Experimental Protocol and Assessment}
\label{app:experimental-protocol}

The experiments with the piecewise-linear encoding (Appendix~\ref{app:submitted-campaign}) use, for the knapsack and the newsvendor, ten datasets of a single, fixed problem instance.
Every legal decision is represented in each training bank (see \autoref{tab:campaign_protocol}).
The SAA scenario sets are nested within their corresponding TPM training uncertainty draws.

An SAA draw can be reused across different decisions; however, a TPM row is linked to one specific decision, draw, and outcome, which means that having equal counts does not necessarily indicate equal information.

Only the explicitly tested SAA formulations are compared.
Additionally, the data size, encoding, and risk-limit studies reuse datasets or fits instead of incorporating independent replications.

Solvers utilize designated data, while population references evaluate returned decisions only after campaign choices have been finalized.
Analytical information used to create the knapsack benchmark and scalar diagnostic is documented in Appendices \ref{app:knapsack-reference} and \ref{app:scalar-learning}.
The newsvendor population reference is outlined in Appendix \ref{app:newsvendor-reference}.

Fixed-decision panels assess learned probability and encoding errors, and solver bounds and certificates pertain to each optimized formulation.
The knapsack assessment weights all 1,024 decisions, whereas the newsvendor assessment employs designated order panels with empirical validation targets, making their mean absolute errors (MAEs) and false-safe rates not directly comparable.

Knapsack PWL-33 underwent the same fit resolution checks, while the newsvendor retained PWL-9 (see Appendix \ref{app:model-selection}).

\begin{table}[tb]
        \caption{
                Protocol of the experiments with the piecewise-linear encoding.
                Training banks cover all legal decisions; the newsvendor validation panels reuse uncertainty draws.
        }
        \label{tab:campaign_protocol}
        \begin{center}
        \small
        \setlength{\tabcolsep}{3pt}
        \begin{tabular}{@{}lll@{}}
                \toprule
                Property & Knapsack & Newsvendor \\
                \midrule
                Decision variables & 10 binary & 5 integer orders + activations \\
Legal decisions & 1,024 & 6,039,420 \\
Main risk limit & 10\% & 5\% \\
Datasets & 10 & 10 \\
Labeled training rows & 3,686,400 & 30,197,100 \\
Joint-NLL validation rows & 409,600 & 20,000 \\
Risk-checkpoint panel & Not used & 512 orders / 100k shared draws \\
Components & 1,024 & 1,024 \\
Fitting objective & Joint NLL & Joint NLL \\
Checkpoint criterion & Joint validation NLL & Empirical risk MAE \\
Selected encoding & PWL-33 & PWL-9 \\
SAA risk scenarios & 1k / 10k / 60k / 200k & 1k / 10k / 60k / 200k \\
Profit objective & Deterministic & Common full-bank sample average \\
                \bottomrule
        \end{tabular}
        \end{center}
\end{table}

\subsection[Model and Training-Recipe Selection]{Model and Training-Recipe Selection}
\label{app:recipe-selection}

We explored model structures and training hyperparameters before fixing the recipes used in the main experiments.
Candidates included fixed SPN structures, LearnSPN, and Prometheus.
Early hyperparameter screening used L9 designs: nine balanced combinations of three-level factors, allowing a small set of fits to explore settings such as component count and learning rate.
Promising recipes received further fits with additional initializations, followed by targeted architecture and capacity sweeps guided by validation performance.

This development process led to the fixed 1,024-component mixtures used for knapsack and newsvendor, trained by joint NLL minimization.
We then held the architecture and training recipe fixed across the datasets, selecting each fitted model through validation.
The final checkpoint criteria differ by problem: joint validation NLL for knapsack and conditional probability error, with joint NLL as a tie-breaker, for newsvendor (Appendices~\ref{app:knapsack-selection} and~\ref{app:model-selection}).
The scalar diagnostic uses its separate exploratory LearnSPN selection procedure (Appendix~\ref{app:scalar-learning}).
Table~\ref{tab:training-recipes} collects the final knapsack and newsvendor training settings; Table~\ref{tab:scalar-config} reports those of the scalar diagnostic.

\begin{table}[tb]
    \center
    \caption{Final SPN training recipes for the main experiments.}
    \label{tab:training-recipes}
    \small
    \setlength{\tabcolsep}{4pt}
    \begin{tabular}{@{}>{\raggedright\arraybackslash}p{0.24\linewidth}>{\raggedright\arraybackslash}p{0.35\linewidth}>{\raggedright\arraybackslash}p{0.35\linewidth}@{}}
        
        \toprule
        & Knapsack & Newsvendor \\
        \midrule
        
        \multicolumn{3}{@{}l}{\textbf{Model and initialization}} \\
        \midrule

        Architecture & One sum over 1,024 product nodes & One sum over 1,024 product nodes \\
        Decision leaves & Bernoulli & Categorical on $\{0,\ldots,U_i\}$ \\
        Uncertainty & Gaussian & Gaussian \\
        Label leaves & Bernoulli & Bernoulli \\
        Uncertainty scaling & Mean and standard deviation & Divide demand coordinate $i$ by $U_i$ \\
        Initialization & Training-row centers; equal mixture weights & 20 full-data Lloyd iterations; standardized clustering coordinates \\
        Gaussian scale floor & $0.05$ after standardization & $1/(\sqrt{12}U_i)$ after scaling \\
       
        \midrule
        \multicolumn{3}{@{}l}{\textbf{Parameter fitting}} \\
        \midrule
        
        Optimizer & Adam & Adam  \\
        Precision & float64 & float64  \\
        Updates & 4,000 & 3,000 \\
        Effective batch size & 131,072 & 256,000 \\
        Cosine learning rate & $0.01\to0.0001$ & $0.003\to10^{-5}$ \\
        Adam momentum factors & $(0.9,0.999)$ & $(0.8,0.998)$ \\
        Adam numerical stabilizer & $10^{-8}$ & $10^{-8}/\sqrt{2}$ \\
        Gradient-norm clipping & 10 & 10 \\
        Weight decay & 0 & 0 \\
        
        \midrule
        \multicolumn{3}{@{}l}{\textbf{Checkpoint selection}} \\
        \midrule
        
        Validation frequency & Initially, then every 20 updates & Initially, then every 25 updates \\
        Ranking & Lowest joint validation NLL & Lowest equally weighted bin MAE \\
        
        \bottomrule
    \end{tabular}
\end{table}

\subsection[Shared Solver Conventions]{Shared Solver Conventions}
\label{app:solver-settings}

\autoref{tab:solver-settings} outlines the shared and method-specific solver settings.
Compilation and qualification processes are treated separately from the allowance for search time; any minor overshoots in the time limit are recorded.
During time-limited runs, the reported metrics include the incumbent solution, the bound, and the gap.
If a run does not yield an incumbent solution, no decision will be returned.
Additionally, any failures in callback validation will render the solution invalid.
Case-specific initialization, qualification, and strengthening details can be found in Appendices \ref{app:knapsack-optimization} and \ref{app:newsvendor-optimization}.
Because some solver settings and implementation mechanisms are method-specific, elapsed-time and search comparisons describe the tested implementations rather than a solver-neutral ranking of the underlying approaches.

For the integer-profit knapsack, an absolute bound gap below one would certify the optimal objective value.
The uncertified SAA-60k/200k runs end with absolute gaps of 29--34, so the zero-gap setting does not alter their reported certification status.

\begin{table}[tb]
    \caption{
        Gurobi settings for the experiments with the piecewise-linear encoding. Method-specific choices are shown separately; settings not listed here or in the case-specific appendices use their saved defaults.
    }
    \label{tab:solver-settings}
    \center
    \small
    \setlength{\tabcolsep}{5pt}
    \begin{tabular}{@{}ll@{}}

        \toprule
        \multicolumn{2}{@{}c}{\textbf{Both methods}} \\
        \midrule
        
        Gurobi version & 13.0.2 \\
        Threads; seed & 10; 0 \\
        Time allowance & 1,800 s (initialization + search) \\
        \texttt{FeasibilityTol} & $10^{-8}$\\
        \texttt{IntFeasTol} & $10^{-8}$ \\
        \texttt{MIPGap} & 0\\
        \texttt{MIPGapAbs} & 0 \\
        
        \midrule
        \multicolumn{2}{@{}c}{\textbf{Method-specific search}} \\
        \midrule
        
        TPM \texttt{MIPFocus} & 3 \\
        Newsvendor SAA \texttt{MIPFocus} & 1 \\

        \midrule
        \multicolumn{2}{@{}c}{\textbf{TPM only}} \\
        \midrule

        \texttt{NumericFocus} & 3 \\
        \texttt{OptimalityTol} & $10^{-8}$ \\
        \texttt{DualReductions} & 0 \\
        \texttt{PreCrush} & 1 \\
        \texttt{Presolve} & automatic \\
        \texttt{PreSOS2BigM} & 1\\
        \texttt{PreSOS2Encoding} & 3 \\

        \bottomrule
    \end{tabular}
\end{table}

\subsection[Resources and Computational Accounting]{Resources and Computational Accounting}
\label{app:cost-accounting}

The campaigns utilized two Intel Xeon Gold 5218R CPUs (40 cores, 80 threads), 503 GiB of usable RAM, and RTX A6000 GPUs (48 GiB each, supporting float64 fitting).
The timings reported reflect these runs rather than isolated benchmarks.

The reported totals cover four stages: data and model preparation, model fitting, compilation and qualification, and initialization and search. Population assessment is reported separately and is not included in these totals.
For the knapsack PWL comparisons, the totals include the preparation and fitting costs of the parent data reused by each comparison.
For newsvendor, the totals also include the TPM fitting time and an allocated share of preparation and experimental-design work that is common across methods. The method-specific execution time includes compilation, search, rebuilding, and callback execution.

Medians of stages and of per-run accounted totals need not add up because shared newsvendor preparation and design costs, as well as some execution overhead, are included in the totals but do not have separate stage columns.
These allocations describe the accounting convention used for this campaign; they are not estimates of standalone deployment cost.
Formulation dimensions are measured before presolve and cuts, and peak memory is either reported by stage or unavailable.

\section[Scalar Probability Diagnostic]{Scalar Probability Diagnostic}
\label{sec:scalar}

\subsection[Experimental Setup]{Experimental Setup}
\label{app:scalar-reference}

Our first test of the method consisted of a scalar problem that can be seen as a single-product version of the newsvendor problem with a service requirement from Appendix \ref{app:newsvendor-formulation}.
Specifically, it defines no shortage allowance ($L=0$) and just one item (order quantity $x=q_1$).
Under Gaussian demand, the shortage probability is known analytically, providing a controlled comparison of learned probabilities and their encodings.
In this case, we used the LearnSPN method \cite{gensLearningStructureSumProduct2013} to build the SPN model.
The learning configuration was selected using analytical probability errors, making this an exploratory diagnostic (Appendix \ref{app:scalar-learning}).
Sampling and fixed-decision solver checks are detailed in Appendix \ref{app:scalar-data} and Appendix \ref{app:scalar-checks}.

We set the order quantity to $x\in[40,160]$, uncertain demand as $\Xi\sim\mathcal N(100,20^2)$, and the label as $Y=\BBrack{\Xi>x}$.
The analytical violation probability is therefore
    \begin{equation}
        \textstyle
        \risktrue(x)=1-\Phi\!\left(\frac{x-100}{20}\right),
        \label{eq:scalar-risk}
    \end{equation}
where $\Phi$ is the standard normal CDF.

\subsubsection[Sampling design]{Sampling design}
\label{app:scalar-data}

To construct observations $(x,\xi,y)$, where $\xi$ is the realized demand, we divide $[40,160]$ into 120 stratified intervals of width one.
We allocate observations approximately equally across these intervals, sample order quantities uniformly within each interval, and draw demand independently.
Training, validation, and held-out partitions use separate random streams.
Both safe and violating observations are retained.

\subsection[SPN Construction]{SPN Construction}
\label{app:scalar-learning}
\label{app:scalar}

For this scalar diagnostic, LearnSPN constructs the circuit from data rather than requiring a fixed mixture architecture.
It recursively separates approximately independent groups of variables into product nodes and clusters observations into sum nodes, allowing different mixture components to capture different patterns in the data.
When splitting stops, Gaussian leaves model the continuous variables and Bernoulli leaves model the violation label.
Table \ref{tab:scalar-config} reports the configuration.

The minimum observation-slice size controls when this recursion stops.
We select it using analytical probability errors at the 120 stratum midpoints, making this an exploratory diagnostic with access to the generating law.
The selected model is then frozen for compilation; two additional fitting seeds assess sensitivity without replacing it.

\begin{table}[htbp]
\centering
\caption{Scalar sampling and LearnSPN settings. The selected observation-slice size is reused for compilation.}
\label{tab:scalar-config}
\small
\begin{tabular}{@{}p{0.47\linewidth}p{0.48\linewidth}@{}}
\toprule Setting & Value \\ \midrule
Training / validation / held-out rows & 20,000 / 10,000 / 20,000 \\
Decision strata & 120 strata of width 1 \\
Minimum observation slice & 50, 100, 200; selected: 50 \\
Minimum feature slice & 2 \\
Output channels & 1 \\
Row clustering & $k$-means, $k=2$ \\
Feature partitioning & RDC, threshold 0.3 \\
Partition seeds (training / validation / held-out) & 2026082801 / 2026082802 / 2026082803 \\
Canonical fitting seed & 2026082811 \\
Additional fitting seeds & 2026082812, 2026082813 \\
\bottomrule
\end{tabular}
\end{table}

\subsection[Encoding Selection]{Encoding Selection}
\label{app:scalar-encoding}
\label{app:scalar-compile}

This exploratory comparison examines the probability error introduced by max approximation and the additional formulation size required by PWL.
Max approximation keeps only the largest weighted child contribution at each sum node; PWL retains the other contributions through an approximation whose resolution can be increased.
We encode the same fitted SPN using max approximation and PWL-5/9/17, keeping the leaf approximations fixed to isolate changes in the sum-node encoding.

Native SPN inference serves as a benchmark for encoding fidelity, focusing on comparison rather than learning error.
We determine PWL resolution based on the largest absolute probability error at the 120 stratum midpoints, resolving ties with the mean error, and then select a lower resolution within a tolerance of $10^{-12}$.
This results in choosing PWL-9 without relying on analytical probabilities or held-out observations.
As shown in Table \ref{tab:scalar-resolution}, PWL-17 increases complexity but only marginally improves mean error while worsening maximum error.
Refinement does not guarantee a monotonic improvement in conditional queries due to persistent leaf errors and varying cancellations of numerator and denominator errors.
Table \ref{tab:scalar-final} compares the max approximation and selected PWL encoding across a separate grid of 121 integer quantities.

For reproducibility, the decision interval is normalized to $[0,1]$.
Gaussian leaf log densities are interpolated over five equally spaced knots using the logarithmic disaggregated convex-combination (DLOG) formulation.
Each marginal contains 613 continuous leaves; sum nodes have at most two children and use the disaggregated convex-combination (DCC) formulation for their PWL terms.
PWL-5/9/17 denote base knot counts.
We followed the safeguards in Appendix \ref{app:encoding-settings}.
These settings belong to this diagnostic and differ from those of the main optimization experiments.

\begin{table}[tb]
    \caption{Scalar PWL selection and encoding size. PWL-5/9/17 use 5/9/17 base interpolation knots, defining 4/8/16 segments.
    Errors are relative to native SPN probabilities; PWL-9 is the selected resolution.
    Counts cover only the encoding; memory covers compiler diagnostics, excluding fitting.}
    \label{tab:scalar-resolution}
    \begin{center}
    \small
    \setlength{\tabcolsep}{3pt}
    \begin{tabular}{@{}lrrrrrr@{}}
        \toprule
        & \multicolumn{2}{c}{Validation error} & \multicolumn{3}{c}{Encoding size} & Peak memory \\
        \cmidrule(lr){2-3}\cmidrule(lr){4-6}
        Encoding & Max. & Mean & Continuous & Binary & Constraints & (MiB) \\
        \midrule
        Max & -- & -- & 29,421 & 4,900 & 17,157 & 716.3 \\
\textbf{PWL-5} & 0.066946 & 0.022866 & 166,509 & 24,484 & 53,877 & 720.4 \\
\textbf{PWL-9} & 0.058337 & 0.022966 & 396,621 & 39,172 & 68,565 & 787.8 \\
\textbf{PWL-17} & 0.058809 & 0.022854 & 1,209,357 & 68,548 & 97,941 & 1200.6 \\
        \bottomrule
    \end{tabular}
    \end{center}
\end{table}

\subsection[Solver Consistency Checks]{Solver Consistency Checks}
\label{app:scalar-checks}

To check the solver representation, we fix $x$ to 40, 100, and 160 for each of the four encodings and solve the attached constraints with HiGHS 1.15.1, without an objective.
Each check starts from a complete assignment computed by direct evaluation of the approximate circuit.
All twelve complete assignments are accepted, and the returned probabilities agree with direct evaluation while constraint residuals remain below $10^{-6}$.
These checks establish agreement at the three tested decisions.
The graph equalities in Appendix \ref{app:encoding} define the represented value; the checks do not establish accuracy throughout the interval or optimize a free decision.

\subsection[Additional Results]{Additional Results}
\label{app:scalar-results}

\begin{figure}[!t]
    \centering
    \includegraphics{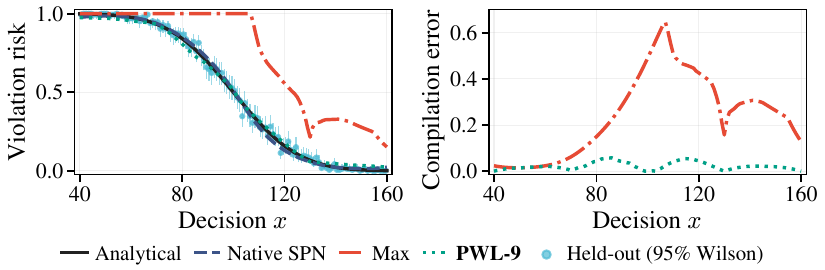}
    \caption{Fixed-decision scalar diagnostic: shortage probabilities (left) and absolute compilation errors relative to native SPN inference (right). Points show held-out frequencies; bars show pointwise 95\% Wilson intervals.}
    \label{fig:scalar}
\end{figure}

\autoref{fig:scalar} compares native inference with max and PWL-9, alongside held-out observations.
In probability units, native inference has MAE $0.01273$ against the analytical probabilities.
PWL-9 reduces compilation MAE relative to native inference from $0.24281$ for max to $0.02273$.
Compilation error remains appreciable and has both signs, so PWL does not provide a conservative risk bound.
The held-out observations supply the empirical rates in \autoref{fig:scalar}.
Each stratum contains 166 or 167 observations, and its interval is a pointwise 95\% Wilson interval for the observed violation frequency.
These intervals describe sampling uncertainty in the binwise rates, not uncertainty in the fitted SPN.
Model predictions are evaluated at fixed quantities, whereas each empirical rate averages over quantities sampled throughout its stratum.

\begin{table}[!t]
\caption{Scalar errors on 121 quantities. Total error is relative to analytical probability; compilation error is relative to native inference. The last column counts adjacent probability increases greater than $10^{-12}$.}
\label{tab:scalar-final}
\centering
\small
\setlength{\tabcolsep}{4pt}
\begin{tabular}{@{}lrrrrr@{}}
\toprule Estimator & Total MAE & Total max. & Compiler MAE & Compiler max. & Upward \\ \midrule
Native & 0.012728 & 0.035275 & 0.000000 & 0.000000 & 19 \\
Max & 0.240901 & 0.625868 & 0.242807 & 0.645529 & 11 \\
\textbf{PWL-9} & 0.017934 & 0.041575 & 0.022735 & 0.058087 & 0 \\
\bottomrule
\end{tabular}
\end{table}

\section[Stochastic Knapsack]{Stochastic Knapsack}
\label{app:knapsack}

This appendix gives the knapsack instance, baselines, training and results of the experiments with the piecewise-linear encoding (Appendix~\ref{app:submitted-campaign}).

\subsection[Instance Construction]{Instance Construction}
\label{app:knapsack-reference}

\subsubsection[Problem formulation]{Problem formulation}
\label{app:knapsack-formulation}

As a simple example of a SP problem with a chance constraint, consider a modification of the classical knapsack problem.
In the deterministic problem, $x_i=1$ selects item $i$, whose value is $c_i$ and fixed weight is $\bar w_i$; the total weight cannot exceed capacity $W$.
The stochastic version replaces the fixed weights by a random vector $\Xi$ and limits the probability of overloading the knapsack to $\eps$, while the values remain deterministic:
$$
    \begin{aligned}
        \textstyle
        \max_x \;& c^\T x \\
        \st \; & \bar w^\T x \le W \\
               & x \in \Set{0,1}^n
    \end{aligned}
    \quad\xrightarrow{}\quad
    \begin{aligned}
        \textstyle
        \max_x \;& c^\T x \\
        \st \; & \Probu{}{\Xi^\T x \le W} \ge 1 - \eps \\
               & x \in \Set{0,1}^n,
    \end{aligned}
$$
Here $G(x,\xi)=\xi^\T x-W$, so a total weight equal to capacity is safe. Evaluating this probability and representing the resulting constraint in a tractable way can be difficult, particularly when the weight distribution is accessible only through observations.

\subsubsection[Instance and population reference]{Instance and population reference}
\label{app:control}

For the problem's instance we define ten items with independent, untruncated Gaussian item weights $\Xi_i\sim\mathcal N(\mu_i,\sigma_i^2)$ and risk limit $\eps=0.10$.
To avoid crafting a specific instance, we randomly generate the problem parameters rather than choosing individual weights and profits by hand.
Mean weights are drawn uniformly from the integers 10 through 50; standard deviations are random fractions $\gamma_i\in[0.10,0.20]$ of these means, and profits are random multiples $v_i\in[0.8,1.2]$ of them, with both factors drawn uniformly.
Thus $\sigma_i=\gamma_i\mu_i$, while $c_i$ is $v_i\mu_i$ rounded to a positive integer (half-even rounding, with a minimum of one).
Capacity is half the sum of mean weights, $W=0.5\sum_i\mu_i$.
Table \ref{tab:items} reports the resulting parameters.

Before searching, we specified criteria for a diagnostic instance: a nondegenerate fraction of feasible decisions, a unique optimum close to the risk limit, and a nearby infeasible decision with higher profit.
These criteria make errors near the feasibility boundary consequential for decision quality.
We then scanned seeds in order within the range 0--999 and accepted the first qualifying instance, seed 34, which gives $W=151$.
The seed was selected by these predefined properties, not by TPM or SAA performance.
The resulting instance is a deliberately selected diagnostic case, not a representative random draw.

\begin{table}[tb]
\caption{Canonical ten-item generator output. Profit is deterministic, $\mu_i$ is mean consumption, $\sigma_i$ its standard deviation, and $\gamma_i=\sigma_i/\mu_i$. Displayed decimals are rounded only for reporting.}
\label{tab:items}
\centering
\small
\setlength{\tabcolsep}{4pt}
\begin{tabular}{@{}rrrrr@{}}
\toprule Item & Profit $c_i$ & Mean $\mu_i$ & S.d. $\sigma_i$ & $\gamma_i$ \\ \midrule
1 & 35 & 43 & 5.8354 & 0.1357 \\
2 & 28 & 24 & 4.5567 & 0.1899 \\
3 & 27 & 33 & 6.4501 & 0.1955 \\
4 & 30 & 29 & 3.8893 & 0.1341 \\
5 & 18 & 19 & 2.0833 & 0.1096 \\
6 & 11 & 10 & 1.7764 & 0.1776 \\
7 & 14 & 15 & 2.7018 & 0.1801 \\
8 & 37 & 45 & 7.6723 & 0.1705 \\
9 & 35 & 34 & 6.5748 & 0.1934 \\
10 & 48 & 50 & 6.5500 & 0.1310 \\
\bottomrule
\end{tabular}
\end{table}

\subsection[Exact and SAA Baselines]{Exact and SAA Baselines}
\label{app:saa-formulations}

\subsubsection[Analytical assessment and exact optimum]{Analytical assessment and exact optimum}

Independent Gaussian item weights make the total selected weight Gaussian, enabling analytical evaluation of the problem.
For a nonempty decision, its mean is $\mu(x)=\sum_i\mu_i x_i$ and its standard deviation is $\sigma(x)=\sqrt{\sum_i\sigma_i^2x_i}$, giving
\begin{equation}
    \textstyle
    \risktrue(x)=1-\Phi\!\left(\frac{W-\mu(x)}{\sigma(x)}\right),
    \label{eq:knapsack-risk}
\end{equation}
while the empty decision has risk zero.
We evaluate all 1,024 decisions and select the highest-profit feasible one to obtain the exact reference optimum; 405 decisions are feasible.
The unique optimum has profit 140 and risk $9.527\%$; a profit-141 competitor has risk $10.25\%$.

\subsubsection[Exact Gaussian reformulation]{Exact Gaussian reformulation}
\label{app:baselines}

The known Gaussian distribution also allows us to solve the chance-constrained problem directly, providing an independent check of the enumerated optimum.
The chance constraint requires the mean selected weight plus a safety margin to remain within capacity.
For independent Gaussian weights and $0<\eps\leq0.5$, this gives the exact mixed-integer second-order cone formulation
\begin{equation}
    \begin{aligned}
        \textstyle
        \max_x\quad &c^\T x\\
        \st\quad &\mu^\T x+\Phi^{-1}(1-\eps)\left\|(\sigma_1x_1,\ldots,\sigma_nx_n)\right\|_2\leq W,\\
        &x\in\{0,1\}^n.
    \end{aligned}
    \label{eq:conic}
\end{equation}
Since $x_i^2=x_i$, the norm equals the total weight's standard deviation $\sigma(x)$; the Gaussian quantile scales this variability to the required confidence level.
Gurobi certifies profit 140, and the formulation's feasibility classification agrees with analytical evaluation at all 1,024 decisions.
This reference exploits the known Gaussian distribution.
In applications where uncertainty is accessible through observations or simulation but lacks a tractable analytical model, such a reformulation may be unavailable, motivating a learned approach.

\subsubsection[Explicit SAA formulation]{Explicit SAA formulation}

For the Gaussian knapsack, the explicit SAA risk constraint uses one violation indicator for each sampled consumption vector:
\begin{equation}
    \begin{aligned}
        \textstyle
        \max_{x,z}\quad &c^\T x\\
        \st\quad &(\xi^{(s)})^\T x\leq W+M_s z_s,&&s=1,\ldots,\Nsaa,\\
        &\sum_{s=1}^{\Nsaa} z_s\leq\lfloor\eps \Nsaa\rfloor,\qquad x_i,z_s\in\{0,1\}.
    \end{aligned}
    \label{eq:saa}
\end{equation}
Here $\xi^{(s)}$ contains the sampled item weights in scenario $s$.
Setting $z_s=1$ allows that scenario to exceed capacity, while the second constraint limits how many scenarios may do so.
We choose $M_s=\max(0,\sum_i\max(\xi_i^{(s)},0)-W)$ to cover the largest possible overload in each scenario, including when some sampled weights are negative.
We compare four scenario-set sizes, each larger set containing the smaller ones, using the solver settings in Appendix \ref{app:solver-settings}.

\subsection[Data Generation and SPN Training]{Data Generation and SPN Training}
\label{app:data-allocation}
\label{app:fitting}
\label{app:knapsack-training}

\subsubsection[Observations and decision allocation]{Observations and decision allocation}

For each dataset, we allocate observations equally across all 1,024 binary decisions, drawing 3,600 weight vectors per decision for training and 400 for validation.
This gives 3,686,400 training rows and 409,600 validation rows (\autoref{tab:campaign_protocol}).
Every row uses an independent weight draw; the same uncertainty samples are not reused across decisions.
Separate reproducible PCG64 random streams generate the training data, validation data, and random row ordering for each dataset.
We retain both safe and violating outcomes, including negative Gaussian weights, and treat equality with capacity as safe.
For SAA, we shuffle the training weight vectors without using their labels, discard their associated decisions and labels, and take progressively larger prefixes so that each scenario set contains the smaller ones.
Covering the complete decision space enables exhaustive probability and feasibility assessment, but does not test prediction at unseen decisions.

\subsubsection[Nested datasets for the training-size study]{Nested datasets for the training-size study}
\label{app:training-subsets}

For three datasets, we construct progressively larger training subsets with 10, 100 and 1,000 observations per decision, totaling 10,240, 102,400 and 1,024,000 rows.
We use a fixed random ordering within each decision, so every larger subset contains the smaller ones; selection does not depend on weights or outcomes.
The existing fits with 3,600 observations per decision provide the largest-data comparison.
For each subset, we recompute standardization means and standard deviations from its safe observations and apply them to all observations, retaining both labels.
The same 409,600 independent validation observations are used at every training size.

\subsubsection[Architecture and marginalized query]{Architecture and marginalized query}
\label{app:native}

Following the model exploration described in Appendix \ref{app:recipe-selection}, we selected an SPN with a single sum node over $K=1{,}024$ product components and fixed this architecture across datasets.
Each component combines Bernoulli distributions for the decisions and violation label with Gaussian distributions for the uncertain weights.
For $n=10$ items, the resulting joint model is
\begin{equation}
    \textstyle
    \Densu{\theta}{x,\xi,y}=\sum_{k=1}^K\pi_k
    \left[\prod_{i=1}^n\operatorname{Bern}(x_i;a_{ki})\right]
    \left[\prod_{i=1}^n\mathcal N(\xi_i;m_{ki},s_{ki}^2)\right]
    \operatorname{Bern}(y;b_k).
    \label{eq:mixture}
\end{equation}
Here $k\in\{1,\ldots,K\}$ indexes the mixture components, $\pi_k$ is the weight of component $k$, $a_{ki}$ and $b_k$ are its probabilities for $X_i=1$ and $Y=1$, and $m_{ki}$ and $s_{ki}$ are the mean and standard deviation of its Gaussian uncertainty leaf $\Xi_i$. All mixture weights and leaf parameters are learned.

This structure also gives a simple expression for the conditional violation probability.
After marginalizing the uncertain weights, each component's violation probability is weighted by how well that component explains the chosen decision.
The learned conditional risk $r_\theta(x)=\Probu{\theta}{Y=1\cond X=x}=\Densu{\theta}{x,1}/\Densu{\theta}{x}$ is therefore
\begin{equation}
    \textstyle
    r_\theta(x)=\sum_k\rho_k(x)b_k,\qquad
    \rho_k(x)=\frac{\pi_k\prod_i\operatorname{Bern}(x_i;a_{ki})}
    {\sum_j\pi_j\prod_i\operatorname{Bern}(x_i;a_{ji})}.
    \label{eq:posterior}
\end{equation}
$\rho_k(x)$ is the fitted mixture weight of component $k$ conditional on decision $x$.

Each training label records the physical violation event, but the fitted product mixture does not enforce this deterministic relation throughout its support.
Thus $r_\theta(x)$ can differ from the event probability obtained by integrating the model's fitted uncertainty conditional at $x$.
The uncertainty observations influence fitting but are marginalized at optimization time.

\subsubsection[Joint-likelihood training recipes]{Joint-likelihood training recipes}
\label{app:training-recipes}

Table~\ref{tab:training-recipes} is the compact summary of the final training recipe. This subsection adds only the knapsack-specific details needed to interpret and reproduce that summary. Knapsack fitting minimizes the joint NLL, the joint term of \autoref{eq:balanced-loss}.

\parhead{Initialization.}
The same initializer is used for every knapsack fit, with seed 1 fixed for reproducibility rather than selected by comparing seeds.
The 1,024 component centers are placed on sampled training rows and receive equal mixture weights.
At a center whose observed binary decision is $x_i$, its decision leaf starts with probability $0.85$ on that observed bit and $0.15$ on the other bit: when $x_i=0$, the initial probability of $X_i=1$ is $0.15$; when $x_i=1$, it is $0.85$.
These are starting values, not a decision rule; joint-NLL optimization learns the final probabilities.
Gaussian scales start at one in standardized coordinates.
Standardization statistics use safe training rows, but both labels remain in the likelihood.

\parhead{Optimization exposure.}
Each fit processes 524,288,000 row presentations, including repeated passes.
For the 10, 100, 1,000 and 3,600 observations-per-decision fits in the training-size study, this corresponds to 51,200, 5,120, 512 and approximately 142.22 effective epochs.
Microbatch losses are divided by the fixed effective batch size; batches may cross epoch boundaries, gradients accumulate across microbatches, and one Adam update follows gradient clipping.

\subsubsection[Checkpoint selection]{Checkpoint selection}
\label{app:knapsack-selection}

Knapsack evaluates full joint validation NLL initially and every 20 updates, retaining the earliest strictly best checkpoint.
For comparisons across differently standardized subsets, raw-weight NLL adds the Gaussian Jacobian term $\sum_i\log s_i$, with $s_i$ the subset standard deviation; this correction does not change selection within a fit.
Encoding-resolution selection is documented with the shared configuration conventions in Appendix \ref{app:model-selection}.

\subsection[Compilation and Optimization Settings]{Compilation and Optimization Settings}
\label{app:knapsack-optimization}

The numerical policies in Appendix~\ref{app:encoding-settings} and solver settings in Appendix~\ref{app:solver-settings} apply. The following material specifies the knapsack initialization, qualification and binary strengthening.

Knapsack qualifies the frozen query before search, selects a start from 128 seeded candidate decisions using the method's own feasibility test, and validates reported incumbents against that same query. Business binaries have branching priority 100. The native/encoded exhaustive assessments are diagnostics, not alternative optimizer returns.

\subsubsection[Knapsack encoding qualification]{Knapsack encoding qualification}
\label{app:embedding}

The encoded success query is $\Densu{\theta}{x,0}/\Densu{\theta}{x}$ with log bounds $[\log(0.9),0]$. Native-inference agreement: direct conditional evaluation is compared with SPN marginalization at all 1,024 decisions, with tolerance $10^{-9}$. Encoded-assignment checks: for every encoded-feasible decision, direct evaluation supplies a complete auxiliary assignment, and linear rows, bounds, integrality and SOS adjacency are checked with residual tolerance $10^{-6}$. The graph equalities in Appendix~\ref{app:encoding} establish the represented function at a fixed decision; successful assignment checks validate its implementation on the tested decisions.

Returned-solution checks: solver output values at incumbents are compared with direct compiled-query evaluation; saved predictions then independently audit excluded decisions and generated faces. The published ten-dataset view reports passing audits with no encoded-feasible decision excluded. These finite-domain checks validate implementation and solver handoff, separately from the analytical validity argument in Appendix~\ref{app:compiled-strengthening}. Population Gaussian risks enter the post-search assessment only; they do not guide these checks or callback exclusions.

\subsubsection{Strengthening the compiled formulation}
\label{app:compiled-strengthening}
This section explains how static strengthening improves search while preserving the feasible set of the compiled knapsack model. The static rows and optional callback cuts refer to the saved PWL query, including its guarded exponential, fitted denominator and numerical policy; the full probability constraint remains in the model throughout search.

\parhead{Query structure and static strengthening}
The following representation makes query bounds available for tightening without changing the encoded threshold.
After marginalization, each query in the fitted mixture is a log-sum of affine component scores over binary decisions $x\in\Set{0,1}^n$.
For the knapsack queries, $\queryidx\in\{0,\mathrm{marg}\}$ fixes the success label or marginalizes it. Write $t_{\queryidx j}(x)=\beta_{\queryidx j}+a_{\queryidx j}^{\T}x$ and $M_\queryidx(x)=\max_j t_{\queryidx j}(x)$.
Its encoded output is
\begin{equation}
 \textstyle
 \widehat z_\queryidx(x)=M_\queryidx(x)+\widehat H_\queryidx\!\left(
   \sum_{j=1}^{m_\queryidx}\widehat E_\queryidx(t_{\queryidx j}(x)-M_\queryidx(x))\right).
 \label{eq:strengthening-query}
\end{equation}
Within each query, all components share the same exponential curve.
The saved curves are nondecreasing, $0\le\widehat E_\queryidx\le1$, $\widehat E_\queryidx(0)=1$, and the logarithm curve covers $[1,m_\queryidx]$.
Here the numerator fixes $Y=0$. Writing $\widehat s(x)$ for the encoded log-success ratio, the knapsack uses
\begin{equation}
 \textstyle
 \widehat s(x)=\zhatsafe(x)-\zhatmarg(x),
 \qquad \log(1-\eps)\le\widehat s(x)\le0.
 \label{eq:strengthening-success}
\end{equation}
The lower bound imposes the risk limit, while the upper bound restricts the separately approximated success ratio to at most one. Static strengthening and callback cuts preserve the intersection of these two bounds. In the saved ten-dataset PWL-33 view, exhaustive query values exceed one at no decision, so the upper restriction removes none of the 1,024 decisions in these instances. Separately approximated success and violation queries need not give complementary encoded probabilities.

Before search, affine bounds and bounds on pairwise score differences tighten the maximum, shifted inputs and subsequent PWL operations.
Restricting a table to a tighter interval preserves its existing interpolant: new interval endpoints take values from that curve, rather than reevaluating the exponential or logarithm.
The knapsack implementation represents these curves with SOS2 interpolation.
Even with a fixed architecture and encoding policy, learned parameters can change the bounds and hence the retained PWL segments, so the precise formulation dimensions can differ across fits.

Three additional sets of constraints connect the auxiliary variables more closely to the decisions.
First, for maximum selectors $d_{\queryidx j}$, let $\copyaux_{\queryidx ji}$ be a continuous copy of decision coordinate $x_i$ under component $j$. These copies satisfy
\begin{equation}
    \textstyle
    0\le \copyaux_{\queryidx ji} \le d_{\queryidx j}, \qquad 
    \sum_j \copyaux_{\queryidx ji} =x_i, \qquad
    M_\queryidx
    =\sum_j\left(\beta_{\queryidx j}d_{\queryidx j}+\sum_i a_{\queryidx ji}\copyaux_{\queryidx ji}\right).
  \label{eq:strengthening-maximum}
\end{equation}
When a selector is one, its copies equal $x$ and all other copies vanish, so this equality agrees with the selected maximum.
Second, the selector of a winning component forces its exponential interpolation weight onto the endpoint $(0,1)$; a component whose shifted upper bound is negative cannot win.
Third, bound propagation with each individual decision fixed to zero and one gives bounds $[L_{\chi i}^b,U_{\chi i}^b]$ for an auxiliary variable $\chi$, conditional on $x_i=b$.
We impose
\begin{equation}
  \textstyle
  L_{\chi i}^0+(L_{\chi i}^1-L_{\chi i}^0)x_i\le\chi
  \le U_{\chi i}^0+(U_{\chi i}^1-U_{\chi i}^0)x_i.
  \label{eq:strengthening-conditional-bounds}
\end{equation}
For binary $x_i$, these inequalities recover the appropriate conditional bounds.
They strengthen the relaxation without imposing a different probability threshold.

\parhead{Mechanism: excluding decisions and groups}
The callback uses the compiled evaluator to exclude tested vertices and, when possible, larger binary faces; these cuts accelerate search without adding a new probability constraint.
At a solved node relaxation, the callback rounds the decision coordinates to a binary candidate $\bar x$.
It evaluates the saved compiled query only if $\|x^{\mathrm{LP}}-\bar x\|_1<1-\tau$, with $\tau=10^{-6}$, so that the corresponding exclusion inequality would cut the current relaxation point.
If $\widehat s(\bar x)$ lies outside the interval in \autoref{eq:strengthening-success} by more than $\tau$, the candidate can be excluded.
These evaluations are cached; no exhaustive decision table or analytical population risk guides separation.

The callback then attempts to exclude a larger group.
For a set of fixed coordinates $I$, define the binary face
\begin{equation}
 \textstyle
 \mathcal F(I,\bar x)=\{x\in\Set{0,1}^n:x_i=\bar x_i\text{ for all }i\in I\}.
 \label{eq:strengthening-face}
\end{equation}
If an upper bound $U_F$ on $\widehat s$ over this face satisfies $U_F<\log(1-\eps)-\tau$, every decision in the face violates the compiled success requirement.
The valid exclusion inequality is
\begin{equation}
 \textstyle
 \sum_{\substack{i\in I\\\bar x_i=0}}x_i+
 \sum_{\substack{i\in I\\\bar x_i=1}}(1-x_i)\ge1.
 \label{eq:strengthening-face-cut}
\end{equation}
It requires at least one fixed coordinate to change and therefore excludes exactly that face among binary decisions.
Starting with all coordinates fixed, the routine tests releasing each remaining coordinate and accepts the release with the smallest bound, provided the bound still proves infeasibility.
It repeats until no further release is certified.
If no face certificate is obtained, the callback retains the single-decision cut justified by direct evaluation.
It submits these inequalities as user cuts; they are not lazy constraints defining the probability model.

\parhead{Validity of the group bound}
The group certificate is valid because its bound is an upper bound on the implemented compiled success expression over the entire face.
To bound both query outputs on a face, subtract a common affine reference $r(x)$ from every score in both queries.
The implementation chooses the denominator component with largest score at $\bar x$.
For each fixed $x$, subtracting $r(x)$ shifts the maximum by the same amount and leaves all relative inputs unchanged.
Consequently it subtracts $r(x)$ from each encoded output and cancels in their difference, even with the guarded PWL curves.

Write the centered scores as $h_{\queryidx j}(x)=\gamma_{\queryidx j}+c_{\queryidx j}^{\T}x$.
On the continuous box containing $\mathcal F(I,\bar x)$, their exact affine extrema are
\begin{equation}
 \begin{aligned}
 \textstyle
 L_{\queryidx j}&=\gamma_{\queryidx j}+\sum_{i\in I}c_{\queryidx ji}\bar x_i
                  +\sum_{i\notin I}\min(0,c_{\queryidx ji}),\\
 \textstyle
 U_{\queryidx j}&=\gamma_{\queryidx j}+\sum_{i\in I}c_{\queryidx ji}\bar x_i
                  +\sum_{i\notin I}\max(0,c_{\queryidx ji}).
 \end{aligned}
 \label{eq:strengthening-affine-bounds}
\end{equation}
Let $M_\queryidx^-=\max_j L_{\queryidx j}$ and $M_\queryidx^+=\max_j U_{\queryidx j}$.
Monotonicity of the saved exponential curve gives bounds on the sum of shifted contributions:
\begin{equation}
 \begin{aligned}
 \textstyle
 Q_\queryidx^-&=\max\left\{1,\sum_j\widehat E_\queryidx(L_{\queryidx j}-M_\queryidx^+)\right\},\\
 \textstyle
 Q_\queryidx^+&=\min\left\{m_\queryidx,\sum_j\widehat E_\queryidx\!\left(\min\{0,U_{\queryidx j}-M_\queryidx^-\}\right)\right\}.
 \end{aligned}
 \label{eq:strengthening-sum-bounds}
\end{equation}
For interval endpoints below the table domain, the bound evaluator extends the guard's zero plateau; the actual encoded inputs must still lie in their declared domains.
At least one relative input is zero and every contribution is at most one, which justifies intersecting the sum bounds with $[1,m_\queryidx]$.
Monotonicity of the logarithm curve then yields
\begin{equation}
 \begin{aligned}
 \textstyle
 Z_\queryidx^-&=M_\queryidx^-+\widehat H_\queryidx(Q_\queryidx^-),\qquad
 Z_\queryidx^+=M_\queryidx^++\widehat H_\queryidx(Q_\queryidx^+),\\
 \textstyle
 \widehat s(x)&\le U_F:=Z_{0}^+-Z_{\mathrm{marg}}^-,\qquad x\in\mathcal F(I,\bar x).
 \end{aligned}
 \label{eq:strengthening-face-bound}
\end{equation}
Indeed, each centered maximum lies in $[M_\queryidx^-,M_\queryidx^+]$, each relative input lies between the arguments used in \autoref{eq:strengthening-sum-bounds}, and the common reference cancels from the conditional query.
Thus the exclusion test proves validity of \autoref{eq:strengthening-face-cut} in exact arithmetic.
The argument bounds the actual interpolants, including their guard segments; it does not replace them with native SPN inference.

\parhead{Numerical checks and failure policy.}
The numerical checks test that the strengthening and callback preserve the compiled feasible set on the campaign instances.
The implementation expands affine intervals by $10^{-9}$, expands the summed-contribution bounds by $10^{-8}$ before intersecting with $[1,m_\queryidx]$, and expands each output interval and the final conditional upper bound by $10^{-8}$.
The exclusion test additionally uses the $10^{-6}$ log-space buffer.
These are fixed floating-point allowances, not a formally verified interval-arithmetic error bound or a statistical confidence margin.
For the ten-item campaign, complete assignments of all encoded-feasible decisions are checked against the static model before search; after search, enumeration checks the recorded face bounds and verifies that no cut excludes an encoded-feasible decision.
These checks validate the finite campaign instances and do not replace the bound derivation or establish numerical validity for arbitrary larger instances.
At each incumbent, direct compiled evaluation is compared with the solver's output and threshold; an inconsistency or callback exception is recorded and terminates the run.
Such a run fails validation rather than silently receiving a feasibility or optimality certificate.

\parhead{Scope}
The scope qualification is therefore about the implemented encoding and tested instances, not about population feasibility.
Single-decision exclusion requires binary decisions and a faithful evaluator of the compiled query.
The group bound and static strengthening described here additionally exploit affine component scores and shared monotone PWL curves, as supplied by the knapsack mixture.
They are not consequences of smoothness and decomposability alone and are not claimed for arbitrary deep circuits or continuous decision domains.
The cuts preserve feasible binary decisions of the specified encoded model; they neither make its probabilities conservative relative to the fitted SPN nor guarantee population feasibility.
Any solver optimality certificate remains a statement about that encoded model, subject to its numerical tolerances and validation checks.
The optional-cut ablation retains the static strengthening and the full probability constraint, so it measures the additional search effect of the callback rather than that of the entire encoding.

\subsection[Additional Results]{Additional Results}
\label{app:knapsack-additional}

Native probabilities use log-sum-exp inference in the fitted mixture; encoded probabilities use a direct evaluator of the optimizer's saved PWL curves. Encoded knapsack risk is one minus encoded success. Probability MAE weights all 1,024 decisions equally, while boundary MAE uses population risks in $[0.5\eps,1.5\eps]$. Feasibility classifications use the stated risk limit and saved comparison tolerance. Each false-safe or false-infeasible rate states its denominator; an empty denominator is undefined.

The following knapsack records support the diagnostics discussed in Appendix~\ref{app:newsvendor-additional}; reused fits and native-only rows are identified in the captions.

\parhead{Training-data and model-capacity.}
These records retain the training-size and capacity outcomes. The comparative interpretation is in Appendix~\ref{app:data-capacity}.

\begin{table}[tb]
\caption{Knapsack training-size outcomes. An asterisk marks reused full-data endpoints; MAE and boundary MAE are percentage points, gap is percent, and F marks population feasibility. --- denotes no returned optimization result; such cases are not classified as unsafe.}
\label{tab:knapsack_data_size}
\begin{center}

\small
\setlength{\tabcolsep}{3pt}
\begin{tabular}{@{}rrrrrcrr@{}}
\toprule
Rows & ID & MAE & Boundary & Profit & F & Gap & Time (s) \\
\midrule
        10,240 & 0 & 21.368 & 28.192 & --- & --- & --- & 1,800.2 \\
10,240 & 1 & 21.252 & 27.766 & --- & --- & --- & 1,800.1 \\
10,240 & 2 & 21.145 & 28.134 & --- & --- & --- & 1,800.1 \\
102,400 & 0 & 3.211 & 5.560 & 138.00 & N & 0.00 & 1,206.4 \\
102,400 & 1 & 3.234 & 5.855 & 136.00 & Y & 1.47 & 1,800.1 \\
102,400 & 2 & 3.158 & 6.013 & 136.00 & Y & 1.47 & 1,800.1 \\
1,024,000 & 0 & 0.983 & 2.090 & 140.00 & Y & 0.00 & 1,046.7 \\
1,024,000 & 1 & 0.948 & 1.819 & 140.00 & Y & 0.00 & 902.3 \\
1,024,000 & 2 & 1.002 & 1.956 & 136.00 & Y & 2.94 & 1,800.1 \\
3,686,400* & 0 & 0.809 & 1.423 & 136.00 & Y & 2.94 & 1,800.4 \\
3,686,400* & 1 & 0.807 & 1.399 & 140.00 & Y & 0.00 & 1,072.9 \\
3,686,400* & 2 & 0.778 & 1.532 & 138.00 & Y & 0.00 & 936.3 \\
\bottomrule
\end{tabular}

\end{center}
\end{table}

\begin{table}[tb]
\caption{Knapsack model-capacity study: native MAE in percentage points; FS and FI are false-safe and false-infeasible counts over all decisions; fit time is in seconds. K1024 reuses the fit of Appendix~\ref{app:submitted-campaign}, while K512/K2048 are native-only; --- denotes unavailable optimization results.}
\label{tab:knapsack_capacity}
\begin{center}

\small
\setlength{\tabcolsep}{3pt}
\begin{tabular}{@{}rrrrrrrc@{}}
\toprule
K & ID & MAE & FS & FI & Fit (s) & Profit & F \\
\midrule
        512 & 0 & 1.466 & 5 & 4 & 361.1 & --- & --- \\
512 & 1 & 1.169 & 5 & 6 & 359.4 & --- & --- \\
512 & 2 & 1.377 & 8 & 8 & 361.5 & --- & --- \\
1024 & 0 & 0.809 & 3 & 3 & 761.0 & 136.00 & Y \\
1024 & 1 & 0.807 & 4 & 6 & 1,567.4 & 140.00 & Y \\
1024 & 2 & 0.778 & 4 & 4 & 773.4 & 138.00 & Y \\
2048 & 0 & 0.518 & 3 & 1 & 1,165.5 & --- & --- \\
2048 & 1 & 0.500 & 1 & 1 & 1,170.0 & --- & --- \\
2048 & 2 & 0.499 & 4 & 1 & 1,175.2 & --- & --- \\
\bottomrule
\end{tabular}

\end{center}
\end{table}

\parhead{Encoding-fidelity.}
These same-fit resolution records support the comparative interpretation in Appendix~\ref{app:representation-fidelity}.

\begin{table}[tb]
\caption{Knapsack same-fit encoding sensitivity. Error is mean absolute difference from native probability in percentage points, gap is percent, and time is in seconds. Resolutions reuse fits and are not additional independent fitting replications.}
\label{tab:knapsack_resolution}
\begin{center}

\small
\setlength{\tabcolsep}{3pt}
\begin{tabular}{@{}rrrrrrr@{}}
\toprule
Knots & ID & MAE & Variables & Profit & Gap & Time (s) \\
\midrule
        9 & 0 & 0.566 & 53,167 & 140.00 & 0.00 & 737.8 \\
9 & 1 & 0.532 & 53,069 & 141.00 & 0.00 & 822.1 \\
9 & 2 & 0.557 & 53,126 & 140.00 & 0.00 & 846.5 \\
9 & 3 & 0.532 & 53,188 & 141.00 & 0.00 & 874.0 \\
9 & 4 & 0.547 & 53,204 & 140.00 & 0.00 & 806.1 \\
9 & 5 & 0.539 & 53,190 & 136.00 & 3.68 & 1,800.1 \\
9 & 6 & 0.547 & 53,176 & 140.00 & 0.00 & 1,046.1 \\
9 & 7 & 0.539 & 52,547 & 136.00 & 2.94 & 1,800.2 \\
9 & 8 & 0.543 & 53,175 & 139.00 & 0.00 & 734.7 \\
9 & 9 & 0.542 & 53,180 & 136.00 & 2.94 & 1,800.2 \\
17 & 0 & 0.163 & 69,453 & 136.00 & 2.94 & 1,800.6 \\
17 & 1 & 0.168 & 69,262 & 141.00 & 0.00 & 938.4 \\
17 & 2 & 0.166 & 69,379 & 140.00 & 0.00 & 1,093.4 \\
17 & 3 & 0.170 & 69,498 & 141.00 & 0.00 & 1,030.7 \\
17 & 4 & 0.172 & 69,526 & 136.00 & 2.94 & 1,800.4 \\
17 & 5 & 0.172 & 69,497 & 136.00 & 3.68 & 1,800.1 \\
17 & 6 & 0.165 & 69,472 & 136.00 & 2.94 & 1,800.2 \\
17 & 7 & 0.159 & 68,213 & 136.00 & 2.94 & 1,800.4 \\
17 & 8 & 0.171 & 69,476 & 140.00 & 0.00 & 1,119.4 \\
17 & 9 & 0.178 & 69,481 & 140.00 & 0.00 & 773.9 \\
33 & 0 & 0.083 & 102,025 & 136.00 & 2.94 & 1,800.4 \\
33 & 1 & 0.080 & 101,644 & 140.00 & 0.00 & 1,072.9 \\
33 & 2 & 0.082 & 101,879 & 138.00 & 0.00 & 936.3 \\
33 & 3 & 0.081 & 102,112 & 140.00 & 0.00 & 991.3 \\
33 & 4 & 0.082 & 102,176 & 140.00 & 0.00 & 1,192.0 \\
33 & 5 & 0.083 & 102,112 & 140.00 & 0.00 & 1,213.7 \\
33 & 6 & 0.084 & 102,060 & 138.00 & 0.00 & 1,204.5 \\
33 & 7 & 0.078 & 99,569 & 140.00 & 0.00 & 1,058.9 \\
33 & 8 & 0.086 & 102,066 & 140.00 & 0.00 & 953.6 \\
33 & 9 & 0.083 & 102,082 & 140.00 & 0.00 & 956.9 \\
\bottomrule
\end{tabular}

\end{center}
\end{table}

\parhead{Optional cuts.}
These matched pairs support the comparative interpretation in Appendix~\ref{app:search-mechanisms}.

\begin{table}[tb]
\caption{Knapsack matched optional-cut results. Each pair holds the fitted model, base encoding, starts and budget fixed. Gap is percent, time is in seconds, and all returned decisions in these pairs are population-feasible.}
\label{tab:knapsack_cuts}
\begin{center}

\small
\setlength{\tabcolsep}{3pt}
\begin{tabular}{@{}rlrrrr@{}}
\toprule
ID & Cuts & Profit & Bound & Gap & Time (s) \\
\midrule
        0 & off & 136.00 & 191.00 & 40.44 & 1,800.3 \\
0 & on & 136.00 & 140.00 & 2.94 & 1,800.1 \\
1 & off & 136.00 & 192.00 & 41.18 & 1,800.2 \\
1 & on & 140.00 & 140.00 & 0.00 & 1,042.7 \\
2 & off & 136.00 & 184.00 & 35.29 & 1,800.2 \\
2 & on & 138.00 & 138.00 & 0.00 & 1,283.0 \\
\bottomrule
\end{tabular}

\end{center}
\end{table}

\section[Multi-Product Newsvendor]{Multi-Product Newsvendor}
\label{app:newsvendor}

This appendix gives the newsvendor instance, baselines, training and results of the experiments with the piecewise-linear encoding (Appendix~\ref{app:submitted-campaign}).

\subsection[Instance Construction]{Instance Construction}
\label{app:newsvendor-instance}

\subsubsection[Problem formulation]{Problem formulation}
\label{app:newsvendor-formulation}

 The newsvendor problem models inventory decisions made before demand is observed, with service-level variants imposing a chance constraint.
We consider a retailer who chooses orders for $n$ products before observing demand $D=(D_1,\ldots,D_n)$ in a single selling period.
For each product $i$, the integer quantity $q_i$ specifies the order, and the binary variable $\yacti$ indicates whether a positive order is placed.
Each unit sold earns revenue $r_i$; each unsold unit retains continuation value $v_i$; each ordered unit incurs cost $c_i$; and placing a positive order incurs a fixed cost $f_i$.
Writing $(t)_+=\max(0,t)$, the profit under a demand realization $d$ is
$$
    \textstyle
    \Pi(q,\yact,d)=\sum_{i=1}^{n}\left[r_i\min(d_i,q_i)+v_i(q_i-d_i)_+-c_iq_i-f_i \yacti\right].
$$
Orders share storage capacity $\Bstorage$, with each unit of product $i$ using $a_i$ units of storage and each order bounded by $U_i$.
The service requirement limits the probability that total unmet demand exceeds an allowance $L\ge0$ to at most $\eps$.
The resulting formulation maximizes expected profit:
\begin{equation}
    \label{eq:newsvendor_multi}
    \begin{aligned}
        \textstyle
        \max_{q,\yact}\quad & \Expect{\Pi(q,\yact,D)} \\
        \st\quad
        & \textstyle
        \Probu{}{\sum_{i=1}^{n}(D_i-q_i)_+>L}\le\eps, \\
        & \textstyle
        \sum_{i=1}^{n}a_iq_i\le\Bstorage, \\
        & \textstyle
        \yacti\le q_i\le U_i \yacti,\qquad i=1,\ldots,n, \\
        & \textstyle
        q\in\sZ_{\ge0}^{n},\qquad \yact\in\Set{0,1}^{n}.
    \end{aligned}
\end{equation}
The linking constraints make $\yacti=1$ exactly when $q_i>0$.
For a specified demand distribution, expected profit is a deterministic function of these decisions, while the chance constraint limits the risk of excessive shortage.
In the notation of \autoref{eq:general_CCP}, this corresponds to $x=(q,\yact)$, $\Xi=D$, and $G(x,\xi)=\sum_i(\xi_i-q_i)_+-L$; a total shortage equal to $L$ is permitted.

\subsubsection[Generating instance]{Generating instance}

\autoref{tab:newsvendor_instance} specifies the five-product instance. Independent demands satisfy $D_i=\max\{0,\lfloor Z_i+1/2\rfloor\}$, where $Z_i\sim\mathcal N(\mu_i,\sigma_i^2)$. There is no upper-demand clipping. The legal orders satisfy $0\le q_i\le U_i$ and $\sum_i a_iq_i\le100$, giving 6,039,420 orders. The service event is $\sum_i(D_i-q_i)_+>3$, with main risk limit $0.05$.
\begin{table}[tb]
\caption{Five-product population instance. Demand is a nonnegative rounded Gaussian with the underlying normal mean and standard deviation shown. Storage capacity is 100 and the shortage allowance is 3.}
\label{tab:newsvendor_instance}
\begin{center}

\small
\setlength{\tabcolsep}{3pt}
\begin{tabular}{@{}rrrrrrrrr@{}}
\toprule
Item & $\mu_i$ & $\sigma_i$ & $r_i$ & $c_i$ & $v_i$ & $f_i$ & $a_i$ & $U_i$ \\
\midrule
        1 & 1.8223 & 0.3081 & 26 & 18 & 9 & 26 & 1 & 100 \\
2 & 4.7423 & 1.4123 & 49 & 33 & 7 & 38 & 3 & 33 \\
3 & 11.2545 & 3.1530 & 43 & 26 & 4 & 58 & 2 & 50 \\
4 & 11.9515 & 2.7147 & 34 & 18 & 3 & 43 & 1 & 100 \\
5 & 6.6330 & 1.2450 & 38 & 26 & 8 & 32 & 3 & 33 \\
\bottomrule
\end{tabular}

\end{center}
\end{table}

\subsection[Baselines]{Baselines}
\label{app:newsvendor-reference}
\label{app:newsvendor-baselines}

\subsubsection[Population reference solution]{Population reference solution}

The demand mass at zero is $\Phi((1/2-\mu_i)/\sigma_i)$; at integer $d\ge1$ it is the difference of the normal CDF at $d+1/2$ and $d-1/2$. To evaluate risk, the reference procedure convolves per-product shortage masses in buckets $0,\ldots,L$, accumulating all larger shortages in an overflow bucket. Thus the unbounded demand tail is retained in the violation probability. A direct enumeration of safe shortage tuples provides a cross-check; near-boundary decisions receive higher-precision evaluation. Population profit can equivalently be computed from the finite sums
\begin{equation}
 \textstyle
 m_i(q_i)=\sum_{t=1}^{q_i}\Probu{}{D_i\ge t},\qquad
 \Expect{\Pi(q,\yact,D)}=\sum_i\bigl[(r_i-v_i)m_i(q_i)+(v_i-c_i)q_i-f_i \yacti\bigr].
\end{equation}
These formulas assess a returned order independently of either optimization representation.

The risk evaluation compares the convolution with direct safe-tuple enumeration at tolerance $10^{-12}$. If they disagree or lie near the risk limit, it retries at 80, 160 and 320 decimal digits; unresolved comparisons raise an error. Profit tables use 80-digit evaluation, and comparisons allow ties within $10^{-9}$.

The global reference search branches over legal orders. A dynamic program bounds the best separable population profit of each remaining storage-constrained suffix. A second pruning rule uses monotonicity of shortage risk: if setting every remaining quantity to its upper bound still violates the risk limit, no legal completion of that prefix is feasible. Profit bounds and this optimistic risk test account for every pruned completion; numerical tie handling retains the lexicographically first maximizing order. The saved coverage certificate partitions all 6,039,420 orders into 4,995,463 profit-pruned, 1,043,858 risk-pruned and 99 explicitly evaluated leaves, with 786 risk calls. Under the stated numerical policy, it identifies the reference order $(2,6,14,15,8)$, population profit $164.7024109742$ and risk $4.66\%$. This is a population optimum; the campaign solvers maximize the common sample-profit objective.
Profit pruning requires the suffix upper bound to fall more than $10^{-9}$ below the incumbent; risk pruning requires the optimistic completion to exceed the risk limit. The search covers the finite decision domain under these checked numerical comparisons, but does not provide a formal directed-rounding certificate.

\subsubsection[Explicit SAA formulation]{Explicit SAA formulation}

For newsvendor, $\Nsaa$ raw demand draws are grouped into distinct vectors $d^g$ with multiplicities $w_g$. For each distinct vector $d^g$, the SAA formulation introduces shortage variables $h_{gi}\ge0$ and a violation indicator $v_g$:
\begin{equation}
 \textstyle
 h_{gi}\ge d_i^g-q_i,\qquad
 \sum_i h_{gi}\le L+M_gv_g,\qquad
 \sum_g w_gv_g\le\lfloor\eps \Nsaa\rfloor.
\end{equation}
The implemented bound is $M_g=\max\{0,\sum_i d_i^g-L\}$. Groups with $M_g=0$ retain an indicator fixed to zero. At a fixed order, setting $h_{gi}=\max\{d_i^g-q_i,0\}$ minimizes every shortage variable, so the projected risk constraint tests exactly the physical shortage event. Grouping identical vectors is exact because their shortage events coincide. Shared exactly-one quantity indicators also represent the separable sample-profit objective, whose coefficients use the full demand bank independently of the risk-scenario count.

These are the tested explicit formulations, including their scenario-specific safeguards and duplicate compression. They do not cover all strengthened or decomposed SAA methods discussed in \autoref{sec:background}.

\subsection[Data Generation and SPN Training]{Data Generation and SPN Training}
\label{app:newsvendor-training}

\subsubsection[Observations and partitions]{Observations and partitions}

Each newsvendor training row also pairs an allocated order with a fresh demand vector, retaining both outcomes. The 30,197,100-row bank covers all 6,039,420 legal orders. A separate bank of 100,000 demand vectors is reused across 512 validation orders, producing 51,200,000 outcome evaluations, not that many independent demands. The 20,000-row joint validation view is a separate fixed dataset. SAA uses nested risk-scenario subsets of the training demand bank; all methods use the full bank to form the common sample-profit coefficients. Demand, validation and post-freeze assessment roles are recorded separately in the saved manifests.

\subsubsection[Decision allocation and its selection]{Decision allocation and its selection}
\label{app:allocation-selection}

The order allocation is a chosen sampling design, separate from the unknown demand law. Repeated orders carry more weight in the joint NLL, while each row pairs its order with a fresh demand draw.

Newsvendor uses seven frozen allocation components. The broad component receives 7,549,275 rows (25\%). Four risk-screening pools receive 1,887,319, 1,887,319, 1,887,319 and 1,887,318 rows (together 25\%). They contain orders with empirical risks in $[0,2.5\%]$, $(2.5\%,7.5\%]$, $(7.5\%,15\%]$ and $(15\%,25\%]$, screened using the same frozen 20,000-demand development bank. Two profit pools receive 7,549,275 rows each (together 50\%): the highest-profit 1\% of legal orders and the next 4\%. The broad component is a frozen full-coverage order sequence. Each remaining component samples its pool uniformly with replacement; every repeated order receives a fresh demand. The risk pools originate from saved development screening and empirical-risk assessments, whereas the profit pools rank only the frozen sample-profit objective, with legal-order index breaking ties. They do not use the population oracle.
The risk bands are disjoint, as are the two profit pools; the broad sequence covers the domain and an order may belong to both a risk and a profit pool.
The screened pools remain fixed across datasets, while training demands are redrawn independently.

The allocation concentrates observations where risk estimation and objective value can affect decisions while preserving broad coverage. It follows development of broad, boundary and profit-focused allocations; the final recipe was frozen for the paired campaign. These development choices are not a controlled demonstration that this allocation is optimal. Subsequent data-size and capacity studies assess the frozen recipe and must not be interpreted as independent confirmation preceding its selection.

\subsubsection[Nested training-size subsets]{Nested training-size subsets}
\label{app:newsvendor-subsets}

The newsvendor training-size study uses replications 001--003. Nested permutation prefixes within each of the seven components, with largest-remainder allocation, preserve the component proportions up to integer rounding. The smaller banks contain 301,971 and 3,019,710 fresh-demand rows, covering approximately 211,000 and 1,026,000 distinct orders, respectively; the 30,197,100-row fits are reused. Initialization and preprocessing use each arm's available training data. Validation and the full-bank sample-profit objective remain fixed. Thus this study reduces data for fitting the probability model, not every source of information available to the optimization pipeline.
It changes both the number of demand observations and the number of distinct orders seen during fitting, so their effects cannot be separated by this comparison.

The shared subset accounting note and the knapsack construction are in Appendix~\ref{app:training-subsets}.

\subsubsection[Architecture and marginalized query]{Architecture and marginalized query}

For newsvendor, the same product-mixture construction replaces each binary decision leaf with a categorical mass function over $\{0,\ldots,U_i\}$ and uses five Gaussian demand leaves and one Bernoulli violation leaf per component. The activation variables are determined by the orders and need no separate probabilistic leaves. The experiments with the piecewise-linear encoding use $K=1,024$. Their unfactored component scopes contain 21 variables for knapsack and 11 for newsvendor; after uncertainty marginalization, only the decision variables and the fixed or marginalized outcome remain. Implementation-level batched modules need not correspond one-to-one to these scalar factors.
The benchmark rounds and clips demand to nonnegative integers, but the fitted Gaussian leaves evaluate a continuous density at each observed demand value; they do not integrate probability over integer bins or add dequantization noise. Exact marginalization therefore applies to this normalized continuous surrogate, whose density at an integer is not the probability of that integer event.

The conditional formula in \autoref{eq:posterior} applies with categorical products in place of Bernoulli products. Although uncertainty parameters disappear from the query, their likelihood contributions affect the shared mixture parameters during fitting. A mixture trained directly on $(X,Y)$ can represent the same conditional family. The present experiments do not establish that observing uncertainty improves estimation over that alternative.

\subsubsection[Joint-likelihood training recipe]{Joint-likelihood training recipe}

The joint-NLL objective and parameter conventions in Appendix~\ref{app:training-recipes} apply here as well.

Table~\ref{tab:training-recipes} reports the final newsvendor recipe.
Initialization uses a discrete pseudocount of $0.5$, and gradient accumulation starts with microbatches of 128,000 rows.
Its epoch-end partial-batch policy gives 452,956,500, 754,927,500 and 767,727,500 row presentations at the three training sizes, or 1,500, 250 and approximately 25.424 epochs. Fixed updates therefore imply neither equal data exposure nor convergence.
Microbatch NLL sums are divided by the actual batch size, including an epoch-end partial batch. Gradients accumulate across microbatches, then are clipped before one Adam update.

\subsubsection[Checkpoint and configuration selection]{Checkpoint and configuration selection}
\label{app:model-selection}

Newsvendor evaluates initially and every 25 updates. Its 512 fixed orders comprise 64 orders in each of eight frozen screening bins. Checkpoints are ranked lexicographically by equally weighted bin MAE against empirical risks from the validation demands, then joint validation NLL, then earliest update. The gradient objective remains joint NLL throughout; a conditional validation criterion is not a conditional training loss.
The same 512 orders, bin assignments and empirical targets are used for all fits. Those targets share one 100,000-demand validation bank; the separate 20,000-row joint-validation view breaks checkpoint ties. The allocation's 20,000-demand screening bank is a different development input. Independent training-demand replications therefore do not make these design and selection choices independent.

The newsvendor encoding is PWL-9. The uniform knapsack PWL-33 view was adopted after inspecting same-fit resolution comparisons, replacing the original PWL-9 view without refitting. Accordingly, these results describe a development-informed policy; a future confirmation campaign should predeclare its encoding resolution.

\subsection[Compilation and Optimization Settings]{Compilation and Optimization Settings}
\label{app:newsvendor-optimization}

The shared numerical policies and solver settings are in Appendices~\ref{app:encoding-settings} and~\ref{app:solver-settings}. The following paragraphs specify newsvendor initialization and categorical strengthening.

Newsvendor uses a common 10,000-order initialization panel, choosing the highest sample-profit order feasible for each method and resolving ties lexicographically. If no candidate qualifies, search starts without an incumbent. TPM gives quantity selectors branching priority 100 and uses a first search phase of 60 seconds, followed by incumbent-supported rebuilding when applicable; rebuilding consumes the same cumulative allowance. SAA uses \texttt{MIPFocus=1} and business-variable priority 100. Initial TPM qualification has a separate 1,500-second cap. No post-search tie solves replace a returned order.

\subsubsection[Categorical strengthening and rebuilding]{Categorical strengthening and rebuilding}
\label{app:categorical-strengthening}

The categorical formulation shares quantity indicators across the two probability queries. Exactly-one domain bounds, selected-maximum links and curve-preserving interval tightening strengthen its relaxation. These operations retain the original compiled probability constraint.

The optional group separator starts from a compiled-infeasible order. It expands coordinate category sets $\mathcal G_i$ only after checking every business-feasible completion in the proposed new Cartesian slice against the saved compiled query. The budget is 2,048 probability evaluations per expansion procedure; an unfinished check cannot certify an added category. Starting with the singleton order and applying this rule inductively establishes that every legal order in $\prod_i\mathcal G_i$ is compiled-infeasible. With category indicators $d_{ik}$ from Table~\ref{tab:notation-encoding}, the resulting exclusion is
\begin{equation}
 \textstyle
 \sum_i\sum_{k\in\mathcal G_i}d_{ik}\le n-1.
\end{equation}
This preserves all encoded-feasible orders. It is a finite-completion argument, distinct from the analytical binary-face bound above. The implementation requires log-risk to exceed the threshold by $10^{-8}$; that floating-point buffer is not a rigorous interval-arithmetic certificate. The same probability queries can identify primal candidates, which are independently checked before submission.

Rebuilding preserves potentially improving decisions rather than every feasible order. Write the common separable sample-profit objective as $\sum_i\phi_i(q_i)$ and let $V$ be a validated incumbent value. With $\eta=10^{-7}$, the implementation removes category $k$ of product $i$ only if
\begin{equation}
 \textstyle
 \phi_i(k)+\sum_{j\ne i}\max_t\phi_j(t)<V-2\eta.
\end{equation}
This upper bound ignores coupling restrictions, so every removed completion has sample profit below $V$. The rebuilt model retains a profit floor $V-\eta$ and the original PWL curves. If $U_R$ is its solver bound, then $\max\{V,U_R\}$ bounds the original optimum; any earlier full-domain bound can tighten it further. A failed or timed-out rebuild leaves the validated incumbent and any earlier bound available, while rebuilding and search share the cumulative allowance.

In the cut ablation, only optional cut insertion is suppressed. Group queries, heuristic incumbents passed to the solver, static strengthening and rebuilding remain active. Its outcomes therefore isolate insertion, not the entire callback or all strengthening.

\subsection[Additional Results]{Additional Results}
\label{app:newsvendor-additional}

Native probabilities use log-sum-exp inference in the fitted mixture; encoded probabilities evaluate the same saved PWL curves used by the optimizer. Risk is the direct violation query. Fixed-order and screening panels remain separate; the true-boundary panel uses population risks in $[0.025,0.075]$. Duplicate entries retain their weights, missing assessments are not treated as zero, and saved probabilities are not clipped.

\label{app:supporting-experiments}
The following diagnostics study the piecewise-linear encoding through data size and model capacity, encoding fidelity and optional cuts. Knapsack-specific records appear in Appendix~\ref{app:knapsack-additional}.

\subsubsection[Data-size and model-capacity results]{Data-size and model-capacity results}
\label{app:data-capacity}

For a fixed fitted architecture and encoding policy, additional training rows do not enter the optimization model individually; fitted parameters and retained PWL segments can still change. The following studies test whether they improve the fitted probabilities and resulting decisions, and whether increasing model capacity offers a similar benefit.

\begin{figure}[tb]
\centering
\includegraphics{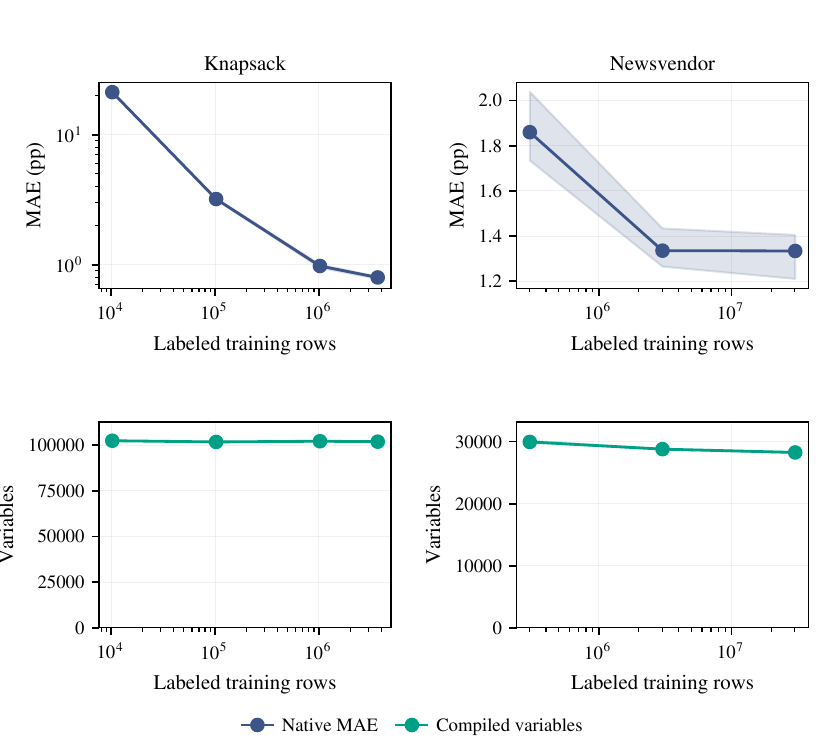}
\caption{Training-data sensitivity at fixed architecture and encoding policy. Lines connect means over three datasets; shaded regions span the observed minimum and maximum, not confidence intervals. The largest-size endpoints reuse the main fits. Native MAE uses all 1,024 knapsack decisions and the newsvendor uniform-order assessment panel; these are different assessment populations.}
\label{fig:campaign-data-scaling}
\end{figure}

\autoref{fig:campaign-data-scaling} compares nested training banks with 1,024 components and the campaign's encoding policy held fixed.
The knapsack study uses 10,240, 102,400 and 1,024,000 new training rows, with the 3,686,400-row fits reused as endpoints.
The newsvendor study uses 301,971 and 3,019,710 rows, with the 30,197,100-row endpoints reused.
Each size has three dataset replicates.

Knapsack mean native MAE decreases from 21.255 to 3.201, 0.978 and 0.798 pp across these sizes.
All three smallest fits return no incumbent; exhaustive post-search assessment finds no decision feasible under their encoded constraints.
At 102,400 rows, two of three returned decisions are population-feasible; at 1,024,000 rows, all three are feasible and two recover the population optimum.
For newsvendor, mean native MAE on the uniform assessment panel decreases from 1.860 to 1.336 and 1.334 pp.
The corresponding boundary MAEs are 1.118, 0.921 and 0.903 pp.
Feasible returns increase from two of three to three of three, although profit does not improve monotonically with additional data.

Feasibility classification also remains imperfect. At the 10\% limit, the native knapsack false-safe counts over all 1,024 decisions are 0/0/0, 5/6/4, 5/5/4 and 3/4/4 across the four ascending training sizes and datasets 0--2; the smallest fits instead reject all 405 truly feasible decisions. On the newsvendor panel of 523 near-5\% entries per fit, native false-safe counts are 47/34/30, 35/23/26 and 25/29/26 across the three sizes. The corresponding encoded counts are 43/41/31, 40/26/28 and 26/35/34. These panel entries can repeat orders, and neither sequence supports a monotonic safety claim.

The initial formulations remain about 102,000 variables for knapsack and 28,000--30,000 for newsvendor.
Their respective linear-constraint counts stay at 161,987 and 77,933; fitted bounds can change the exact variable count.
Thus, additional observations improve probability estimates in these studies without proportional growth of the optimization model.
The comparison fixes the update schedule rather than epochs or convergence, and smaller newsvendor banks also cover fewer distinct orders.
Selected checkpoints and timing retain the fixed-update and historical-endpoint qualifications in Appendix~\ref{app:training-recipes}; subset construction is detailed in Appendix~\ref{app:training-subsets}.

\autoref{tab:knapsack_data_size} and \autoref{tab:newsvendor_data_size} give every paired outcome, retaining no-return and unsafe-return cases.

\paragraph[Model capacity.]{Model capacity.}

The capacity results in \autoref{tab:knapsack_capacity} and \autoref{tab:newsvendor_capacity} hold full-data size fixed. Mean native knapsack MAE decreases from 1.337 to 0.798 and 0.505 pp at 512, 1,024 and 2,048 components, but the new endpoints were not optimized. Newsvendor mean MAE likewise decreases from 1.373 to 1.334 and 1.234 pp, while population-feasible returns change from 3/3 to 3/3 and 1/3 and encoded certificates from 3/3 to 2/3 and 0/3. The 2,048-component model improves average error but returns two population-infeasible orders: their encoded risks are 4.836\% and 4.922\%, versus population risks 6.332\% and 5.396\%. Native risks at those orders were not saved, so the threshold disagreements cannot be assigned to fitting or compilation. All three searches also remain uncertified; that is a separate search outcome.

\paragraph[Training-data and model-capacity records.]{Training-data and model-capacity records.}
\label{app:learning-records}

These records give the individual results underlying Appendix~\ref{app:data-capacity}. Reused full-data fits and native-only capacity assessments retain their original qualifications.

Knapsack records are in Tables~\ref{tab:knapsack_data_size} and~\ref{tab:knapsack_capacity}.

\begin{table}[tb]
\caption{Newsvendor training-size outcomes. An asterisk marks reused full-data endpoints. MAE and boundary MAE are percentage points; gap is percent. No-return cases are not classified as unsafe. Boundary definitions differ across domains as specified in the assessment protocol.}
\label{tab:newsvendor_data_size}
\begin{center}

\small
\setlength{\tabcolsep}{3pt}
\begin{tabular}{@{}rrrrrcrr@{}}
\toprule
Rows & ID & MAE & Boundary & Profit & F & Gap & Time (s) \\
\midrule
        301,971 & 1 & 1.734 & 1.122 & 165.38 & N & 0.00 & 363.7 \\
301,971 & 2 & 1.807 & 1.109 & 162.19 & Y & 0.00 & 429.5 \\
301,971 & 3 & 2.038 & 1.123 & 162.19 & Y & 0.00 & 477.4 \\
3,019,710 & 1 & 1.308 & 0.827 & 164.70 & Y & 0.00 & 244.9 \\
3,019,710 & 2 & 1.434 & 1.001 & 162.19 & Y & 0.00 & 378.2 \\
3,019,710 & 3 & 1.265 & 0.936 & 159.32 & Y & 0.00 & 364.3 \\
30,197,100* & 1 & 1.405 & 0.908 & 162.19 & Y & 0.00 & 511.5 \\
30,197,100* & 2 & 1.211 & 0.845 & 164.70 & Y & 0.00 & 476.3 \\
30,197,100* & 3 & 1.387 & 0.956 & 162.19 & Y & 17.79 & 1,800.3 \\
\bottomrule
\end{tabular}

\end{center}
\end{table}

\begin{table}[tb]
\caption{Newsvendor model-capacity study: native MAE in percentage points, false-safe (FS) and false-infeasible (FI) counts, fit time, and returned profit/feasibility. K1024 reuses the fit of Appendix~\ref{app:submitted-campaign}; K512/K2048 include optimization runs. Counts cover the population-risk boundary panel.}
\label{tab:newsvendor_capacity}
\begin{center}

\small
\setlength{\tabcolsep}{3pt}
\begin{tabular}{@{}rrrrrrrc@{}}
\toprule
K & ID & MAE & FS & FI & Fit (s) & Profit & F \\
\midrule
        512 & 1 & 1.368 & 41 & 58 & 1,252.9 & 162.19 & Y \\
512 & 2 & 1.409 & 37 & 55 & 1,251.7 & 162.19 & Y \\
512 & 3 & 1.343 & 38 & 46 & 1,254.9 & 162.19 & Y \\
1024 & 1 & 1.405 & 25 & 60 & 2,449.5 & 162.19 & Y \\
1024 & 2 & 1.211 & 29 & 35 & 2,441.7 & 164.70 & Y \\
1024 & 3 & 1.387 & 26 & 57 & 2,433.8 & 162.19 & Y \\
2048 & 1 & 1.241 & 30 & 38 & 4,289.2 & 164.70 & Y \\
2048 & 2 & 1.181 & 18 & 31 & 4,301.5 & 172.90 & N \\
2048 & 3 & 1.278 & 31 & 38 & 4,304.1 & 166.24 & N \\
\bottomrule
\end{tabular}

\end{center}
\end{table}

\subsubsection[Encoding fidelity and resolution sensitivity]{Encoding fidelity and resolution sensitivity}
\label{app:representation-fidelity}
Holding each fitted model fixed isolates how encoding refinement changes probability fidelity, formulation size and search. The scalar comparison appears in Appendix~\ref{app:scalar-compile}; the following comparison concerns the two optimization problems.

\begin{figure}[tb]
\centering
\includegraphics{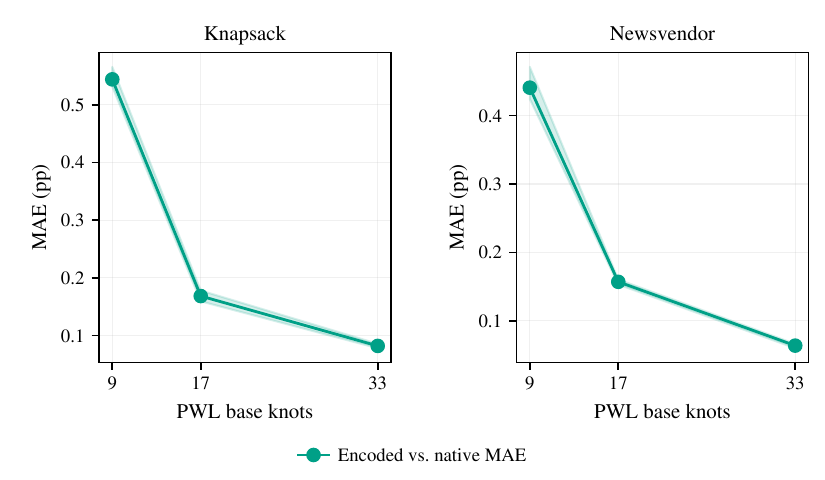}
\caption{Encoding sensitivity on unchanged fitted models: ten knapsack fits and three newsvendor fits. Lines show mean absolute probability error relative to native inference; bands span dataset minima and maxima. The two panels use different decision-assessment populations.}
\label{fig:campaign-encoding-sensitivity}
\end{figure}

\autoref{tab:knapsack_resolution} includes all ten fixed knapsack fits at PWL-9/17/33; \autoref{tab:newsvendor_resolution} includes the three fixed newsvendor fits. These are changes to encoding, not additional training replications. In knapsack, mean native-to-encoded MAE falls from approximately 0.544 to 0.168 and 0.082 percentage points. Returned profits change across resolutions; PWL-33 yields nine encoded optimality certificates, while one search still reaches its time limit. The improvement in probability fidelity does not isolate its effect from search. In newsvendor, mean native-to-encoded MAE decreases from approximately 0.441 to 0.157 and 0.064 pp, yet the same orders are returned at all three resolutions. The median initial variable counts grow from roughly 28,000 to 42,000 and 69,000. The certificate counts are 2/3, 3/3 and 1/3, showing that greater fidelity need not improve search monotonically. \autoref{fig:campaign-encoding-sensitivity} displays the errors and observed ranges. The newsvendor experiments use PWL-9. Knapsack's uniform PWL-33 publication view was selected after this sensitivity analysis, as disclosed in Appendix~\ref{app:model-selection}. The scalar comparison in Appendix~\ref{app:scalar-compile} holds its leaf interpolation fixed; refining sum-node grids alone does not remove leaf or numerical-guard error (Appendix~\ref{app:encoding-settings}).

\paragraph[Encoding-fidelity records.]{Encoding-fidelity records.}
\label{app:encoding-records}

The scalar tables separate resolution selection from final assessment. The campaign tables compare resolutions on unchanged fitted models, as discussed in Appendix~\ref{app:representation-fidelity}.

Scalar records are in Appendices~\ref{app:scalar-encoding} and~\ref{app:scalar-results}; knapsack records are in Table~\ref{tab:knapsack_resolution}.

\begin{table}[tb]
\caption{Newsvendor same-fit encoding sensitivity. Error is mean absolute difference from native probability in percentage points; gap is percent. Resolutions reuse fits and are not additional independent fitting replications.}
\label{tab:newsvendor_resolution}
\begin{center}

\small
\setlength{\tabcolsep}{3pt}
\begin{tabular}{@{}rrrrrrr@{}}
\toprule
Knots & ID & MAE & Variables & Profit & Gap & Time (s) \\
\midrule
        9 & 1 & 0.424 & 28,275 & 162.19 & 0.00 & 511.5 \\
9 & 2 & 0.471 & 28,345 & 164.70 & 0.00 & 476.3 \\
9 & 3 & 0.427 & 28,139 & 162.19 & 17.79 & 1,800.3 \\
17 & 1 & 0.153 & 42,039 & 162.19 & 0.00 & 438.2 \\
17 & 2 & 0.160 & 42,218 & 164.70 & 0.00 & 439.4 \\
17 & 3 & 0.157 & 41,792 & 162.19 & 0.00 & 510.3 \\
33 & 1 & 0.065 & 69,584 & 162.19 & 25.02 & 1,800.4 \\
33 & 2 & 0.060 & 69,954 & 164.70 & 0.00 & 381.9 \\
33 & 3 & 0.066 & 69,098 & 162.19 & 18.70 & 1,800.6 \\
\bottomrule
\end{tabular}

\end{center}
\end{table}

\subsubsection[Matched optional-cut comparisons]{Matched optional-cut comparisons}
\label{app:search-mechanisms}
\label{sec:mechanisms}

Each of the three pairs per domain holds the fitted model, compiled probability constraint, static strengthening, solver settings, start and budget fixed; saved pair checks confirm matching compiled records and starts. The knapsack off arm suppresses optional decision and face cuts but retains incumbent checks. The newsvendor off arm suppresses optional cut insertion while retaining group evaluation, primal submissions and rebuilding.

\autoref{tab:knapsack_cuts} shows improved bounds in all three knapsack pairs and improved returned profit in two. \autoref{tab:newsvendor_cuts} shows identical returned orders within each newsvendor pair but tighter bounds with insertion: two on-arm searches certify optimality, whereas no off-arm search does. Every returned decision in these pairs is population-feasible. These results establish benefits for bounds and certification under the tested budget; they do not establish that the framework cannot return useful decisions without optional cuts. Callback work is charged to search, and the newsvendor off arm still incurs group-query overhead.

\paragraph[Optional-cut records.]{Optional-cut records.}
\label{app:cut-records}

These matched pairs support Appendix~\ref{app:search-mechanisms}. Each comparison disables only its specified operation; the newsvendor off arm retains other callback work.

The knapsack pairs are listed in Table~\ref{tab:knapsack_cuts}.

\begin{table}[tb]
\caption{Newsvendor matched optional-cut results. Each pair holds the fitted model, base encoding, starts and budget fixed. Gap is percent; all returned decisions in these pairs are population-feasible. Newsvendor disables insertion only, retaining other callback operations.}
\label{tab:newsvendor_cuts}
\begin{center}

\small
\setlength{\tabcolsep}{3pt}
\begin{tabular}{@{}rlrrrr@{}}
\toprule
ID & Cuts & Profit & Bound & Gap & Time (s) \\
\midrule
        1 & off & 162.19 & 248.06 & 52.93 & 1,800.6 \\
1 & on & 162.19 & 162.21 & 0.00 & 634.1 \\
2 & off & 164.70 & 246.86 & 49.89 & 1,800.4 \\
2 & on & 164.70 & 164.69 & 0.00 & 577.0 \\
3 & off & 162.19 & 248.06 & 52.93 & 1,800.3 \\
3 & on & 162.19 & 196.02 & 20.85 & 1,800.3 \\
\bottomrule
\end{tabular}

\end{center}
\end{table}

\end{document}